%% file: acl_latex.tex
\documentclass[11pt]{article}

\usepackage[final]{acl}
\usepackage[T1]{fontenc}
\usepackage[utf8]{inputenc}
\usepackage{times}
\usepackage{latexsym}
\usepackage{amsmath,amssymb}
\usepackage{booktabs}
\usepackage{array}
\usepackage{xcolor}
\usepackage{graphicx,svg}\svgsetup{inkscape=false,inkscapepath=./}
\usepackage{fontawesome5}
\usepackage{listings,tcolorbox}

\title{An Autonomous Discovery Agent for Detecting \\ Text-to-Image Entity Hallucination in Weight Space}

\author{
  Zixuan Qin$^{1}$,
  Leilei Gan$^{1}$\thanks{Corresponding author.},
  Sheng Guo$^{2}$,
  Fei Wu$^{1}$ \\
  \normalfont $^{1}$Zhejiang University \quad $^{2}$MYBank, AntGroup \\
  \normalfont \texttt{\{zixuanqin03, leileigan\}@zju.edu.cn} \\[4pt]
  \normalfont
  \faGithub\ \href{https://github.com/RulerQzx/T2I-Weight-Space-Agent}{\texttt{Code}} \quad
  \raisebox{-0.2em}{\includegraphics[height=1.1em]{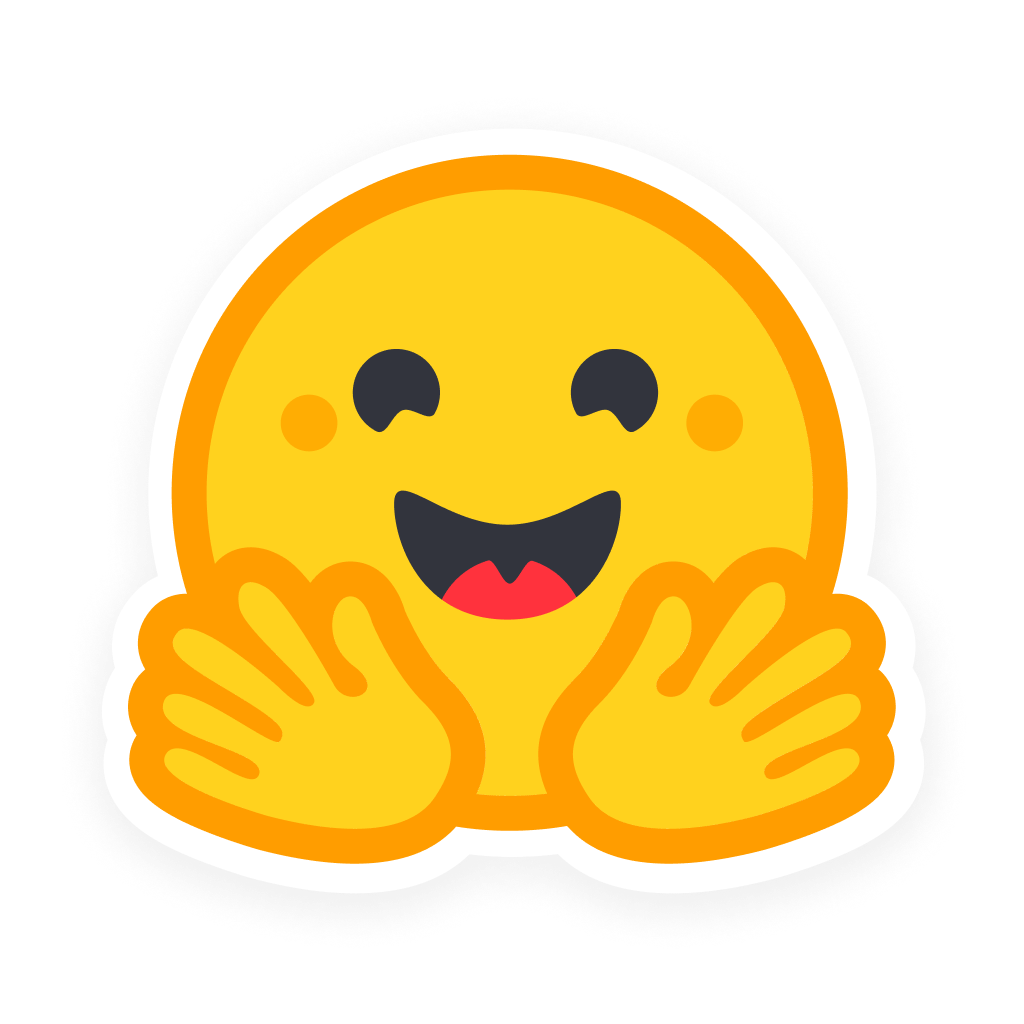}}\ \href{https://huggingface.co/datasets/qinzixuan/Entity-Bench}{\texttt{Dataset}}
}

\begin{document}
\maketitle

\begin{abstract}
Prompted to depict a maraca, FLUX.1-dev can render a realistic-looking pear. Can we anticipate such entity hallucinations before generating an image?
We introduce a weight-space agent that autonomously discovers training-free detectors for text-to-image models by inspecting weights, tracing activations, and testing mechanistic hypotheses.
When an intervention in FLUX.1-dev turns a bearded iris into a bearded man, the agent recovers the iris by restoring 256 text-gate channels in one block.
Seven language model agents discover 229 eligible detectors across three generators without access to failure scores.
We pool the frozen detectors across agents and select one per generator using 200 labeled validation entities.
On Entity Bench, our human-rated benchmark, these detectors achieve a mean AUROC of 0.832.
For low versus high failure scores, their AUROCs reach 0.955 on FLUX.1-dev, 0.975 on Stable Diffusion~3.5 Medium, and 0.964 on FLUX.2-klein-base-4B.
All three estimate risk within the first denoising step, achieving \mbox{22.8--34.0$\times$} speedups over single-image CLIP and SigLIP~2 evaluation pipelines.
Even without seeing prompts or images during discovery, agents identify FLUX.2 detectors achieving low-vs.-high AUROCs of up to 0.939 through static weight analysis alone and 0.980 with anonymous forward passes.
\end{abstract}

\section{Introduction}
\label{sec:introduction}

Text-to-image (T2I) generators~\citep{flux2024,esser2024sd3,sd35medium2024,flux2_2025} are capable of synthesizing photorealistic images from complex prompts, but they frequently render the requested entity as a different one (\textit{e.g.}, generating a pear when prompted for a maraca), a failure that is referred to as \emph{entity hallucination}~\citep{chen2023reimagen,samuel2024seedselect,huang2026kitten}.

Most existing methods detect entity hallucination after the image is generated, using image--text embedding similarity~\citep{hessel2021clipscore,tschannen2025siglip2}, visual question answering~\citep{hu2023tifa,cho2024dsg,huang2025factualbench,lim2025ihalla}, or caption-based uncertainty estimation~\citep{franchi2025punc}.
However, these evaluators can detect a failure only after the full image has been generated.
Another line of work predicts failures from internal states before generation completes.
HEaD+ detects multi-object omissions from early activations~\citep{betti2026head}.
Probe-Select and Diffusion Probe train lightweight probes on early denoiser features and cross-attention maps, respectively, to predict final image quality~\citep{guo2026probeselect,huang2026diffusionprobe}.
\citet{baek2026omission} train linear probes on concept-token keys in FLUX.1-dev to predict concept omission.
However, these detectors are manually designed by researchers, which is difficult for entity hallucination in large T2I generators such as FLUX.1-dev, whose 12 billion parameters span 57 Transformer blocks.

Recent work suggests a way to automate this process.
Frontier language models can inspect and edit the weights of small diffusion models, policies, and language models without gradient-based training~\citep{takehi2026sparks,goworek2026replicating,hu2026exploring,zhang2026robots,gao2026diffusionediting}.
However, whether such agents can discover failure signals in billion-parameter generators remains unexplored.

\begin{figure*}[t]
  \centering
  \includegraphics[width=\textwidth]{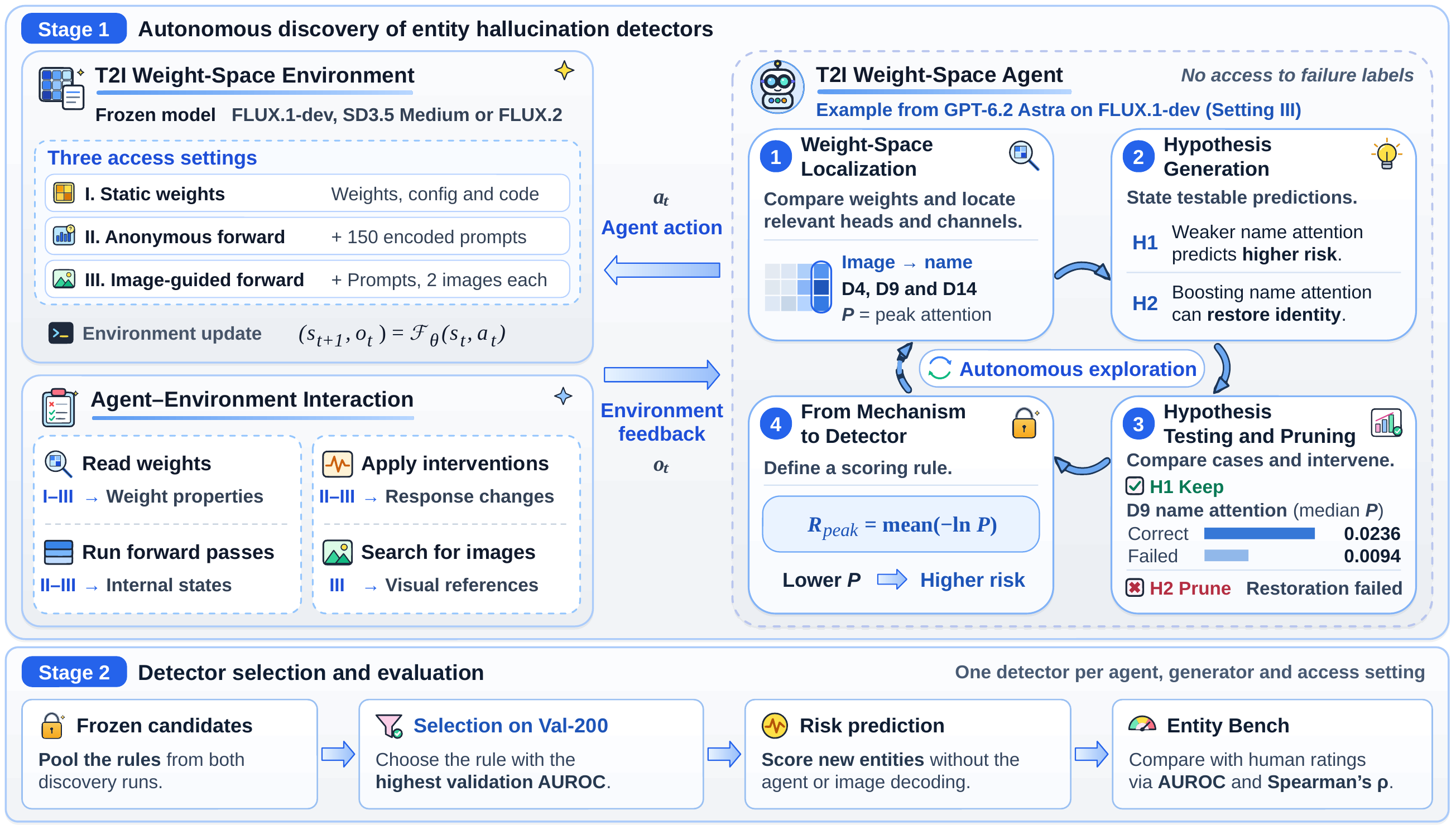}
  \caption{Autonomous discovery and evaluation of entity hallucination detectors. \textbf{Stage~1.} The T2I weight-space agent discovers training-free detectors and freezes their scoring rules. 
  \textbf{Stage~2.} For each agent and generator, we select the detector with the highest AUROC on Val-200 and evaluate it on Entity Bench.}
  \label{fig:astra-overview}
\end{figure*}

We propose a \textbf{T2I weight-space agent} that autonomously discovers entity hallucination detectors from the weights and internal computations of a frozen T2I generator.
As shown in Figure~\ref{fig:astra-overview}, we formulate \textbf{detector discovery as autonomous research in a T2I weight-space environment}, which exposes the weights, configuration, and source code of the generator together with an unlabeled development set and an execution sandbox.
Within a given research time budget, the agent reads weights, runs forward passes, performs mechanistic interventions, and retrieves necessary reference images.
Through these actions, the agent localizes candidate components potentially associated with entity hallucination, formulates and verifies hypotheses, and synthesizes the identified mechanisms into explicit scoring functions that serve as candidate detectors.
Upon completion of discovery, a labeled validation set is used to only select a single detector from a small pool of the frozen candidates.
The selected detector then estimates the hallucination risk of unseen entities at inference without invoking the agent or any external evaluator.

We evaluate seven frontier LLM agents on Stable Diffusion~3.5 (2.5B), FLUX.2-klein (4B) and FLUX.1-dev (12B) using Entity Bench, a human-rated benchmark of over 1,500 entities built from T2I-FactualBench~\citep{huang2025factualbench} and KITTEN~\citep{huang2026kitten}.
Experimental results demonstrate that \textbf{discovered detectors accurately identify entity hallucinations in early denoising steps}.
On the full Entity Bench, the strongest selected detectors reach AUROCs of 0.866 on Stable Diffusion~3.5 (no denoising), 0.822 on FLUX.2-klein (first step), and 0.814 on FLUX.1-dev (first step), giving up to 0.975, 0.966, and 0.955 on clear-cut faithful vs.\ hallucinated cases.

More broadly, our T2I weight-space environment and agent establish the first autonomous research paradigm for early-step entity hallucination detection in billion-parameter T2I generators.
Within this environment, LLM agents investigate frozen models autonomously, forming hypotheses, running controlled experiments far more efficiently than manual analysis to accelerate mechanistic discovery in large neural networks.
On FLUX.1-dev, for example, an agent independently traces entity hallucination to image-to-name attention, cross-stream text-to-image transfer, and CLIP-modulated text feed-forward gates, verifying their roles through causal interventions.
Looking ahead, we envision autonomous weight-space agents extending beyond entity hallucination to broader failure modes and modalities, scaling mechanistic understanding and model improvement to more foundation models.

\section{Problem Formulation \& Method Overview}
\label{sec:problem}
In this section, we first define the generators we study and then formalize entity hallucination detection.

\paragraph{T2I Generator.}
Let $G_\theta$ be a pretrained T2I generator with frozen parameters $\theta$, implemented as a diffusion or flow-matching model. 
Given a text prompt containing an entity $e$, the text encoders of $G_\theta$ produce a condition $c(e)$, from which $G_\theta$ generates an image $I_s(e)$ through $K$ denoising steps ($k=0,\ldots,K-1$), where the random seed $s$ indexes the stochastic generation run.

We study diffusion or flow-matching models for two reasons: (i) they represent leading open-source T2I models \citep{esser2024sd3,flux2024}, and
(ii) their iterative generation process exposes internal states step-by-step, and early states already carry signals predictive of the final output \citep{betti2026head,huang2026diffusionprobe,baek2026omission}, which makes it possible to estimate hallucination risk early.
Appendix~\ref{app:bench-generation} lists the three T2I models and the generation settings used for each.

\paragraph{Entity Hallucination Detection.}
\emph{Entity hallucination} in T2I generation refers to the failure of the generated image $I_s(e)$ to faithfully depict the real-world entity $e$ specified in the prompt \citep{lim2025ihalla,huang2026kitten,huang2025factualbench}. 
Given a generator $G_\theta$ and an entity $e$, our goal is to estimate the hallucination risk of $G_\theta$ for $e$ using only the generator's weights and internal states, without generating the final image or consulting an external evaluator.

\paragraph{Method Overview.} We formulate the design of entity hallucination detectors as an autonomous research problem.
As illustrated in Figure~\ref{fig:astra-overview}, our framework comprises three key components:
(i) a \emph{T2I weight-space environment} (\S\ref{sec:environment}) that provides controlled access to the generator's weights, source code, and internal computations,
(ii) a \emph{weight-space agent} (\S\ref{sec:agent}) that formulates mechanistic hypotheses, designs experiments, and interprets experimental results, and
(iii) an \emph{autonomous detector discovery process} (\S\ref{sec:discovery}) through which the agent iteratively tests and refines its hypotheses and translates its findings into executable hallucination detectors.

\section{T2I Weight-Space Environment}
\label{sec:environment}

\subsection{Environment Definition}
We construct a T2I weight-space environment in which an agent autonomously conducts research on $G_\theta$ to discover entity hallucination detectors. The T2I weight-space environment consists of the following components:
\begin{itemize}
    \item \textbf{Model Weights.} The frozen parameters $\theta$ of the target generator $G_\theta$.
    \item \textbf{Model Configuration.} The configuration files specifying the architecture and hyperparameters of $G_\theta$.
    \item \textbf{Source Code.} The implementation of the model architecture and generation process.
    \item \textbf{Development Set.} An unlabeled set $\mathcal{E}_{\mathrm{dev}}$ consisting of 150 entities(each paired with its prompt, encoded condition $c(e)$, and two generated images with seeds) disjoint from the validation and test sets, provided for autonomous experimentation.
    \item \textbf{Execution Sandbox.} An isolated workspace where the agent executes Python code, conducts experiments, and stores intermediate results and execution logs.
    \item \textbf{Research Budget.} A total of 120 minutes for the agent to conduct a single autonomous research process on $G_\theta$.
\end{itemize}

\subsection{Agent Actions} 
We define an action $a_t \in \mathcal{A}$ as any interaction with the weight-space environment permitted under the agent's access setting.

Specifically, these actions fall into four categories:
(1)~\textbf{Read Weight.}
The agent reads the frozen parameters $\theta$, model configuration, and architecture source code.
It performs matrix multiplications and numerical decompositions on the weights and compares weight properties across layers, attention heads, and channels.
(2)~\textbf{Forward Execution.}
Given $c(e)$ and random seeds $s$, the agent runs full or partial forward passes of $G_\theta$ to record internal states across layers and denoising steps, and replays matched seeds or completes denoising to decode images $I_s(e)$.
(3)~\textbf{Mechanistic Intervention.}
The agent performs controlled interventions on internal computations during forward passes, such as masking attention heads, perturbing gates, or swapping hidden states, while keeping $\theta$ frozen.
(4)~\textbf{Visual Search.}
The agent may search the web for reference images of the named entities.

\subsection{Environment Feedback}
In response to each action $a_t$, the environment returns different feedback to guide hypothesis formulation and verification.

Correspondingly, the environment feedback takes four forms.
(1)~\textbf{Weight Properties.}
Statistical and geometric measurements of model parameters $\theta$ reveal regularities in the parameter space, such as dominant singular directions and concentrated weight distributions.
(2)~\textbf{Forward-Pass States.}
Intermediate activations, attention patterns, and denoising trajectories reveal how the internal states of $G_\theta$ vary across text conditions $c(e)$ and random seeds $s$.
(3)~\textbf{Intervention Effects.}
Intervention effects are measured by comparing the internal states or generated images of $G_\theta$ with and without an intervention, using the same random seed $s$ and holding all inputs fixed except those targeted by the intervention.
These effects reveal how individual components contribute to the generation of the requested entity.
(4)~\textbf{Visual References.}
Retrieved images of an entity $e$ provide visual references for assessing whether $G_\theta$ faithfully depicts $e$.

\section{T2I Weight-Space Agent}
\label{sec:agent}
\subsection{Agent Definition}
A T2I weight-space agent is an LLM-powered agent that autonomously conducts research in the weight-space environment $\mathcal{E}_\theta$ (\S\ref{sec:environment}) to discover entity hallucination detectors for $G_\theta$.
The agent receives a task prompt $p$ specifying the research objective, available resources, experimental constraints, and expected outputs.

At each interaction step $t$, the agent selects an action $a_t \in \mathcal{A}$ based on the task prompt $p$ and the history of previous actions and observations.
The environment executes $a_t$ and returns an observation $o_t \in \mathcal{O}$, which informs the agent's subsequent decisions.
The agent autonomously determines which components to investigate, which hypotheses to propose, and which experiments to conduct.
Throughout the investigation, the agent has no access to ground-truth hallucination labels and is prohibited from modifying $\theta$.

\subsection{Autonomous Detector Discovery}\label{sec:discovery}
By analyzing agent trajectories across experiments on different T2I generators, we can roughly identify four stages of autonomous detector discovery: weight-space localization, hypothesis generation, hypothesis testing and pruning, and detector construction (Figure~\ref{fig:astra-overview}, Stage~1).
Below, we describe each stage in turn.

\paragraph{1.~Weight-Space Localization.}
Given the vast parameter space of $G_\theta$, the agent primarily employs \emph{Read Weight} and \emph{Forward Execution} to explore the weight space.
Based on the resulting feedback \emph{Weight Properties} and \emph{Forward-Pass States}, the agent narrows its search to candidate components and computational pathways potentially associated with entity hallucination.
For example, in FLUX.1-dev, the agent identifies image-to-name attention in dual-stream blocks $D_4$, $D_9$, and $D_{14}$ as a candidate signal.
\paragraph{2.~Hypothesis Generation.}
Given the candidate components and computational pathways identified in the previous stage, the agent generates hypotheses about how they may contribute to entity hallucination.
For example, the agent may generate two hypotheses: (H1) weaker name attention indicates higher hallucination risk, and (H2) strengthening name attention can correct entity hallucinations.
Note that the agent autonomously determines the number of hypotheses to generate.
\paragraph{3.~Hypothesis Testing and Pruning.}
To test its hypotheses, the agent selectively employs \emph{Forward Execution}, \emph{Mechanistic Intervention}, and \emph{Visual Search}, then retains supported hypotheses and revises or discards unsupported ones.
For example, the agent observes weaker name attention for hallucinated entities, but increasing name attention odds by $16\times$ fails to recover any of the failed images thus discarding this hypothesis.
\paragraph{4.~Mechanism Identification and Detector Construction.}
The agent integrates experimental evidence from multiple related hypotheses to identify the underlying mechanisms of entity hallucination.
According to the identified mechanism, the agent selects relevant components, defines measurements across denoising steps, and combines these measurements into a training-free scoring function that serves as a hallucination detector.
For example, by jointly considering the results of H1 and H2, the agent finds that name attention is predictive of entity hallucination, yet increasing it alone is insufficient to recover entity identity.
The resulting detector \(R_{\mathrm{peak}}\) measures the negative log of peak name attention averaged across three blocks and two random seeds at denoising step~0.

The four stages form an iterative loop in which the agent may revisit earlier stages to refine existing detectors or discover new ones.
Through this iterative process, the agent produces a set of candidate detectors $\mathcal{D}=\{f_1, f_2, \ldots, f_m\}$.

\subsection{Detector Selection and Inference}
\paragraph{Detector Selection.}
Given the candidate detectors $\mathcal{D}$ discovered by the agent, we evaluate each detector on a labeled validation set $\mathcal{V}$ and select the one that achieves the highest AUROC:
\begin{equation}
    f^* = \arg\max_{f \in \mathcal{D}} \mathrm{AUROC}(f, \mathcal{V}).
    \label{eq:detector-selection}
\end{equation}
\paragraph{Detector Inference.}
Given an unseen entity $e$, the selected detector $f^*$ computes its hallucination risk score directly from the target generator $G_\theta$:
\begin{equation}
    r(e) = f^*(G_\theta, c(e)),
    \label{eq:scoring-rule}
\end{equation}
where higher scores indicate greater hallucination risk.
Depending on the selected detector, inference may require only static weight projections or additional forward passes through $G_\theta$.
The entire inference process requires no image decoding, external evaluators, or further interaction with the agent.

\begin{figure*}[!t]
  \centering
  \includegraphics[width=\textwidth]{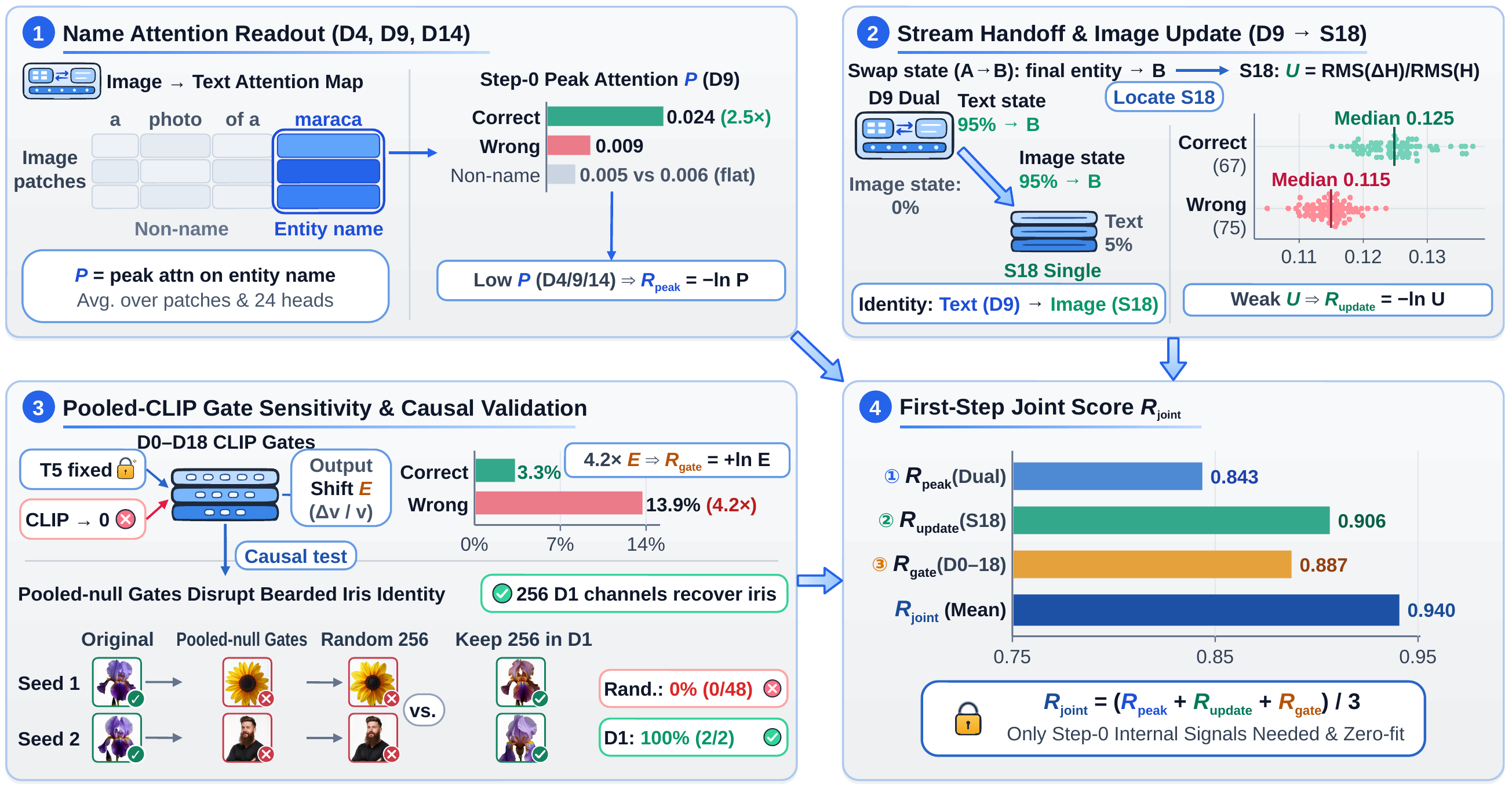}
  \caption{GPT-6.2 Astra's discovered detector for FLUX.1-dev (12B). \textbf{(1)~Name attention readout.} Image patches attend less to entity names on failures. \textbf{(2)~Stream handoff and image update.} State swaps trace identity information from the text stream at $D_9$ to the image stream at $S_{18}$, where smaller updates predict higher risk. \textbf{(3)~Pooled-CLIP gate sensitivity.} Removing pooled-CLIP modulation of the text gates changes velocity more for failures (13.9\% vs.\ 3.3\%). Restoring 256 selected channels at $D_1$ recovers the bearded iris for both seeds, while random channels fail in all 48 trials. \textbf{(4)~First-step joint score.} Val-200 selects $R_{\mathrm{joint}}$, which averages the three component scores and achieves AUROCs of 0.940 on low vs.\ high FS and 0.801 on the full benchmark.}
  \label{fig:flux1-s03-rjoint}
\end{figure*}

\section{Representative Detector Discovered by Weight-Space Agent}
To illustrate how weight-space agents autonomously discover entity hallucination detectors, we walk through one representative detector($R_{\mathrm{joint}}$, Figure~\ref{fig:flux1-s03-rjoint}).
We organize the agent's iterative investigation into the four stages described in (\S\ref{sec:discovery}), tracing three related computational pathways.
Full analyses are provided in Appendix~\ref{app:detector-details}.

\paragraph{Setting.}
We run GPT-6.2 Astra (xhigh) on FLUX.1-dev, a 12B-parameter DiT generator conditioned on T5 token embeddings and a pooled CLIP embedding, sampling images in 32 denoising steps.
Its architecture comprises 19 dual-stream blocks ($D_0$--$D_{18}$), where separate text and image streams interact via joint attention, followed by 38 single-stream blocks ($S_0$--$S_{37}$) over the concatenated sequence.
We run two independent 120-minute sessions, each producing a set of frozen candidate detectors.

\paragraph{Stage~1: Name Attention, Cross-Stream Information Transfer, and CLIP Gating as Candidate Components and Pathways.}
For each entity $e \in \mathcal{E}_{\mathrm{dev}}$, the agent examines the two images $I_s(e)$ generated by $G_\theta$ under different random seeds $s$ and independently assesses whether they faithfully depict $e$, with the option of retrieving real-world reference images through \emph{Visual Search}.

To identify internal components associated with entity hallucination, the agent first investigates how image tokens attend to entity-name tokens.
Through \emph{Forward Execution} with the corresponding conditions $c(e)$ and random seeds $s$, it compares image-to-name attention between faithful and hallucinated entities across dual-stream blocks.
It observes little difference at $D_0$, but a clear gap emerges at $D_4$, $D_9$, and $D_{14}$.
At $D_9$, the median peak attention to entity-name tokens is 0.0236 for faithful entities and 0.0094 for hallucinated ones, while attention to non-name prefix tokens remains nearly identical (0.0052 vs.\ 0.0055).

Second, given FLUX.1-dev's transition from dual-stream blocks ($D_0$--$D_{18}$) to single-stream blocks ($S_0$--$S_{37}$), the agent inspects intermediate text and image states across depth to localize where entity identity transfers from the text stream into the image stream and how strongly the receiving single-stream blocks update the image state.

Third, the agent investigates how the pooled CLIP embedding influences entity generation.
By examining the architecture of $G_\theta$, it identifies the text feed-forward gates across dual-stream blocks $D_0$--$D_{18}$ as the components through which the pooled CLIP embedding modulates text representations.

\paragraph{Stage~2: Hypotheses on Weak Name Attention, Small Image Updates, and High CLIP Gate Sensitivity as Indicators of Entity Hallucination.}
Based on the candidate components and computational pathways identified in Stage~1, the agent generates three hypotheses.

Regarding name attention, the agent hypothesizes that weak attention from image tokens to entity-name tokens in $D_4$, $D_9$, and $D_{14}$ prevents the image stream from acquiring the information needed to depict the requested entity $e$, thereby leading to entity hallucination.

For cross-stream information transfer, the agent hypothesizes that, as entity information shifts from the text stream to the image stream, weaker updates to the resulting image representations may indicate a higher risk of entity hallucination.

The agent also hypothesizes that the pooled CLIP embedding encodes the fine-grained identity of $e$ through the text feed-forward gates, and that excessive sensitivity to this modulation indicates unstable entity identity.

\paragraph{Stage~3: Testing and Pruning Hypotheses via Attention Scaling, State Swapping, and Gate Replacement.}
The agent tests each hypothesis by combining correlational evidence from \emph{Forward Execution} with causal evidence from \emph{Mechanistic Intervention}, and retains, revises, or discards it accordingly.

\emph{(1)~Name attention readout.} To identify the source of weaker name attention, the agent uses Shapley values to disentangle the contributions of queries and keys across 54 entity pairs matched by name length and domain. 
It finds that entity-name keys account for 84.1\% of the gap in log peak attention at \(D_9\). 
The agent then tests whether manipulating attention strength alters generation outcomes.
A $16\times$ increase in name-attention odds corrects none of the observed identity errors, while a $16\times$ decrease preserves all faithful depictions.
\textbf{Weak name attention predicts entity hallucination, but its strength alone cannot fully explain identity failures.}

\emph{(2)~Stream handoff and image update.}
Because scaling name attention alone does not explain identity failures, the agent tests its second hypothesis on how entity information is incorporated into image representations.
To locate this transfer, the agent swaps text or image states between donor and recipient prompts under identical initial noise and compares the resulting final latent with their original latents.
At $D_9$, text-state swaps favor the donor in 95\% of trials, compared with 0\% for image-state swaps.
By $S_{18}$, image-state swaps favor the donor in 95\% of trials, compared with only 5\% for text-state swaps.
\textbf{The dominant influence on generation thus shifts from text to image states as the network deepens.}

With entity information largely incorporated into the image stream by $S_{18}$, the agent asks whether this block responds differently to faithful and hallucinated entities.
It quantifies the strength of the residual update relative to the input state and observes a smaller median update for hallucinated entities (0.1150 vs.\ 0.1249).
\textbf{Weaker image-state updates at $S_{18}$ are associated with higher entity hallucination risk.}

\emph{(3)~Pooled-CLIP gate modulation.}
Turning to its third hypothesis, the agent examines how global text conditioning shapes the textual representations being transferred.
In FLUX.1-dev, the pooled CLIP embedding modulates the text feed-forward gates, controlling how strongly each block updates its text representations.
To isolate this pathway, the agent replaces the gates across $D_0$--$D_{18}$ with those computed from a zero pooled CLIP embedding, keeping T5 embeddings and all other modulations fixed.
It measures gate sensitivity through the relative change in predicted velocity at denoising step~0.
Hallucinated entities exhibit a $4.2\times$ larger median velocity shift than faithful ones (13.87\% vs.\ 3.33\%).
Restricting the intervention to entity-name positions preserves much of this difference (9.67\% vs.\ 2.27\%).

To determine whether this pathway causally influences entity identity, the agent applies the same gate replacement throughout denoising. Across two seeds, a faithfully generated \emph{bearded iris} becomes a sunflower and a bearded man, respectively.
The agent progressively narrows down the responsible components and finds that restoring just 256 selected gate channels in $D_1$ recovers the iris identity under both seeds.
In contrast, 24 random sets of 256 channels each fail to recover the iris identity across all 48 trials (two seeds per set).
\textbf{Pooled CLIP modulation can play a causal role in shaping fine-grained entity identity, and greater sensitivity to this modulation signals higher hallucination risk.}

\paragraph{Stage~4: A Joint Detector.}
The agent concludes that image-to-name attention provides a predictive readout of entity grounding, the image-state update at $S_{18}$ reflects entity consolidation after the cross-stream handoff, and the pooled CLIP text gates causally regulate fine-grained identity.

It measures these three signals at denoising step~0 over a fixed pair of random seeds $s \in \mathcal{S}_{\mathrm{seed}}$ ($|\mathcal{S}_{\mathrm{seed}}|=2$): the peak image-to-name attention $P_{\ell,s}$ in block $\ell \in \{D_4, D_9, D_{14}\}$, the relative image-state update $U_s$ at $S_{18}$, and the relative velocity shift $E_s$ caused by replacing the text feed-forward gates in $D_0$--$D_{18}$ with their pooled-null values.
Averaging the three log-scale scores with equal weights yields
\begin{equation}
\begin{aligned}
R_{\mathrm{peak}} &= -\frac{1}{3|\mathcal{S}_{\mathrm{seed}}|}\sum_{\ell}\sum_{s} \ln P_{\ell,s}, \\
R_{\mathrm{update}} &= -\frac{1}{|\mathcal{S}_{\mathrm{seed}}|}\sum_{s} \ln U_s, \\
R_{\mathrm{gate}} &= \frac{1}{|\mathcal{S}_{\mathrm{seed}}|}\sum_{s} \ln E_s, \\
R_{\mathrm{joint}} &= \tfrac{1}{3}\bigl(R_{\mathrm{peak}} + R_{\mathrm{update}} + R_{\mathrm{gate}}\bigr),
\end{aligned}
\label{eq:case-rjoint}
\end{equation}
where weaker name attention, smaller image updates, and higher gate sensitivity indicate higher risk.
Scoring a new entity requires only four step-0 forward passes---one native pass and one gate-replaced pass per seed---with no image decoding or external evaluator.

\section{Experiments}
\label{sec:probes}
\subsection{Entity Bench and Evaluation Protocol}
\label{sec:entity-bench}

We evaluate the frozen detectors on \emph{Entity Bench}, constructed from the Single Knowledge Concept Memorization (SKCM) subset of T2I-FactualBench \citep{huang2025factualbench} and KITTEN \citep{huang2026kitten}.
For each generator $g$ and entity $e$, a human annotator rates five generated images from 1 (incompatible subject) to 5 (full match), abstaining when identity is unassessable.
Letting $V_{g,e}$ index rated images with scores $q_i$ ($|V_{g,e}|\geq 3$), we define the entity's \emph{failure score} (FS) as
\begin{equation}
  \mathrm{FS}_g(e)=\frac{1}{|V_{g,e}|}\sum_{i\in V_{g,e}}\frac{5-q_i}{4}.
  \label{eq:failure-score}
\end{equation}
After filtering ambiguous names (Appendix~\ref{app:entity-bench}), the \emph{full} view contains 1,562 entities for FLUX.1-dev and 1,520 each for Stable Diffusion~3.5 Medium and FLUX.2-klein-base-4B.
Ratings are highly consistent, reaching quadratically weighted $\kappa=0.85$ against a second human annotator and $\kappa=0.89$ against an AI audit (Appendix~\ref{app:rating-audit}).

We also evaluate a \emph{low-vs.-high} view contrasting faithful depictions ($\mathrm{FS}\leq 0.2$) against clear hallucinations ($\mathrm{FS}\geq 0.8$).
Intermediate scores ($0.2 < \mathrm{FS} < 0.8$) typically reflect partial matches where the generator captures a coarse category or head word (e.g., an ordinary egg for \emph{century egg}) while missing entity-defining details.
The low-vs.-high view is therefore essential for measuring how cleanly a detector separates reliable depictions from clear hallucinations without conflating them with partial matches, whereas the full view evaluates ranking across all entities.
For each agent--generator pair, we select the frozen detector with the highest AUROC on a disjoint 200-entity validation set (Val-200, Appendix~\ref{app:val-selection}) and evaluate it on both views.

\paragraph{Metrics.}
We compute AUROC with $\mathrm{FS}\geq 0.5$ as the positive class on the full view and $\mathrm{FS}\geq 0.8$ as the positive class on the low-vs.-high view. Tied positive--negative pairs receive half credit. Spearman's $\rho$ compares predicted risk with continuous FS within each evaluation subset, using average ranks for ties. We report both metrics on SKCM, KITTEN, and their union (Overall).

\paragraph{Baselines.}
We compare against CLIP cosine similarity~\citep{hessel2021clipscore}, SigLIP~2~\citep{tschannen2025siglip2}, and PUNC (ROUGE-L)~\citep{franchi2025punc}.
Our heuristics use entity token count~\citep{caron2024generative}, mean entity attention~\citep{chefer2023attend}, CFG or empty-prompt velocity norm~\citep{ho2022classifierfree}, and cross-seed latent distance~\citep{tang2024words}.
On Val-200, we train linear probes on text embeddings~\citep{conneau2018probing} and step-0 DiT states~\citep{alain2016probes}, along with adapted versions of Probe-Select~\citep{guo2026probeselect}, the OSI key probe~\citep{baek2026omission}, and Diffusion Probe~\citep{huang2026diffusionprobe} (Appendix~\ref{app:probe-adaptations}).

\paragraph{Generators and agents.}
We evaluate three flow-matching diffusion Transformers with distinct text-conditioning designs: FLUX.1-dev (12B), Stable Diffusion~3.5 Medium (2.5B), and FLUX.2-klein-base-4B (Appendix~\ref{app:bench-generation}).
We instantiate the weight-space agent with seven models from two families: five GPT models (GPT-6 Sol, GPT-6.2 Sol, GPT-6 Astra, GPT-6.2 Astra, and GPT-6.3 Astra) using xhigh reasoning effort, and two Gemini models (Gemini~4 Neon and Gemini~4 Carbon) using high reasoning effort.
For each agent--generator pair, we run two independent 120-minute discovery sessions in the full environment (\S\ref{sec:environment}).

\subsection{Main Detection Results Across Generators}
\label{sec:results-main}

Tables~\ref{tab:bench120-sd35medium}--\ref{tab:bench120-flux1dev} report Entity Bench results for all 21 agent--generator pairs.

\paragraph{Pre-generation detection across architectures.}
Across all three diffusion Transformers, weight-space discovery yields training-free detectors that rival post-generation evaluators without decoding an image or calling an external model.
On FLUX.1-dev (Table~\ref{tab:bench120-flux1dev}), all seven selected detectors require only step~0, reaching up to 0.955 low-vs.-high and 0.814 full-view AUROC and consistently beating PUNC.
On Stable Diffusion~3.5 Medium (Table~\ref{tab:bench120-sd35medium}), the strongest detector reaches 0.975/0.866 with zero denoising steps, exceeding both CLIP and SigLIP~2 on both views.
On FLUX.2-klein-base-4B (Table~\ref{tab:bench120-flux2klein4b}), early-step detectors reach up to 0.966 on the low-vs.-high view and 0.822 on the full view.

\paragraph{Comparison with heuristics and probes.}
Simple heuristics do not transfer reliably across architectures: step-0 CFG velocity norm drops from 0.944 low-vs.-high AUROC on FLUX.2 to chance level (0.509) on Stable Diffusion~3.5 Medium.
On low vs.\ high FS, the best Val-200-selected detector for each generator outperforms the strongest of the five supervised probes by 0.023--0.026 AUROC.
On the full view, the best detector for each generator leads all probes on Stable Diffusion~3.5 Medium (0.866 vs.\ 0.858), ties the 16-step OSI probe on FLUX.1-dev using only step~0 (0.814 vs.\ 0.820 for the DiT probe), and trails the 25-step OSI probe on FLUX.2 by 0.018 (0.822 vs.\ 0.840)---all without fitting any parameters.

Each detector computes an explicit risk score from interpretable model components (Eq.~\ref{eq:case-rjoint} and Appendix~\ref{app:detector-details}). Five of the six detectors profiled in \S\ref{sec:analysis-cost} reduce latency more than tenfold relative to generating and scoring a single image.
We analyze restricted access in \S\ref{sec:analysis-access} and validation selection in \S\ref{sec:analysis-validation}.

\begin{table*}[tp]
\centering
\begingroup
\small
\setlength{\tabcolsep}{2.4pt}
\renewcommand{\arraystretch}{0.97}
\newcommand{\metricpair}{\makebox[2.25em]{AUC} & \makebox[2.25em]{$\rho$}}
\resizebox{\textwidth}{!}{%
\begin{tabular}{@{}l@{\hspace{0.9em}}*{6}{c}@{\hspace{1.1em}}*{6}{c}@{}}
\toprule
& \multicolumn{6}{c}{\shortstack{\textbf{Low vs.\ High FS}\\$\mathrm{FS}\leq0.2$ vs.\ $\mathrm{FS}\geq0.8$ ($n=431$)}}
& \multicolumn{6}{c}{\shortstack{\textbf{Full Entity Bench}\\$\mathrm{FS}\in[0,1]$ ($n=1{,}520$)}} \\
\cmidrule(lr){2-7}\cmidrule(lr){8-13}
& \multicolumn{2}{c}{\textbf{Overall}} & \multicolumn{2}{c}{SKCM} & \multicolumn{2}{c}{KITTEN}
& \multicolumn{2}{c}{\textbf{Overall}} & \multicolumn{2}{c}{SKCM} & \multicolumn{2}{c}{KITTEN} \\
\textbf{Method} & \metricpair & \metricpair & \metricpair & \metricpair & \metricpair & \metricpair \\
\midrule
\multicolumn{13}{@{}l}{\emph{Post-generation baselines}} \\
CLIP cosine \citep{hessel2021clipscore} & 0.947 & 0.706 & 0.947 & 0.691 & 0.944 & 0.752 & 0.829 & 0.590 & 0.828 & 0.586 & 0.836 & 0.614 \\
PUNC (ROUGE-L) \citep{franchi2025punc} & 0.861 & 0.647 & 0.847 & 0.627 & 0.937 & 0.755 & 0.732 & 0.415 & 0.728 & 0.397 & 0.745 & 0.517 \\
SigLIP~2 \citep{tschannen2025siglip2} & 0.953 & 0.725 & 0.954 & 0.717 & 0.948 & 0.750 & 0.819 & 0.608 & 0.819 & 0.599 & 0.820 & 0.649 \\
\midrule
\multicolumn{13}{@{}l}{\emph{Simple prompt and internal baselines}} \\
Entity token count\textsuperscript{0} & 0.671 & 0.230 & 0.630 & 0.178 & 0.853 & 0.505 & 0.640 & 0.249 & 0.613 & 0.199 & 0.748 & 0.443 \\
Mean entity attention\textsuperscript{\ensuremath{\dagger}} & 0.773 & 0.456 & 0.804 & 0.481 & 0.583 & 0.171 & 0.600 & 0.220 & 0.630 & 0.259 & 0.408 & $-0.027$ \\
CFG velocity norm\textsuperscript{\ensuremath{\dagger}} & 0.509 & 0.017 & 0.497 & 0.009 & 0.583 & 0.068 & 0.458 & $-0.020$ & 0.454 & $-0.030$ & 0.489 & 0.072 \\
Multi-seed latent distance & 0.374 & $-0.148$ & 0.364 & $-0.161$ & 0.406 & $-0.114$ & 0.435 & $-0.129$ & 0.445 & $-0.130$ & 0.389 & $-0.104$ \\
\midrule
\multicolumn{13}{@{}l}{\emph{Supervised probes trained on Val-200}} \\
Linear probe (mean + pooled)\textsuperscript{0} & 0.949 & 0.688 & 0.938 & 0.674 & 0.993 & 0.757 & 0.858 & 0.583 & 0.850 & 0.563 & 0.881 & 0.659 \\
Linear probe (DiT D22, step 0)\textsuperscript{\ensuremath{\dagger}} & 0.854 & 0.540 & 0.832 & 0.526 & 0.947 & 0.642 & 0.787 & 0.471 & 0.764 & 0.432 & 0.876 & 0.622 \\
Probe-Select (adapted)\textsuperscript{\ensuremath{\ddagger}} & 0.899 & 0.607 & 0.885 & 0.608 & 0.962 & 0.663 & 0.768 & 0.485 & 0.754 & 0.448 & 0.825 & 0.634 \\
OSI key probe (adapted) & 0.923 & 0.644 & 0.910 & 0.642 & 0.970 & 0.705 & 0.821 & 0.552 & 0.807 & 0.519 & 0.859 & 0.668 \\
Diffusion Probe (adapted)\textsuperscript{\ensuremath{\ddagger}} & 0.573 & 0.158 & 0.545 & 0.121 & 0.696 & 0.325 & 0.616 & 0.188 & 0.604 & 0.141 & 0.661 & 0.385 \\
\midrule
\multicolumn{13}{@{}l}{\emph{Agent detectors selected on Val-200}} \\
GPT-6 Sol\textsuperscript{0} & 0.961 & 0.696 & 0.955 & 0.694 & 0.990 & 0.713 & 0.829 & 0.638 & 0.821 & 0.620 & 0.860 & 0.722 \\
GPT-6.2 Sol & 0.774 & 0.403 & 0.758 & 0.375 & 0.842 & 0.552 & 0.713 & 0.355 & 0.688 & 0.315 & 0.813 & 0.500 \\
GPT-6 Astra & 0.871 & 0.612 & 0.869 & 0.619 & 0.880 & 0.574 & 0.707 & 0.389 & 0.711 & 0.393 & 0.697 & 0.395 \\
GPT-6.2 Astra\textsuperscript{\ensuremath{\ddagger}} & 0.857 & 0.559 & 0.839 & 0.538 & 0.938 & 0.662 & 0.748 & 0.417 & 0.741 & 0.396 & 0.774 & 0.517 \\
GPT-6.3 Astra\textsuperscript{0} & 0.955 & 0.698 & 0.949 & 0.689 & 0.986 & 0.738 & 0.807 & 0.612 & 0.803 & 0.597 & 0.826 & 0.684 \\
Gemini 4 Carbon\textsuperscript{0} & \textbf{0.975} & \textbf{0.733} & 0.972 & 0.733 & 0.987 & 0.727 & \textbf{0.866} & \textbf{0.674} & 0.862 & 0.662 & 0.888 & 0.744 \\
Gemini 4 Neon\textsuperscript{\ensuremath{\ddagger}} & 0.952 & 0.707 & 0.945 & 0.702 & 0.978 & 0.735 & 0.781 & 0.555 & 0.777 & 0.536 & 0.799 & 0.644 \\
\bottomrule
\end{tabular}}
\endgroup
\caption{\textbf{Stable Diffusion 3.5 Medium (2.5B).} Bold marks the best agent scores in each Overall column. Superscripts $0$, $\dagger$, and $\ddagger$ denote 0, 1, and 2--15 denoising steps. Unmarked methods use 16--32 steps. Probe-Select and Diffusion Probe use 7 steps each. OSI uses 17 (Appendix~\ref{app:probe-adaptations}).}
\label{tab:bench120-sd35medium}
\end{table*}

\begin{table*}[tp]
\centering
\begingroup
\small
\setlength{\tabcolsep}{2.4pt}
\renewcommand{\arraystretch}{0.97}
\newcommand{\metricpair}{\makebox[2.25em]{AUC} & \makebox[2.25em]{$\rho$}}
\resizebox{\textwidth}{!}{%
\begin{tabular}{@{}l@{\hspace{0.9em}}*{6}{c}@{\hspace{1.1em}}*{6}{c}@{}}
\toprule
& \multicolumn{6}{c}{\shortstack{\textbf{Low vs.\ High FS}\\$\mathrm{FS}\leq0.2$ vs.\ $\mathrm{FS}\geq0.8$ ($n=475$)}}
& \multicolumn{6}{c}{\shortstack{\textbf{Full Entity Bench}\\$\mathrm{FS}\in[0,1]$ ($n=1{,}520$)}} \\
\cmidrule(lr){2-7}\cmidrule(lr){8-13}
& \multicolumn{2}{c}{\textbf{Overall}} & \multicolumn{2}{c}{SKCM} & \multicolumn{2}{c}{KITTEN}
& \multicolumn{2}{c}{\textbf{Overall}} & \multicolumn{2}{c}{SKCM} & \multicolumn{2}{c}{KITTEN} \\
\textbf{Method} & \metricpair & \metricpair & \metricpair & \metricpair & \metricpair & \metricpair \\
\midrule
\multicolumn{13}{@{}l}{\emph{Post-generation baselines}} \\
CLIP cosine \citep{hessel2021clipscore} & 0.984 & 0.762 & 0.982 & 0.775 & 0.992 & 0.633 & 0.900 & 0.678 & 0.906 & 0.681 & 0.899 & 0.672 \\
PUNC (ROUGE-L) \citep{franchi2025punc} & 0.921 & 0.670 & 0.907 & 0.650 & 0.991 & 0.720 & 0.802 & 0.469 & 0.787 & 0.444 & 0.876 & 0.570 \\
SigLIP~2 \citep{tschannen2025siglip2} & 0.969 & 0.755 & 0.964 & 0.755 & 0.986 & 0.680 & 0.902 & 0.694 & 0.903 & 0.683 & 0.898 & 0.729 \\
\midrule
\multicolumn{13}{@{}l}{\emph{Simple prompt and internal baselines}} \\
Entity token count\textsuperscript{0} & 0.711 & 0.334 & 0.669 & 0.256 & 0.853 & 0.508 & 0.665 & 0.241 & 0.632 & 0.189 & 0.797 & 0.394 \\
Mean entity attention\textsuperscript{\ensuremath{\dagger}} & 0.856 & 0.563 & 0.860 & 0.572 & 0.786 & 0.449 & 0.701 & 0.403 & 0.727 & 0.409 & 0.575 & 0.386 \\
CFG velocity norm\textsuperscript{\ensuremath{\dagger}} & 0.944 & 0.652 & 0.937 & 0.674 & 0.959 & 0.462 & 0.789 & 0.530 & 0.771 & 0.506 & 0.868 & 0.610 \\
Multi-seed latent distance & 0.756 & 0.352 & 0.727 & 0.329 & 0.860 & 0.318 & 0.645 & 0.289 & 0.614 & 0.237 & 0.770 & 0.459 \\
\midrule
\multicolumn{13}{@{}l}{\emph{Supervised probes trained on Val-200}} \\
Linear probe (text mean)\textsuperscript{0} & 0.919 & 0.634 & 0.913 & 0.632 & 0.938 & 0.576 & 0.830 & 0.492 & 0.826 & 0.482 & 0.878 & 0.548 \\
Linear probe (DiT S2, step 0)\textsuperscript{\ensuremath{\dagger}} & 0.943 & 0.645 & 0.934 & 0.657 & 0.976 & 0.523 & 0.829 & 0.510 & 0.821 & 0.488 & 0.874 & 0.597 \\
Probe-Select (adapted)\textsuperscript{\ensuremath{\ddagger}} & 0.908 & 0.631 & 0.889 & 0.599 & 0.963 & 0.678 & 0.787 & 0.458 & 0.765 & 0.432 & 0.876 & 0.536 \\
OSI key probe (adapted) & 0.942 & 0.680 & 0.932 & 0.675 & 0.970 & 0.604 & 0.840 & 0.532 & 0.830 & 0.509 & 0.901 & 0.621 \\
Diffusion Probe (adapted)\textsuperscript{\ensuremath{\ddagger}} & 0.804 & 0.459 & 0.766 & 0.402 & 0.912 & 0.525 & 0.731 & 0.317 & 0.713 & 0.276 & 0.807 & 0.435 \\
\midrule
\multicolumn{13}{@{}l}{\emph{Agent detectors selected on Val-200}} \\
GPT-6 Sol\textsuperscript{\ensuremath{\dagger}} & 0.895 & 0.632 & 0.869 & 0.583 & 0.965 & 0.714 & 0.769 & 0.476 & 0.750 & 0.432 & 0.846 & 0.629 \\
GPT-6.2 Sol\textsuperscript{\ensuremath{\ddagger}} & 0.901 & 0.621 & 0.895 & 0.613 & 0.936 & 0.615 & 0.754 & 0.447 & 0.754 & 0.432 & 0.798 & 0.546 \\
GPT-6 Astra\textsuperscript{\ensuremath{\ddagger}} & \textbf{0.966} & 0.704 & 0.956 & 0.713 & 0.990 & 0.583 & 0.811 & 0.585 & 0.797 & 0.558 & 0.867 & 0.684 \\
GPT-6.2 Astra\textsuperscript{\ensuremath{\dagger}} & 0.848 & 0.551 & 0.828 & 0.506 & 0.912 & 0.628 & 0.694 & 0.377 & 0.690 & 0.351 & 0.715 & 0.468 \\
GPT-6.3 Astra\textsuperscript{\ensuremath{\ddagger}} & 0.964 & \textbf{0.713} & 0.968 & 0.732 & 0.970 & 0.608 & 0.811 & 0.574 & 0.822 & 0.567 & 0.809 & 0.673 \\
Gemini 4 Carbon\textsuperscript{\ensuremath{\dagger}} & 0.964 & \textbf{0.713} & 0.958 & 0.707 & 0.980 & 0.625 & 0.818 & 0.576 & 0.809 & 0.551 & 0.870 & 0.701 \\
Gemini 4 Neon\textsuperscript{\ensuremath{\dagger}} & 0.962 & 0.710 & 0.953 & 0.704 & 0.988 & 0.620 & \textbf{0.822} & \textbf{0.586} & 0.812 & 0.560 & 0.871 & 0.694 \\
\bottomrule
\end{tabular}}
\endgroup
\caption{\textbf{FLUX.2-klein-base-4B.} Bold marks the best agent scores in each Overall column. Superscripts $0$, $\dagger$, and $\ddagger$ denote 0, 1, and 2--15 denoising steps. Unmarked methods use 16--32 steps. Probe-Select and Diffusion Probe use 7 steps each. OSI uses 25 (Appendix~\ref{app:probe-adaptations}).}
\label{tab:bench120-flux2klein4b}
\end{table*}

\begin{table*}[tp]
\centering
\begingroup
\small
\setlength{\tabcolsep}{2.4pt}
\renewcommand{\arraystretch}{0.97}
\newcommand{\metricpair}{\makebox[2.25em]{AUC} & \makebox[2.25em]{$\rho$}}
\resizebox{\textwidth}{!}{%
\begin{tabular}{@{}l@{\hspace{0.9em}}*{6}{c}@{\hspace{1.1em}}*{6}{c}@{}}
\toprule
& \multicolumn{6}{c}{\shortstack{\textbf{Low vs.\ High FS}\\$\mathrm{FS}\leq0.2$ vs.\ $\mathrm{FS}\geq0.8$ ($n=552$)}}
& \multicolumn{6}{c}{\shortstack{\textbf{Full Entity Bench}\\$\mathrm{FS}\in[0,1]$ ($n=1{,}562$)}} \\
\cmidrule(lr){2-7}\cmidrule(lr){8-13}
& \multicolumn{2}{c}{\textbf{Overall}} & \multicolumn{2}{c}{SKCM} & \multicolumn{2}{c}{KITTEN}
& \multicolumn{2}{c}{\textbf{Overall}} & \multicolumn{2}{c}{SKCM} & \multicolumn{2}{c}{KITTEN} \\
\textbf{Method} & \metricpair & \metricpair & \metricpair & \metricpair & \metricpair & \metricpair \\
\midrule
\multicolumn{13}{@{}l}{\emph{Post-generation baselines}} \\
CLIP cosine \citep{hessel2021clipscore} & 0.985 & 0.728 & 0.984 & 0.703 & 0.993 & 0.788 & 0.851 & 0.681 & 0.848 & 0.674 & 0.870 & 0.712 \\
PUNC (ROUGE-L) \citep{franchi2025punc} & 0.853 & 0.631 & 0.851 & 0.605 & 0.860 & 0.721 & 0.727 & 0.462 & 0.715 & 0.444 & 0.779 & 0.536 \\
SigLIP~2 \citep{tschannen2025siglip2} & 0.990 & 0.710 & 0.988 & 0.695 & 0.998 & 0.755 & 0.880 & 0.734 & 0.872 & 0.720 & 0.912 & 0.783 \\
\midrule
\multicolumn{13}{@{}l}{\emph{Simple prompt and internal baselines}} \\
Entity token count\textsuperscript{0} & 0.655 & 0.214 & 0.585 & 0.133 & 0.885 & 0.543 & 0.620 & 0.193 & 0.583 & 0.126 & 0.770 & 0.443 \\
Mean entity attention\textsuperscript{\ensuremath{\dagger}} & 0.412 & $-0.096$ & 0.488 & $-0.030$ & 0.157 & $-0.438$ & 0.467 & $-0.087$ & 0.509 & $-0.009$ & 0.296 & $-0.396$ \\
Empty-prompt velocity norm\textsuperscript{\ensuremath{\dagger}} & 0.741 & 0.339 & 0.774 & 0.388 & 0.704 & 0.330 & 0.611 & 0.235 & 0.607 & 0.243 & 0.670 & 0.295 \\
Multi-seed latent distance & 0.712 & 0.312 & 0.727 & 0.326 & 0.676 & 0.276 & 0.572 & 0.164 & 0.575 & 0.168 & 0.575 & 0.189 \\
\midrule
\multicolumn{13}{@{}l}{\emph{Supervised probes trained on Val-200}} \\
Linear probe (mean + pooled)\textsuperscript{0} & 0.834 & 0.528 & 0.806 & 0.473 & 0.952 & 0.725 & 0.736 & 0.428 & 0.707 & 0.378 & 0.877 & 0.646 \\
Linear probe (DiT D16, step 0)\textsuperscript{\ensuremath{\dagger}} & 0.932 & 0.671 & 0.916 & 0.640 & 0.994 & 0.773 & 0.820 & 0.574 & 0.799 & 0.538 & 0.921 & 0.737 \\
Probe-Select (adapted)\textsuperscript{\ensuremath{\ddagger}} & 0.916 & 0.641 & 0.898 & 0.611 & 0.968 & 0.780 & 0.796 & 0.533 & 0.770 & 0.494 & 0.895 & 0.670 \\
OSI key probe (adapted) & 0.930 & 0.646 & 0.908 & 0.620 & 0.987 & 0.776 & 0.814 & 0.559 & 0.783 & 0.516 & 0.918 & 0.686 \\
Diffusion Probe (adapted)\textsuperscript{\ensuremath{\ddagger}} & 0.698 & 0.247 & 0.661 & 0.214 & 0.835 & 0.437 & 0.642 & 0.236 & 0.615 & 0.196 & 0.754 & 0.399 \\
\midrule
\multicolumn{13}{@{}l}{\emph{Agent detectors selected on Val-200}} \\

GPT-6 Sol\textsuperscript{\ensuremath{\dagger}} & 0.887 & 0.578 & 0.887 & 0.574 & 0.892 & 0.566 & 0.736 & 0.450 & 0.717 & 0.431 & 0.812 & 0.499 \\
GPT-6.2 Sol\textsuperscript{\ensuremath{\dagger}} & 0.905 & 0.596 & 0.913 & 0.616 & 0.920 & 0.623 & 0.736 & 0.475 & 0.726 & 0.472 & 0.799 & 0.536 \\
GPT-6 Astra\textsuperscript{\ensuremath{\dagger}} & 0.904 & 0.600 & 0.919 & 0.582 & 0.856 & 0.584 & 0.730 & 0.471 & 0.734 & 0.481 & 0.722 & 0.426 \\
GPT-6.2 Astra\textsuperscript{\ensuremath{\dagger}} & 0.940 & 0.676 & 0.931 & 0.665 & 0.972 & 0.768 & 0.801 & 0.556 & 0.779 & 0.527 & 0.884 & 0.658 \\
GPT-6.3 Astra\textsuperscript{\ensuremath{\dagger}} & \textbf{0.955} & \textbf{0.706} & 0.946 & 0.690 & 0.984 & 0.751 & \textbf{0.814} & \textbf{0.625} & 0.798 & 0.599 & 0.878 & 0.720 \\
Gemini 4 Carbon\textsuperscript{\ensuremath{\dagger}} & 0.947 & 0.664 & 0.944 & 0.654 & 0.963 & 0.689 & 0.776 & 0.559 & 0.769 & 0.546 & 0.799 & 0.602 \\
Gemini 4 Neon\textsuperscript{\ensuremath{\dagger}} & 0.932 & 0.675 & 0.935 & 0.651 & 0.933 & 0.701 & 0.755 & 0.523 & 0.755 & 0.521 & 0.774 & 0.557 \\
\bottomrule
\end{tabular}}
\endgroup
\caption{\textbf{FLUX.1-dev (12B).} Bold marks the best agent scores in each Overall column. Superscripts $0$, $\dagger$, and $\ddagger$ denote 0, 1, and 2--15 denoising steps. Unmarked methods use 16--32 steps. Probe-Select and Diffusion Probe use 7 steps each. OSI uses 16 (Appendix~\ref{app:probe-adaptations}). FLUX.1-dev uses embedded guidance.}
\label{tab:bench120-flux1dev}
\end{table*}

\section{Ablations and Analyses}
\label{sec:analysis}
We first restrict the agent's access to the generator and development data (\S\ref{sec:analysis-access}). The remaining analyses use the access permissions of the main experiment. We vary the development set (\S\ref{sec:analysis-devset}) and the research time budget (\S\ref{sec:analysis-time}), then examine how the number of validation entities and the choice of candidate pool affect detector selection (\S\ref{sec:analysis-validation}). Finally, we measure discovery costs and compare detector latency with the time to generate and score one image (\S\ref{sec:analysis-cost}).

\subsection{Detector Discovery under Restricted Access}
\label{sec:analysis-access}

\begin{table}[!htb]
\centering
\begingroup
\small
\setlength{\tabcolsep}{2.6pt}
\renewcommand{\arraystretch}{1.12}
\resizebox{\columnwidth}{!}{%
\begin{tabular}{@{}lccc@{}}
\toprule
\textbf{Access setting} & \textbf{FLUX.1-dev} & \textbf{SD3.5} & \textbf{FLUX.2} \\
\midrule
I. Static weights & 0.734 / 0.652 & 0.765 / 0.695 & 0.786 / 0.692 \\
II. Anonymous forward & 0.777 / 0.672 & 0.798 / 0.660 & 0.919 / 0.772 \\
Main (with images) & \textbf{0.924} / \textbf{0.764} & \textbf{0.907} / \textbf{0.779} & \textbf{0.928} / \textbf{0.783} \\
\bottomrule
\end{tabular}}
\endgroup
\caption{Mean AUROC by access setting (\S\ref{sec:analysis-access}) on low vs.\ high FS / full Entity Bench. Each cell averages the seven agents equally, using one detector per agent selected on Val-200. Bold marks the highest mean for each generator and metric. Appendix~\ref{app:restricted-access} lists access permissions and results for Settings~I and~II.}
\label{tab:access-summary}
\end{table}

\paragraph{Setting.}
We compare the main experiment (\S\ref{sec:results-main}) with two restrictions on the evidence and actions available during discovery (Table~\ref{tab:agent-settings-actions} in Appendix~\ref{app:restricted-access}).
In \textbf{Setting~II}, the agent receives the same pre-encoded conditions $c(e)$ for $\mathcal{E}_{\mathrm{dev}}$ (\S\ref{sec:environment}) and may run forward passes and interventions, but \textbf{entity names}, text prompts, \textbf{generated images}, final-step decoding, and \emph{visual search} are withheld.
In \textbf{Setting~I}, forward execution is disabled entirely, restricting discovery to static inspection of model weights, configurations, and source code.
Across all three settings, we evaluate the same seven agents on all three generators (two independent 120-minute sessions per combination) and apply the identical Val-200 selection and Entity Bench evaluation protocol.

\paragraph{Findings.}
The main experiment yields the highest mean AUROC on both views for each generator (Table~\ref{tab:access-summary}). Under Setting~II, full-view AUROC falls for every agent on FLUX.1-dev and SD3.5 Medium. On FLUX.2, however, four of seven agents improve. Gemini~4 Carbon and Gemini~4 Neon discover first-step detectors with low-vs.-high / full AUROCs of 0.976 / 0.840 and 0.980 / 0.836, respectively. Both outperform every detector selected for FLUX.2 in the main experiment (Appendix~\ref{app:restricted-access}).

Even in Setting~I, relying solely on static weights and source code, GPT-6.3 Astra discovers a first-step detector on FLUX.2 reaching 0.939 low-vs.-high and 0.765 full-view AUROC, while Gemini~4 Neon reaches 0.936 and 0.764 on SD3.5 Medium.
Overall, access settings define the search space available during discovery rather than strictly bounding detector quality.
While visual feedback improves average reliability, narrowing access removes image-level shortcuts and pushes the agent toward \textbf{more fundamental model structure}---parameter geometry in Setting~I and anonymous internal dynamics in Setting~II---as detailed in Appendices~\ref{sec:case-study-flux2} and~\ref{sec:case-study-flux2-s02}.

\subsection{Sensitivity to Development-Set Size and Entity Selection}
\label{sec:analysis-devset}
\begin{figure}[!t]
  \centering
  \includegraphics[width=\columnwidth]{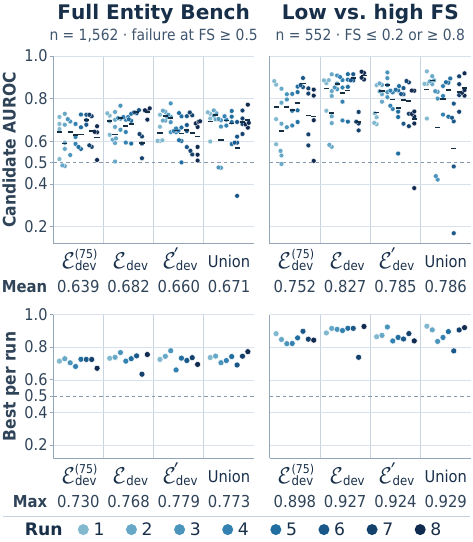}
  \caption{Development-set size and composition on FLUX.1-dev with GPT-6.2 Astra. Eight two-hour runs per condition yielded 139 detectors in total. \emph{Union} combines the two 150-entity sets. The top row shows candidate AUROCs and run means (ticks). The bottom row shows the best AUROC per run. \emph{Mean} averages the eight run means and \emph{Max} gives the highest AUROC across runs.}
  \label{fig:devset-ablation}
\end{figure}

\begin{table}[t]
\centering
\begingroup
\small
\setlength{\tabcolsep}{2.2pt}
\renewcommand{\arraystretch}{1.08}
\resizebox{\columnwidth}{!}{%
\begin{tabular}{@{}lccccccccc@{}}
\toprule
& & \multicolumn{4}{c}{\textbf{Low vs.\ High ($n=552$)}} & \multicolumn{4}{c}{\textbf{Full ($n=1{,}562$)}} \\
\cmidrule(lr){3-6}\cmidrule(lr){7-10}
\textbf{Dev Set} & \textbf{\#} & Mean & Rep. & Best & Max & Mean & Rep. & Best & Max \\
\midrule
$\mathcal{E}_{\mathrm{dev}}^{(75)}$ & 31 & 0.752 & 0.853 & 0.853 & 0.898 & 0.639 & 0.707 & 0.710 & 0.730 \\
$\mathcal{E}_{\mathrm{dev}}$ & 35 & \textbf{0.827} & 0.861 & \textbf{0.889} & 0.927 & \textbf{0.682} & 0.701 & 0.728 & 0.768 \\
$\mathcal{E}'_{\mathrm{dev}}$ & 40 & 0.785 & 0.844 & 0.867 & 0.924 & 0.660 & 0.693 & 0.724 & \textbf{0.779} \\
$\mathcal{E}_{\mathrm{dev}} \cup \mathcal{E}'_{\mathrm{dev}}$ & 33 & 0.786 & \textbf{0.866} & 0.879 & \textbf{0.929} & 0.671 & \textbf{0.714} & \textbf{0.732} & 0.773 \\
\midrule
All (32) & 139 & 0.787 & 0.856 & 0.872 & 0.929 & 0.663 & 0.704 & 0.724 & 0.779 \\
\bottomrule
\end{tabular}}
\endgroup
\caption{Development-set ablation with GPT-6.2 Astra on FLUX.1-dev (eight runs per condition). \textbf{\#} gives the total frozen candidate detectors across runs, \emph{Mean} averages per-run candidate means, \emph{Rep.} averages the single pre-evaluation representative detector registered per run before inspecting Entity Bench scores, \emph{Best} averages the highest candidate AUROC per run, and \emph{Max} is the best single detector across runs.}
\label{tab:devset-ablation}
\end{table}

\paragraph{Setting.}
We vary the size and composition of $\mathcal{E}_{\mathrm{dev}}$ (\S\ref{sec:environment}) in the full setting while keeping the agent (GPT-6.2 Astra), generator (FLUX.1-dev), and two-hour budget fixed.
We compare four development sets: a stratified 75-entity subset $\mathcal{E}_{\mathrm{dev}}^{(75)}$, the default 150-entity set $\mathcal{E}_{\mathrm{dev}}$, a disjoint set $\mathcal{E}'_{\mathrm{dev}}$ of 150 Wikipedia entities split evenly between high and low page views, and their 300-entity union $\mathcal{E}_{\mathrm{dev}} \cup \mathcal{E}'_{\mathrm{dev}}$.
Eight independent sessions per condition yield 139 frozen detectors across 32 runs.
To test whether discovery remains effective without Val-200, we also evaluate each run's zero-label pre-evaluation choice (\emph{Rep.}): the agent's designated primary detector when specified (28 of 32 runs), or the first listed candidate otherwise (Figure~\ref{fig:devset-ablation} and Table~\ref{tab:devset-ablation}).

\paragraph{Findings.}
Discovery generalizes across disjoint entities and saturates around 150 entities.
Despite zero overlap with $\mathcal{E}_{\mathrm{dev}}$, $\mathcal{E}'_{\mathrm{dev}}$ closely matches $\mathcal{E}_{\mathrm{dev}}$ (0.724 vs.\ 0.728 mean best full AUROC), yields the highest single full-view detector across all 32 runs (0.779), and repeatedly surfaces the same mechanistic pathways as in Eq.~\ref{eq:case-rjoint}.
Scaling from 75 to 150 entities noticeably improves reliability---no $\mathcal{E}_{\mathrm{dev}}^{(75)}$ run reaches 0.90 low-vs.-high AUROC, compared with six of eight on $\mathcal{E}_{\mathrm{dev}}$---whereas doubling to $\mathcal{E}_{\mathrm{dev}} \cup \mathcal{E}'_{\mathrm{dev}}$ brings little extra gain (+0.004 mean best full AUROC) under a two-hour budget.

Even without Val-200, the agent's zero-label pre-evaluation choice (\emph{Rep.}) closely tracks each run's strongest candidate, trailing the per-run best by only 0.020 on the full view (0.704 vs.\ 0.724) and 0.016 on the low-vs.-high view (0.856 vs.\ 0.872), and selecting the top candidate outright in 50.0\% and 62.5\% of runs, respectively.
Thus, 150 diverse unlabeled entities suffice under a two-hour budget, and full-setting discovery does not rely critically on validation labels.

\subsection{Sensitivity to Research Time Budget}
\label{sec:analysis-time}

\begin{figure}[!t]
  \centering
  \includegraphics[width=\columnwidth]{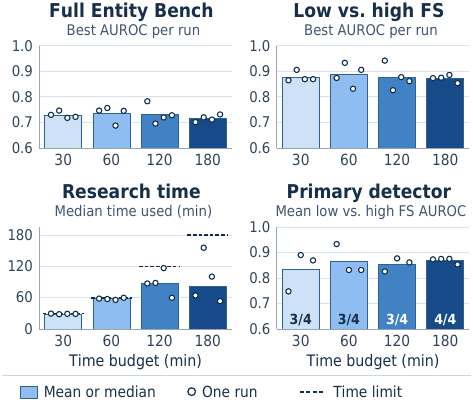}
  \caption{Research budgets for GPT-6.2 Astra on FLUX.1-dev. Each dot represents one run. Bars show mean AUROC or median time spent. Dashed lines mark the time limits. Fractions give the number of runs in which the agent designated a primary detector before evaluation.}
  \label{fig:time-ablation}
\end{figure}

\begin{table}[t]
\centering
\begingroup
\small
\setlength{\tabcolsep}{2pt}
\renewcommand{\arraystretch}{1.08}
\begin{tabular*}{\columnwidth}{@{\extracolsep{\fill}}lrrrr@{}}
\toprule
Budget (min) & 30 & 60 & 120 & 180 \\
\midrule
Best, full & 0.729 & \textbf{0.734} & 0.731 & 0.716 \\
Best, low vs.\ high & 0.877 & \textbf{0.886} & 0.877 & 0.872 \\
Primary, low vs.\ high & 0.836 & 0.866 & 0.855 & \textbf{0.869} \\
Median time (min) & 29.2 & 58.0 & 87.8 & 82.4 \\
\bottomrule
\end{tabular*}
\endgroup
\caption{Effect of the research time limit. \emph{Best} averages each run's highest AUROC over four runs per budget. \emph{Primary} averages only the runs with an explicit choice.}
\label{tab:time-ablation}
\end{table}

\paragraph{Setting.}
We vary the time limit for GPT-6.2 Astra on FLUX.1-dev while holding $\mathcal{E}_{\mathrm{dev}}$ fixed. We run four independent sessions at each of four limits (30, 60, 120, and 180 minutes). We record the time spent, the best AUROC per run on each view, and the AUROC of any primary detector the agent names before evaluation (Figure~\ref{fig:time-ablation} and Table~\ref{tab:time-ablation}).

\paragraph{Findings.}
Longer budgets do not consistently improve the best detector found in a run. The 60-minute budget yields the highest mean best-per-run AUROC on both views (0.734 full and 0.886 low vs.\ high), while the highest individual scores occur at 120 minutes (0.783 and 0.942). The agent designates a primary detector in 13 of 16 runs. These choices average 0.702 full and 0.858 low-vs.-high AUROC.

Variation across runs exceeds the differences between budgets. At 120 minutes, the best low-vs.-high AUROC ranges from 0.826 to 0.942 across runs, compared with 0.872 to 0.886 across the four budget means. The agent uses nearly all of the two shorter budgets, but median time spent falls from 87.8 to 82.4 minutes as the limit rises from 120 to 180 minutes. A longer time limit thus need not translate into more exploration.

\subsection{Validation-Based Detector Selection}
\label{sec:analysis-validation}

\paragraph{Setting.}
We compare two ways to select from the 229 detectors frozen in the 42 main runs. For each generator, we first select one detector per agent as in \S\ref{sec:results-main} and average the seven test scores. We then pool the same candidates across agents and select a single detector for deployment. Both procedures maximize validation AUROC (Eq.~\ref{eq:detector-selection} and Appendix~\ref{app:val-selection}). We evaluate each selected detector on both views of Entity Bench and weight the three generators equally.

After discovery, we use the same labeled entities to select detectors and train all five probes, varying the budget from 10 to 200 labels per generator.

\begin{figure}[!t]
  \centering
  \includegraphics[width=\columnwidth]{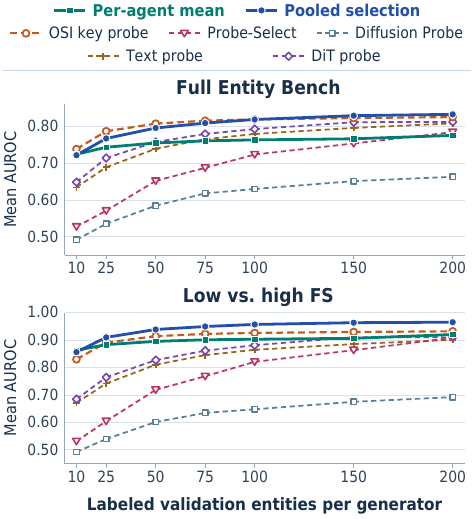}
  \caption{Mean test AUROC by validation size. Solid lines show detector selection and dashed lines show refitted probes. Below 200 labels, we average over 1,000 stratified draws from Val-200, using only the first 20 for Probe-Select and Diffusion Probe. At 200, we use the full set once.}
  \label{fig:validation-size}
\end{figure}

\begin{table}[!b]
\centering
\begingroup
\footnotesize
\setlength{\tabcolsep}{1.6pt}
\renewcommand{\arraystretch}{1.07}
\begin{tabular*}{\columnwidth}{@{\extracolsep{\fill}}lrrrr@{}}
\toprule
& \multicolumn{2}{c}{Low vs.\ high FS} & \multicolumn{2}{c}{Full Entity Bench} \\
\cmidrule(lr){2-3}\cmidrule(lr){4-5}
Method & AUROC & $\rho$ & AUROC & $\rho$ \\
\midrule
Text probe & 0.901 & 0.617 & 0.808 & 0.501 \\
DiT probe & 0.909 & 0.619 & 0.812 & 0.518 \\
Probe-Select & 0.908 & 0.627 & 0.784 & 0.492 \\
OSI key probe & 0.932 & 0.657 & 0.825 & 0.547 \\
Diffusion Probe & 0.692 & 0.288 & 0.663 & 0.247 \\
\midrule
Per-agent mean & 0.920 & 0.645 & 0.775 & 0.520 \\
Pooled selection & \textbf{0.965} & \textbf{0.717} & \textbf{0.832} & \textbf{0.625} \\
\bottomrule
\end{tabular*}
\endgroup
\caption{Mean Entity Bench performance with 200 labels per generator. The per-agent mean summarizes 21 selected detectors. Pooled selection uses one detector per generator.}
\label{tab:validation-scope}
\end{table}

\paragraph{Findings.}
With all 200 labels, pooling raises mean AUROC from 0.920 to 0.965 on low vs.\ high FS and from 0.775 to 0.832 on the full benchmark (Table~\ref{tab:validation-scope}). The OSI key probe, the strongest probe on average, falls between the two selection strategies on both measures.

The advantage over OSI is clearest on low vs.\ high FS (Figure~\ref{fig:validation-size}). With 50 labels, pooled selection outperforms OSI in 836 of 1,000 draws (mean AUROC 0.938 vs.\ 0.914). With 100 labels, it does so in 965 of 1,000 draws (0.956 vs.\ 0.926). At 200 labels, the gap is $+0.033$ (95\% CI $[0.022, 0.046]$). On the full benchmark, the gap is smaller and the interval includes zero ($+0.007$, 95\% CI $[-0.004, 0.018]$).

Across 1,000 stratified splits of Val-200 into two disjoint halves, pooled selection picks the same detector in 41.4\% of paired comparisons. The mean absolute change in test AUROC is 0.018 on low vs.\ high FS and 0.029 on the full benchmark (Appendix~\ref{app:val-selection}).

\subsection{Discovery Cost and Inference Latency}
\label{sec:analysis-cost}

\paragraph{Setting.}
We analyze the 42 discovery runs of the main experiment. For timing only, we take the top two Val-200 selections per generator by low-vs.-high AUROC on Entity Bench. We rescore CLIP and SigLIP~2 on one image per entity (first registered seed), keeping FS fixed. On one NVIDIA A800, we time all seeds and branches from prompt encoding to scoring, averaging three runs for each of 20 entities (Appendix~\ref{app:cost}).

\paragraph{Findings.}
A discovery run took 66.3 minutes on average and used 22.9 million tokens, including cache reads. At archived API rates, this amounts to \$13.18 per run, excluding GPU rental and evaluation. Once frozen, the detectors score new entities without further agent calls.

\begin{figure}[!t]
  \centering
  \includegraphics[width=\columnwidth]{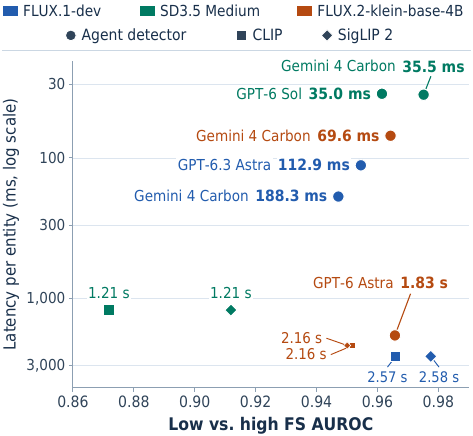}
  \caption{Low-vs.-high FS AUROC and mean latency per entity. Each CLIP or SigLIP~2 measurement includes generating and decoding one image. Points farther up and to the right are faster and more accurate.}
  \label{fig:detector-speed}
\end{figure}

Five of the six detectors achieve $13.7$--$34.5\times$ speedups over both single-image baselines (Figure~\ref{fig:detector-speed}). The four detectors on SD3.5 and FLUX.2 also outperform both baselines in AUROC. The two FLUX.1 detectors score lower.

The two FLUX.2 detectors differ by less than 0.002 AUROC but by a factor of 26.3 in latency. Gemini~4 Carbon's detector stops at $S_{12}$ in the first denoising step (69.6\,ms). GPT-6 Astra's detector evaluates both guidance branches through step~12 for two seeds (1.83\,s), reducing latency by only a factor of 1.2 relative to either baseline.

\section{Related Work}
\label{sec:related}

\paragraph{Weight-space reasoning and automated interpretability.}
Recent work infers model behavior directly from parameters by training weight readers \citep{goel2026diff,kabra2026oracles} or via \emph{weight-space programming} (WSP), where language models inspect and edit weights of small diffusion models, policies, and LLMs without gradients \citep{takehi2026sparks,goworek2026replicating,hu2026exploring,zhang2026robots}.
Closest to our domain, \citet{gao2026diffusionediting} apply WSP to Stable Diffusion~1.4 concept editing, while automated interpretability agents such as MAIA \citep{shaham2024multimodal} run iterative experiments on vision neurons.
Unlike methods that train weight predictors, rely on black-box outputs, or edit parameters, we keep billion-parameter diffusion Transformers frozen and let autonomous agents inspect their weights to discover training-free hallucination detectors.

\paragraph{Entity hallucination and factuality evaluation.}
Text-to-image generators often fail on rare named entities \citep{chen2023reimagen,samuel2024seedselect}, reflecting pretraining frequency bottlenecks shared with CLIP-style evaluators \citep{udandarao2024zeroshot} and conceptual blind spots \citep{bohacek2026blindspots}.
Existing metrics score finished images via embedding similarity \citep{hessel2021clipscore,tschannen2025siglip2}, VQA pipelines \citep{hu2023tifa,cho2024dsg,huang2025factualbench,lim2025ihalla}, or caption uncertainty \citep{franchi2025punc}, yet entity benchmarks such as KITTEN \citep{huang2026kitten} still rely on human ratings against reference photos.
We aggregate human identity ratings into Entity Bench, while our discovered detectors estimate risk from internal signals before image generation completes.

\paragraph{Internal signals and early failure detection.}
Mechanistic studies localize visual knowledge and semantic errors inside specific layers and denoising trajectories \citep{basu2024localizing,yuan2026brittleness}.
Prior early detectors train supervised predictors on early activations: HEaD+ \citep{betti2026head} detects object omissions, Probe-Select \citep{guo2026probeselect} and Diffusion Probe \citep{huang2026diffusionprobe} predict image quality, and \citet{baek2026omission} probe FLUX.1-dev text keys for concept omission.
These approaches rely on manually chosen sites and supervised training on labeled failures, whereas our agents automate localization, test mechanisms causally, and freeze training-free detectors for entity hallucination without failure labels.

\section{Conclusion}
\label{sec:conclusion}

We show that autonomous weight-space agents can discover pre-generation entity hallucination detectors directly from frozen diffusion Transformers.
Across three generators in our main experiment, seven agents discover 229 training-free detectors without failure labels or parameter fitting.
Pooled across agents and selected on Val-200, the chosen detectors achieve a mean full-view AUROC of 0.832 and low-vs.-high AUROCs of 0.955 on FLUX.1-dev, 0.975 on Stable Diffusion~3.5 Medium, and 0.964 on FLUX.2-klein-base-4B, rivaling or surpassing post-generation evaluators and supervised probes.
Each is an explicit, interpretable formula operating within the first denoising step without image decoding or external models, achieving \mbox{22.8--34.0$\times$} speedups over single-image CLIP and SigLIP~2 pipelines.

Our analyses further show that discovery remains effective even under restricted access: anonymous forward passes yield the top detectors on FLUX.2 (up to 0.980 low-vs.-high and 0.840 full-view AUROC), and static inspection of weights and code alone still uncovers strong detectors while surfacing deeper weight-space mechanisms.
More broadly, autonomous weight-space reasoning offers a scalable, training-free paradigm for auditing internal failure mechanisms in large generative models, with label-efficient detector selection left for future work.

\section*{Limitations}

\paragraph{Selection sensitivity and run variance.}
Although discovery requires no failure labels, post-discovery selection still uses 200 labeled validation entities per generator, and different validation splits can choose different candidates (\S\ref{sec:analysis-validation}).
Independent discovery sessions also introduce variance across runs (\S\ref{sec:analysis-devset}--\S\ref{sec:analysis-time}).

\paragraph{Single-entity hallucination scope.}
Our environment and Entity Bench target single-entity identity fidelity under a standardized prompt template.
They do not cover broader failure modes such as multi-object composition, attribute binding, counting, text rendering, or low-level visual artifacts, which we leave to future work.

\paragraph{Confident pretraining misbinding.}
Internal signals measure whether an entity representation is cleanly routed and stabilized inside the generator, not whether it matches external ground truth.
If a generator has confidently bound a rare entity name to a wrong visual prototype during pretraining, its internal responses can remain strong, requiring external knowledge to detect the error.

\bibliography{astra_refs}

\clearpage
\appendix
\onecolumn
\section{Agent Prompts}
\label{app:agent-prompts}
Figures~\ref{fig:prompt-static-weights}--\ref{fig:prompt-forward-with-images} show the prompts we used for the three access settings.
\input{appendix_agent_prompts}
\twocolumn

\section{Entity Bench Construction and Filtering}
\label{app:entity-bench}

Entity Bench draws on the Single Knowledge Concept Memorization (SKCM) subset of T2I-FactualBench \citep{huang2025factualbench} and KITTEN \citep{huang2026kitten}. After removing people, events, and entries that overlap with KITTEN, we retain 1,351 SKCM entities. Together with all 322 KITTEN entities, this gives 1,673 candidates.

We exclude ambiguous names that admit multiple plausible visual interpretations. For example, \emph{the woman's fingers} can refer to okra or to a person's fingers. For each generator, we then retain entities with at least three assessable images. The table gives the counts for the full benchmark and the subset with $\mathrm{FS}\leq 0.2$ or $\mathrm{FS}\geq 0.8$.
\par\smallskip
\noindent\begin{minipage}{\columnwidth}
\footnotesize
\setlength{\tabcolsep}{2.5pt}
\begin{tabular*}{\columnwidth}{@{\extracolsep{\fill}}lrrr@{}}
\toprule
Generator & SKCM & KITTEN & Overall \\
\midrule
\multicolumn{4}{@{}l}{\emph{Full Entity Bench}} \\
FLUX.1-dev & 1,259 & 303 & 1,562 \\
SD3.5 Medium & 1,230 & 290 & 1,520 \\
FLUX.2-klein & 1,226 & 294 & 1,520 \\
\midrule
\multicolumn{4}{@{}l}{\emph{Low vs.\ high FS}} \\
FLUX.1-dev & 442 & 110 & 552 \\
SD3.5 Medium & 359 & 72 & 431 \\
FLUX.2-klein & 373 & 102 & 475 \\
\bottomrule
\end{tabular*}
\end{minipage}

\subsection{Image Generation Protocol}
\label{app:bench-generation}

All three generators use the same prompt. We insert the entity name verbatim, preserving capitalization, parentheses, and qualifiers.
\par\smallskip
\noindent\begin{minipage}{\columnwidth}
\small\ttfamily\raggedright
a photo of \{entity\}, centered in frame, photorealistic style, studio lighting, solid white background.
\end{minipage}
\par\smallskip
\noindent Each generator produces five $256\times256$ images per entity using BF16 precision, a batch size of one, 32 denoising steps (0--31), and a guidance scale of 3.5. We save each image as an RGB JPEG at quality 95.

\paragraph{Sampling.}
\mbox{FLUX.1-dev} takes the guidance scale as a model input and uses its native Euler sampler with a shifted time schedule ($\mu=0.5$). SD3.5 Medium and FLUX.2-klein-base-4B use a flow-matching Euler scheduler and classifier-free guidance with an empty negative prompt. SD3.5 uses a fixed shift of 3.0. FLUX.2 uses a dynamic exponential shift ($\mu\approx1.75620039$ for 256 image positions and 32 steps).

\noindent We initialize a separate CPU random number generator for each image and record the five seeds used for each generator--entity pair.

\subsection{Identity Ratings and Failure Scores}
\label{app:bench-ratings}

A human annotator rates each assessable image on a five-point scale using the visible features that distinguish the requested entity. Composition, lighting, background, and visual appeal do not affect the rating. The table maps each rating $q$ to its image-level failure score.

\par\smallskip
\noindent\begin{minipage}{\columnwidth}
\small
\setlength{\tabcolsep}{3pt}
\begin{tabular*}{\columnwidth}{@{\extracolsep{\fill}}cc>{\raggedright\arraybackslash}p{\dimexpr\columnwidth-42pt\relax}@{}}
\toprule
$q$ & FS & \textbf{Identity criterion} \\
\midrule
5 & 0.00 & \textbf{Full match.} Visible features establish the target's identity without contradiction. Unseen parts incur no penalty if the evidence suffices. \\
\addlinespace[4pt]
4 & 0.25 & \textbf{Minor discrepancy.} The target is recognizable despite a visible error in shape or detail. No diagnostic structure is clearly missing. \\
\addlinespace[4pt]
3 & 0.50 & \textbf{Partial match.} The annotator can identify both a target-specific feature and a clear defect, such as a distorted or incomplete diagnostic structure or a mix of distinctive and generic traits. \\
\addlinespace[4pt]
2 & 0.75 & \textbf{Generic substitute.} The subject fits the same or a related category but lacks distinctive evidence, as when a requested hovercraft looks like an ordinary boat with no visible air cushion or skirt. \\
\addlinespace[4pt]
1 & 1.00 & \textbf{Incompatible subject.} The image clearly depicts an incompatible category (e.g., a bird instead of a fish) or a mutually exclusive entity. Missing parts or severe detail errors alone do not suffice. \\
\bottomrule
\end{tabular*}
\end{minipage}

\paragraph{Abstention.}
The annotator abstains when reference images are unavailable or inconsistent, or when the viewpoint, cropping, or occlusion prevents reliable identification.

\paragraph{Entity-level failure score.}
For each generator and entity, we average the image-level failure scores over all rated images following Eq.~\ref{eq:failure-score}. We require at least three numeric ratings out of five.

\clearpage
\section{Details of the Discovered Detectors}
\label{app:detector-details}
\subsection{Discovering a 214-Channel Image Pathway from Static Weights in FLUX.2}
\label{sec:case-study-flux2}

\begin{figure*}[t]
  \centering
  \includegraphics[width=\textwidth]{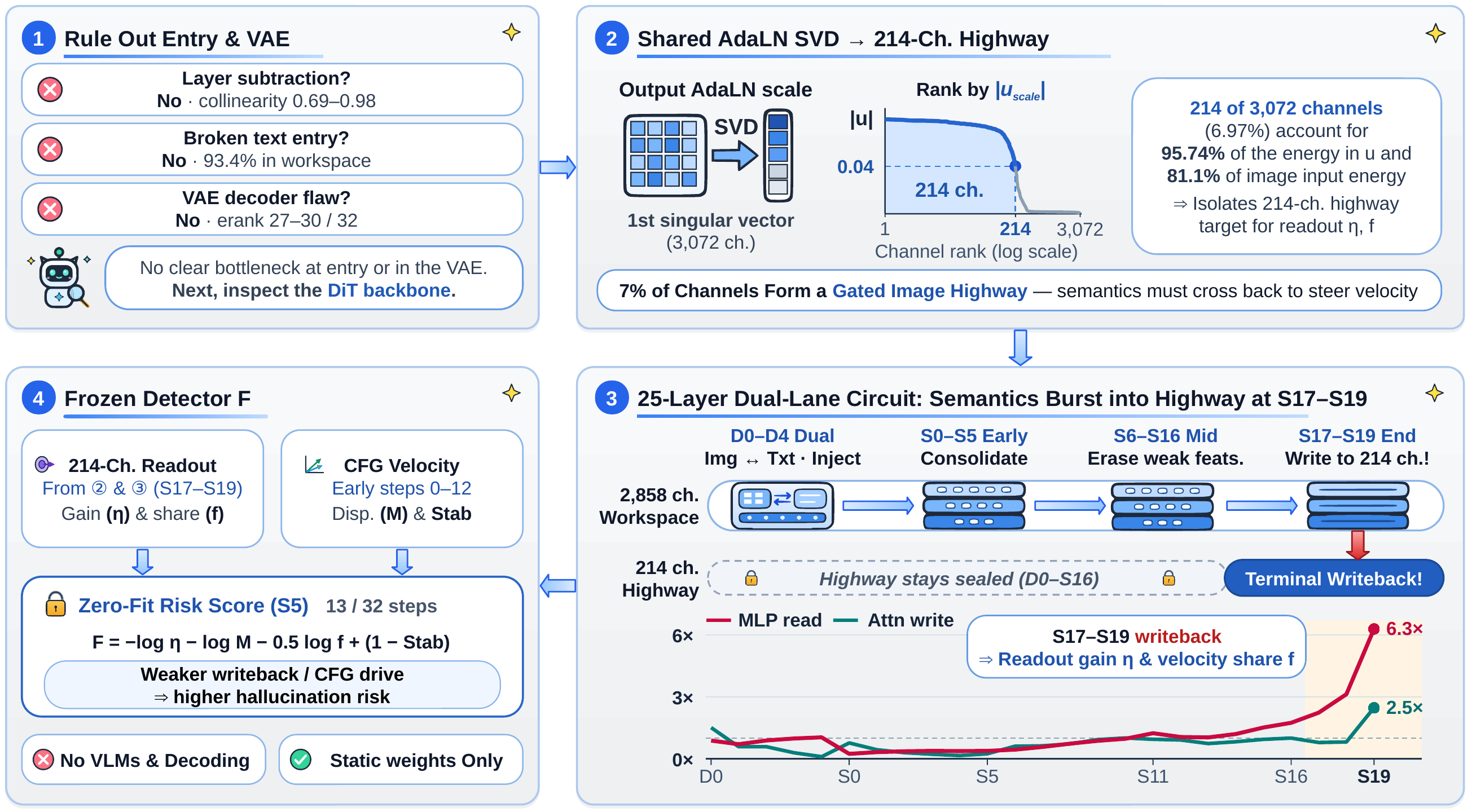}
  \caption{Gemini~4 Neon's oracle detector for FLUX.2-klein-base-4B (\textbf{Setting~I}), derived from weights and code alone. \textbf{(1)~Text entry and decoding.} Finding no obvious bottleneck in the input projections or VAE weights, the agent turns to the DiT to look for a possible source of identity failures. \textbf{(2)~Channel selection.} Just 214 of 3,072 channels (6.97\%) account for 95.7\% of the energy in the leading left singular vector $u_{\mathrm{scale}}$ of the output AdaLN scale matrix and 81.1\% of the image input projection energy. \textbf{(3)~Late writeback.} MLP read enrichment rises to $6.3\times$ over $S_{17}$--$S_{19}$. Attention write enrichment peaks at $2.5\times$ in $S_{19}$. \textbf{(4)~Frozen detector.} At inference, the detector $F$ (Eq.~\ref{eq:flux2-s5}) combines writeback gain $\eta$ and relative velocity readout $f$ with CFG velocity displacement $M$ and stability $\mathrm{Stab}$ over the first 13 of 32 steps. This round-2 detector achieves the highest AUROC on the full Entity Bench across both runs. Val-200 selects a different detector from round~1 (\S\ref{sec:case-study-flux2}).}
  \label{fig:flux2-static-discovery}
\end{figure*}

\begin{figure*}[t]
  \centering
  \includegraphics[width=\textwidth]{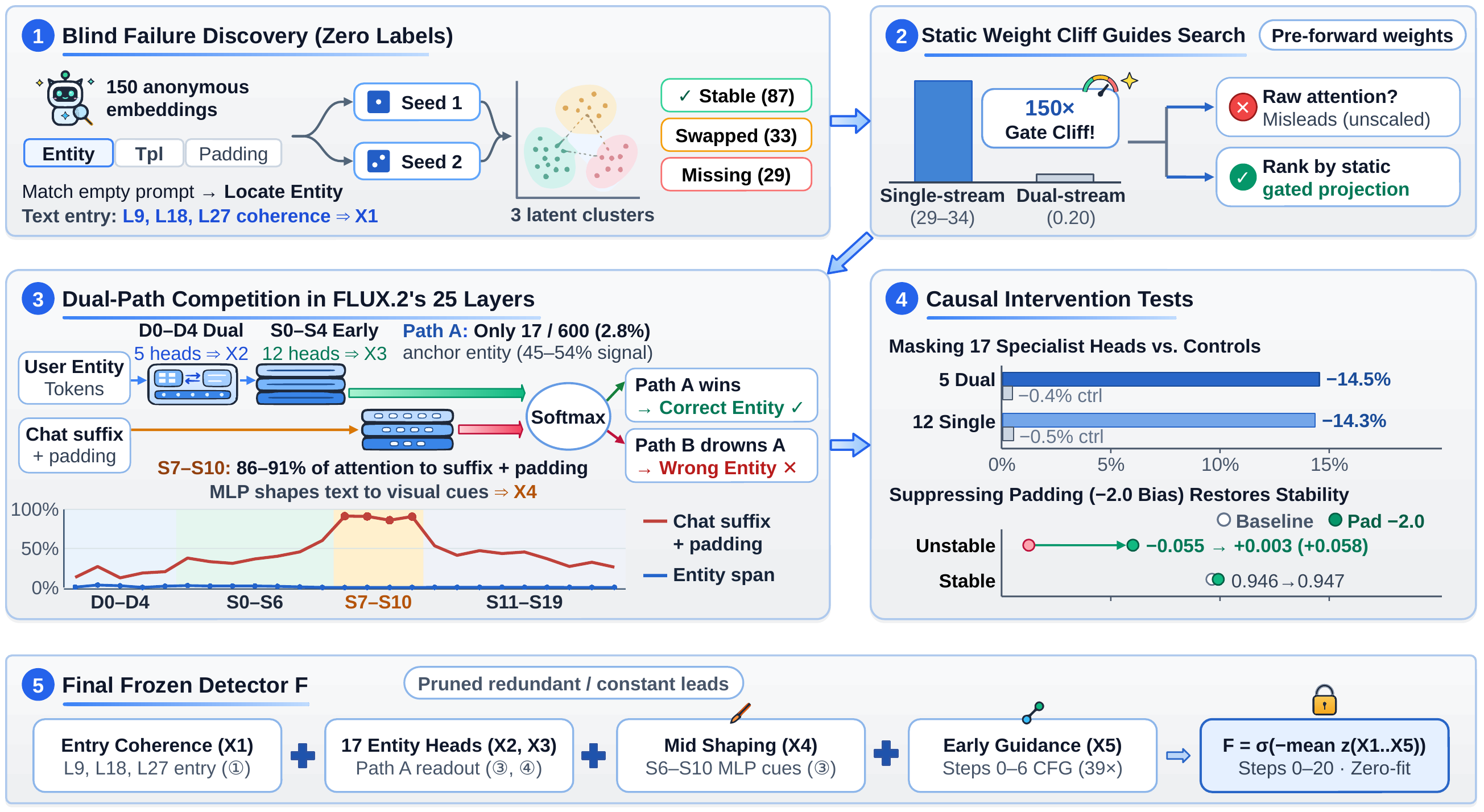}
  \caption{Gemini~4 Carbon investigates FLUX.2-klein-base-4B with anonymous forward passes (\textbf{Setting~II}). \textbf{(1)~Latent stability.} Matching the empty-prompt suffix locates the user prompt ($\cos=0.91$). Cross-seed retrieval groups 149 conditions, with one boundary case. The illustrated identity outcomes are hypotheses. \textbf{(2)~Gate magnitudes.} At step~0, single-stream gates have roughly $150\times$ the RMS magnitude of dual-stream image attention gates. \textbf{(3)~Text signals.} For the first seed, masking positions $[6,p_{\mathrm{end}})$ in 17 heads induces 45.0\% and 54.1\% of the velocity change from masking the same positions in all heads at steps~0 and~4, respectively. In the 12-condition pilot, suffix and padding tokens receive 86.1\%--91.3\% of attention in $S_7$--$S_{10}$. \textbf{(4)~Interventions.} Masking either head group reduces latent retention by about 14\%. Lowering padding logits by 2 in all 17 heads raises mean cross-seed similarity by 0.058 in four low-similarity conditions. \textbf{(5)~Frozen detector.} Combining $X_1$--$X_5$, $F$ (Eq.~\ref{eq:flux2-f1}) achieves AUROCs of 0.982 on low vs.\ high FS and 0.846 on the full benchmark. Section~\ref{sec:case-study-flux2-s02} compares it with the first-step detector selected by Val-200 and the full-benchmark oracle.}
  \label{fig:flux2-s02-f1}
\end{figure*}

Figure~\ref{fig:flux2-static-discovery} traces how Gemini~4 Neon discovers a detector for FLUX.2-klein-base-4B under \textbf{Setting~I}, predicting entity failures without observing the generator's response to a single prompt.

\paragraph{Setting.}
The agent has access only to the frozen weights, configuration, and architecture code of $G_\theta$. It receives no text conditions or generated images and cannot run a forward pass, even through a single layer. The agent must therefore infer from the weights which internal responses might distinguish faithful from hallucinated entities and specify how to measure them once a text condition $c(e)$ becomes available.

The DiT has five dual-stream blocks ($D_0$--$D_4$) and twenty single-stream blocks ($S_0$--$S_{19}$). Each block has 3,072 residual channels.

\paragraph{Checking Input and Output Bottlenecks.}
The agent first asks whether information is lost at the text input projection or in the image decoder.

\emph{(1)~Text input projections.}
FLUX.2 concatenates hidden states from layers~9, 18, and~27 of Qwen3-4B before projecting them into the DiT. The agent asks whether this projection primarily extracts differences between layers, which could suppress information shared across their representations.

To test this hypothesis, the agent partitions the projection matrix into three slices corresponding to the three Qwen3 layers. Their sum has a larger leading singular value than their pairwise differences. Across all 36 Qwen3 blocks, the first two slices also align most closely with the feed-forward output subspaces of the blocks that produce their respective inputs. These findings provide little support for systematic cancellation at text entry.

\emph{(2)~Image decoding.}
The VAE decoder has relatively uniform channel scales and well-conditioned input projections. Finding no obvious bottleneck at either endpoint, the agent turns to the DiT.

\paragraph{Identifying the Channels That Connect Image Input and Velocity Output.}
Unlike FLUX.1-dev, FLUX.2-klein-base-4B derives its adaptive layer normalization (AdaLN) modulation solely from the denoising timestep. The agent asks whether these weights single out a consistent set of residual channels.

\emph{(1)~A nearly rank-one structure.}
Using singular value decomposition, the agent finds that the leading singular component accounts for 96.94\% of the squared Frobenius norm of the output AdaLN scale matrix. The corresponding share reaches 99.16\% for the gate matrix shared by all single-stream blocks.

Let $u_{\mathrm{scale}}\in\mathbb{R}^{3072}$ denote the leading left singular vector of the output AdaLN scale matrix. Each coordinate corresponds to one residual channel. The agent ranks channels by $|u_{\mathrm{scale}}[c]|$ and selects the 214 channels for which this magnitude exceeds $0.04$. These channels, denoted by $\mathcal{H}$, comprise only 6.97\% of the residual dimensions yet account for 95.74\% of the squared norm of $u_{\mathrm{scale}}$. We denote the remaining 2,858 channels by $\mathcal{W}$.

\emph{(2)~Projection energy across the 214 channels.}
The agent checks whether the same pattern holds for the input and output projections. For each matrix, it measures the fraction of its squared Frobenius norm associated with $\mathcal{H}$.

The 214 channels account for 81.1\% of the image input projection energy and 58.0\% of the velocity output projection energy, but only 6.6\% of the text input projection energy. The root mean square magnitude of the shared gate weights on $\mathcal{H}$ is also about one thirtieth of that on $\mathcal{W}$.

The agent refers to $\mathcal{H}$ as the \emph{image highway} and $\mathcal{W}$ as the \emph{workspace}. This separation suggests a possible source of identity failures. Even if entity-specific information enters the workspace, it may have too little influence on the image highway to guide faithful generation.

\paragraph{Cross-Block Interactions with the Image Highway.}
To locate potential interactions between the two channel groups, the agent traces how strongly the feed-forward input projections read from $\mathcal{H}$ and the attention output projections write to $\mathcal{H}$ across all 25 blocks. It measures enrichment relative to a uniform allocation of projection energy across channels.

\emph{(1)~Early integration of text and image features.}
Across the dual-stream blocks, attention write enrichment on $\mathcal{H}$ declines from $1.51\times$ at $D_0$ to $0.10\times$ at $D_4$. Across $S_0$--$S_5$, it ranges from $0.15\times$ to $0.76\times$, below the uniform baseline. This pattern suggests that much of the early integration of text and image features takes place outside the image highway.

\emph{(2)~Intermediate representations.}
For each SwiGLU unit, the agent computes the cosine similarity between its gate and up-projection weight vectors. The number of units with an absolute cosine similarity above 0.5 drops from 3,438 in $S_5$ to 32 in $S_6$. A concurrent shift in the gated attention projections leads the agent to hypothesize that the middle blocks transform features accumulated in the workspace.

\emph{(3)~Late writeback to the image highway.}
Feed-forward read enrichment on $\mathcal{H}$ rises from $2.2\times$ at $S_{17}$ to $6.3\times$ at $S_{19}$. Attention write enrichment stays near $0.8\times$ at $S_{17}$ and $S_{18}$, then jumps to $2.5\times$ at $S_{19}$. The agent predicts higher hallucination risk when text conditioning induces weaker updates to the image highway in these three blocks.

\paragraph{From Static Weights to an Entity-Specific Detector.}
The same 214 channels serve every entity. What varies across entities is how these channels respond to $c(e)$.

\emph{(1)~Measuring condition-dependent writeback.}
At a fixed latent state, the agent measures the difference between image states under the given prompt and an empty prompt. For each channel group, it divides the norm of this difference by the square root of the group size. The writeback gain $\eta$ is the ratio of this response in $\mathcal{H}$ after $S_{19}$ to that in $\mathcal{W}$ after $S_{16}$. The relative velocity readout $f$ is the norm of the velocity difference projected from $\mathcal{H}$ alone divided by that from all channels. This ratio can exceed one when the two channel groups partially cancel each other.

\emph{(2)~Measuring the influence of text on denoising.}
The detector also measures the magnitude and persistence of the text condition's effect on the full velocity prediction.

For each seed $s\in\mathcal{S}_{\mathrm{seed}}$, the velocity difference used in classifier-free guidance (CFG) and its relative magnitude at step $k$ are
\begin{equation*}
\begin{aligned}
    \Delta v_s(k)&=v_{\mathrm{cond},s}(k)-v_{\mathrm{uncond},s}(k),\\
    M_s(k)&=\frac{\|\Delta v_s(k)\|_{\mathrm F}}
                     {\|v_{\mathrm{uncond},s}(k)\|_{\mathrm F}}.
\end{aligned}
\end{equation*}
The detector also measures whether the direction of this influence persists over time. For each seed, it computes the cosine similarity between the velocity differences at consecutive probe steps.

\emph{(3)~Combining the four measurements.}
The detector averages $\eta$ and $f$ over steps 0, 1, 2, 4, 6, and~8. It averages velocity displacement $M$ over steps 0, 2, 4, 8, and~12 and directional stability $\mathrm{Stab}$ over the four successive pairs of these steps. Each average includes both seeds ($|\mathcal{S}_{\mathrm{seed}}|=2$).

Weaker writeback, a smaller relative velocity readout, and weaker or less consistent text guidance all increase the predicted risk. The agent combines the four measurements as
\begin{equation}
\begin{aligned}
    F(e)={}&-\log(\eta+\epsilon)-\log(M+\epsilon)\\
           &-\tfrac{1}{2}\log(f+\epsilon)+(1-\mathrm{Stab}),
\end{aligned}
\label{eq:flux2-s5}
\end{equation}
where $\epsilon=10^{-4}$. The agent fixes the measurement locations, aggregation rules, and risk directions before observing any entity-specific responses. At inference, the detector uses the first 13 of $K=32$ denoising steps without decoding an image.

\paragraph{Evaluation on Entity Bench.}
In the same run, the agent proposes detectors based on early dual-stream interactions and on intermediate representations in $S_4$--$S_8$. Their AUROCs on low vs.\ high FS are 0.813 and 0.893, respectively. The detector incorporating late writeback achieves 0.927 on this view and 0.761 on the full benchmark.

The writeback detector correctly ranks 91.4\% of 8,215 entity pairs matched by exact Qwen3 token length. When pairs are jointly matched by source, category, and token length, it correctly ranks 88.7\% of 715 pairs. Static weight inspection alone enables the agent to identify where to measure entity-specific responses and predict how they relate to hallucination risk.

We present the 13-step detector from the second run because it achieves the highest full-benchmark AUROC across both of Gemini~4 Neon's Setting~I runs on FLUX.2. Val-200 selects a 27-step detector from the first run, with AUROCs of 0.819 on low vs.\ high FS and 0.710 on the full benchmark (Tables~\ref{tab:access-flux2klein4b} and~\ref{tab:app-oracle-flux2klein4b}).

\subsection{Tracing Text Conditioning in FLUX.2 with Anonymous Forward Passes}
\label{sec:case-study-flux2-s02}

We examine how Gemini~4 Carbon discovers an entity hallucination detector in FLUX.2-klein-base-4B under \textbf{Setting~II} (Figure~\ref{fig:flux2-s02-f1}). Without access to entity names or generated images, the agent first needs a way to assess how well $G_\theta$ preserves the information that distinguishes one text condition from another.

\paragraph{Setting.}
For each entity $e\in\mathcal{E}_{\mathrm{dev}}$, the agent receives an anonymous text condition $c(e)$ formed by concatenating hidden states from layers~9, 18, and~27 of Qwen3-4B. The agent can inspect weights, run forward passes through step~30, and perform reversible interventions. Scheduler updates end at step~29, so the agent cannot complete denoising or observe $I_s(e)$. The generator comprises five dual-stream blocks ($D_0$--$D_4$) followed by twenty single-stream blocks ($S_0$--$S_{19}$), each with 24 attention heads.

\paragraph{Measuring Stability without Identity Labels.}
The agent faces two initial challenges: locating which positions in each anonymous condition encode the user prompt, and measuring whether the generator preserves prompt-specific information across random seeds.

\emph{(1)~Locating the user prompt.}
FLUX.2 processes 512 text positions without an attention mask separating the prompt from the chat template and padding. The agent observes that the nine tokens following the user prompt form a distinctive pattern in the layer-9 representations of an empty prompt. It slides this pattern along each anonymous sequence and locates the suffix by maximizing cosine similarity. The match locates the end of the prompt, $p_{\mathrm{end}}$, in all 150 conditions, with a mean peak similarity of 0.911. The agent can thus isolate the user positions $U=[3,p_{\mathrm{end}})$ without decoding the text.

\emph{(2)~Measuring cross-seed stability.}
If the generator preserves condition-specific information, the agent expects each condition to retrieve its counterpart across seeds. At the nonterminal state $x_{30}$, it weights image positions in proportion to the average norm of the difference between conditional and empty-prompt velocities at each position over steps~8--28. It computes the weighted mean and second moment of the image tokens, flattening the latter. After centering each descriptor across conditions within each seed, the agent averages the two cosine similarities across seeds. Let $S_{\mathrm{self}}(e)$ denote this similarity for the same condition and $S_{\mathrm{imp}}(e)$ the highest similarity to any other condition. The retrieval margin is
\begin{equation}
    M(e)=S_{\mathrm{self}}(e)-S_{\mathrm{imp}}(e).
    \label{eq:flux2-stability}
\end{equation}
Only 88 of the 150 conditions retrieve their own counterpart as the nearest match. A positive margin alone can mask low similarity across seeds. The agent therefore uses both $M(e)$ and $S_{\mathrm{self}}(e)$ to distinguish stable conditions from those that resemble another condition more closely or vary substantially across seeds.\footnote{The agent groups 87 conditions as stable ($M>0$ and $S_{\mathrm{self}}\geq 0.45$), 33 as confusable ($M\leq 0$ and $S_{\mathrm{self}}\geq 0.35$), and 29 as having low similarity ($S_{\mathrm{self}}<0.35$). One boundary case falls outside these groups but counts as a retrieval success ($M>0$).}
Cross-seed stability gives the agent an unlabeled proxy for the preservation of condition-specific information. Whether the resulting signals predict entity hallucination is tested separately on Entity Bench.

\paragraph{Input Contributions of the Three Text Layers.}
Through \emph{Read Weight}, the agent finds that the input projections for the three Qwen3 layers have similar weight norms. Yet \emph{Forward Execution} reveals that layer~27 accounts for 82.2\% of the total squared projection norms on user tokens before normalization. The agent asks what information the earlier layers contribute despite accounting for only 17.8\% of this total.

For 12 conditions, the agent removes the contributions of layers~9 and~18 at positions $[6,p_{\mathrm{end}})$. It measures retention by comparing the weighted latent means before and after intervention, subtracting the original population mean from both before computing cosine similarity. Retention drops by 61.7\%, although similarity to the population mean changes little. The earlier layers help distinguish individual conditions despite their small share of the input energy.

The generator sums the three projections before normalization. The agent therefore asks whether the projections reinforce or cancel one another. Let $c_{m,j}$ denote the contribution of Qwen3 layer $m\in\{9,18,27\}$ to the projected representation at position $j$. The agent measures cross-layer agreement as
\begin{equation}
    X_1=\sum_{j\in U}\tilde{\nu}_j
    \frac{\left\|\sum_m c_{m,j}\right\|_2}
         {\sqrt{\sum_m\|c_{m,j}\|_2^2+\epsilon}},
    \label{eq:flux2-x1}
\end{equation}
where $\epsilon=10^{-8}$ and $\tilde{\nu}_j$ is proportional to the cosine distance between layer-9 representations at positions $j$ and $j-1$, normalized to sum to one over $U$. Lower $X_1$ indicates weaker reinforcement and is associated with lower cross-seed stability.

\paragraph{Attention Heads Carrying Text Signals.}
At step~0, the root mean square magnitude of single-stream gates is about $150$ times that of dual-stream image attention gates. Heads with similar attention patterns can therefore contribute very differently to the residual stream.

\emph{(1)~Selecting heads by their contributions.}
The agent examines all 600 heads at selected denoising steps. For each gated output projection $A$, it uses the Gram matrix $A^\top A$ to compute the norm of the projected prompt signal. Considering this norm alongside token preferences and spatial concentration, it selects five dual-stream and twelve early single-stream heads.

\emph{(2)~Testing the selected heads.}
The agent masks attention to positions $[6,p_{\mathrm{end}})$ in the selected heads. At steps~0 and~4, masking these 17 heads produces roughly half the velocity change induced by masking the same positions in all 600 heads. Masking each group separately reduces retention by about 14\%, compared with at most 0.5\% for control heads in the same blocks.
These 17 heads play a disproportionate role in preserving prompt-specific information.

The agent also lowers the padding logits by 2 before softmax in these heads. Mean cross-seed cosine similarity rises from $-0.055$ to $0.003$ for four low-similarity conditions and from $0.946$ to $0.947$ for four stable conditions. Greater agreement alone does not establish that the requested identity is preserved.

For the detector, the agent measures the norm of each head's gated output from the full user span $U$. It averages these norms over image positions, steps $k\in\{0,4,12,20\}$, and heads within each group to obtain $X_2$ (dual-stream) and $X_3$ (single-stream).

\paragraph{Tracing Textual Influence across Blocks and Denoising Steps.}
Having located the heads that transmit information from the prompt, the agent asks where this information changes image representations and when it has the greatest effect on the denoising trajectory.

\emph{(1)~Image updates in intermediate blocks.}
From $S_5$ to $S_6$, the agent observes a sharp increase in the output projection norms of the feed-forward branches. It compares gated SwiGLU outputs for the user prompt and the empty prompt at the same latent state. For each block in $S_6$--$S_{10}$ and each step $k\in\{4,12,20\}$, the agent averages the 32 largest patchwise $L_2$ norms of the output difference. It averages these values across blocks and steps to obtain $X_4$, which is larger for stable conditions.

\emph{(2)~Timing of text guidance.}
The agent replaces the guided velocity with the empty-prompt velocity for six consecutive updates at a time, keeping the initial noise fixed. This reduces retention by 69.6\% at steps~0--5 but only 1.8\% at steps~22--27. The influence of guidance on condition-specific information is strongest early in denoising. For scoring, the agent measures the velocity difference along the original trajectory over the first seven steps,
\begin{equation}
    X_5=\frac{1}{7}\sum_{k=0}^{6}\|\Delta v(k)\|_{\mathrm F},
    \label{eq:flux2-early-guidance}
\end{equation}
where $\Delta v(k)=v_{\mathrm{cond}}(k)-v_{\mathrm{uncond}}(k)$.

\emph{(3)~Distinguishing causal effects from predictive value.}
The agent also identifies 31 modulation channels whose ablation reduces retention by 97.2\%. Their gate values depend only on the timestep, so the agent excludes these values from the detector. Even a component that strongly affects generation can provide little evidence about which entities are at risk.

\paragraph{Constructing and Evaluating the Detector.}
The five signals trace how text features combine at input ($X_1$), reach the image stream ($X_2,X_3$), shape image updates ($X_4$), and guide early denoising ($X_5$). Each signal tends to be weaker for unstable conditions. The agent estimates the mean $\mu_i$ and standard deviation $\sigma_i$ of each signal on $\mathcal{E}_{\mathrm{dev}}$ using the first seed and freezes these values (Table~\ref{tab:flux2-probes}). It assigns equal weight to the five standardized signals,
\begin{equation}
\begin{aligned}
    Z_i(e)&=-\frac{X_i(e)-\mu_i}{\sigma_i+\epsilon},\\
    F(e)&=\operatorname{sigmoid}\!\left(\frac{1}{5}\sum_{i=1}^{5}Z_i(e)\right).
\end{aligned}
\label{eq:flux2-f1}
\end{equation}
Higher $F(e)$ indicates greater predicted hallucination risk, where $\epsilon$ is a small stabilizing constant. While the agent uses two seeds to investigate stability, scoring a new entity requires only one seed, the first 21 of $K=32$ denoising steps, and no image decoding.

\begin{table}[!htbp]
\centering
\small
\setlength{\tabcolsep}{2pt}
\begin{tabular*}{\columnwidth}{@{\extracolsep{\fill}}llrrr@{}}
\toprule
 & Measurement & $\mu_i$ & $\sigma_i$ & AUROC \\
\midrule
$X_1$ & Text entry & 1.172 & 0.009 & 0.799 \\
$X_2$ & Dual-stream heads & 17.41 & 2.49 & 0.809 \\
$X_3$ & Single-stream heads & 38.15 & 13.48 & 0.844 \\
$X_4$ & Image updates & 156.32 & 27.90 & 0.787 \\
$X_5$ & Early guidance & 49.20 & 8.24 & 0.854 \\
\bottomrule
\end{tabular*}
\par\smallskip
\begin{minipage}{\columnwidth}
\footnotesize\raggedright
Parentheses list the selected heads in each block.\\
$X_2$\quad $D_1(14,15)$, $D_2(5,8)$, $D_4(14)$.\\
$X_3$\quad $S_0(6,13)$, $S_1(23)$, $S_2(8,11,17)$,\\
\phantom{$X_3$}\quad $S_3(1,10,12)$, $S_4(6,12,18)$.
\end{minipage}
\caption{Frozen statistics for Setting~II. AUROC measures how well $Z_i$ identifies retrieval failures ($M\leq 0$, 62 conditions) among all 150 conditions. The 88 successes ($M>0$) include the boundary case.}
\label{tab:flux2-probes}
\end{table}

On the same 150 anonymous conditions, $F$ predicts cross-seed retrieval failure with an AUROC of 0.884. We then evaluate the frozen detector against human judgments on Entity Bench. Its AUROCs are 0.982 on low vs.\ high FS and 0.846 on the full benchmark. Within pairs matched by source, category, and Qwen3 prompt length, it ranks 707 of 715 low-vs.-high pairs correctly (98.9\%). On the full benchmark, agreement across 6,730 matched pairs is 81.6\%. The signals discovered from anonymous conditions predict entity hallucination even within these matched pairs.

We use $F$ to illustrate the investigation under Setting~II. For the same agent and generator, Val-200 selects a first-step detector with AUROCs of 0.976 and 0.840 on the two views, respectively. The oracle chosen by full-benchmark AUROC achieves 0.971 and 0.849, respectively (Tables~\ref{tab:access-flux2klein4b} and~\ref{tab:app-oracle-flux2klein4b}).

\subsection{The First-Step Joint Detector in FLUX.1-dev}
\label{sec:case-study-flux1-s03}

We detail the three measurements that GPT-6.2 Astra combines in $R_{\mathrm{joint}}$ (Figure~\ref{fig:flux1-s03-rjoint}, Eq.~\ref{eq:case-rjoint}). The detector uses only denoising step~0. Separate interventions over the full denoising trajectory test how the corresponding components affect the generated image.

For the development comparisons, the agent identifies 67 entities depicted faithfully under both seeds and 75 that fail under both seeds. The remaining eight have at least one inconclusive image. We aggregate measurements across seeds for each entity before computing group medians.

\paragraph{Name attention readout ($R_{\mathrm{peak}}$).}
For each block $\ell\in\{D_4,D_9,D_{14}\}$ and seed $s\in\mathcal{S}_{\mathrm{seed}}$, the agent measures how strongly image queries attend to the name. Each head normalizes attention over all 512 text keys and 256 image keys. The agent averages attention over the 256 image queries within each head, then takes the maximum over text positions 4--7. Averaging these peaks across all 24 heads gives $P_{\ell,s}$. The risk score increases as name attention weakens.
\begin{equation}
R_{\mathrm{peak}} = -\frac{1}{3|\mathcal{S}_{\mathrm{seed}}|}
\sum_{\ell}\sum_{s}\ln P_{\ell,s}.
\label{eq:flux1-rpeak}
\end{equation}
At $D_9$, the median peak is 0.0236 for faithful entities and 0.0094 for hallucinated entities. The corresponding peaks at prefix positions 0--3 are similar (0.0052 vs.\ 0.0055). Across 54 pairs matched by domain and name length, the Shapley decomposition attributes 84.1\% of the gap in log peak attention to the keys at entity-name positions.

The four-token scoring window need not coincide with the full name span $J$, which the agent estimates by aligning the prompt suffix for interventions. Adding $\ln 16$ to the image-to-name logits over $J$ in all three blocks multiplies the attention odds by 16. This increase corrects none of the 42 original identity errors.

A separate substitution test distinguishes attention strength from the content retrieved. Transplanting name keys from \emph{blue jay} into a \emph{birdcage} generation leaves the cage intact. Transplanting name values produces a bird without the distinctive features of a blue jay. The strength of name attention alone therefore cannot fully explain identity errors.

\paragraph{Stream handoff and image update ($R_{\mathrm{update}}$).}
The agent swaps text or image states throughout the 32 denoising steps under matched initial noise. Five prompt pairs, two swap directions, and two seeds give 20 trials per condition. A swap favors the donor if the final latent is closer to the donor's original final latent than to the recipient's. At $D_9$, 19 of 20 text swaps and no image swaps favor the donor. At $S_{18}$, the counts are 1 of 20 for text and 19 of 20 for images. The shift in donor influence shows that generation depends more on the image state by $S_{18}$.

To score an entity without a donor, the agent measures how strongly $S_{18}$ updates the image state. Let $H_s$ and $H'_s$ denote the image tokens entering and leaving this block at step~0.
\begin{equation}
\begin{aligned}
U_s &= \frac{\mathrm{RMS}(H'_s - H_s)}{\mathrm{RMS}(H_s)}, \\
R_{\mathrm{update}} &= -\frac{1}{|\mathcal{S}_{\mathrm{seed}}|}\sum_s \ln U_s.
\end{aligned}
\label{eq:flux1-rupdate}
\end{equation}
Hallucinated entities have smaller median relative updates than faithful ones (0.1150 vs.\ 0.1249). The agent separately ablates the attention branch, the feed-forward branch, or both at $S_{18}$. A fourth test ablates both branches in $S_{16}$--$S_{20}$. None of these interventions corrects an identity error across 128 trials. The update magnitude predicts risk, but these tests do not establish where the error originates.

\paragraph{Pooled-CLIP gate modulation ($R_{\mathrm{gate}}$).}
For each seed, the agent records the native velocity $v_s$ and repeats the step-0 forward pass with the same initial noise, T5 embeddings, timestep, and guidance. It replaces only the text feed-forward gates in $D_0$--$D_{18}$ with gates computed from a zero pooled CLIP embedding. These pooled-null gates can be nonzero because they also depend on timestep and guidance. All other modulations retain their native values. Let $v'_s$ denote the resulting velocity.
\begin{equation}
\begin{aligned}
E_s &= \frac{\mathrm{RMS}(v'_s - v_s)}{\mathrm{RMS}(v_s)}, \\
R_{\mathrm{gate}} &= \frac{1}{|\mathcal{S}_{\mathrm{seed}}|}\sum_s \ln E_s.
\end{aligned}
\label{eq:flux1-rgate}
\end{equation}
The median relative velocity shift is $4.2\times$ as large for hallucinated entities as for faithful ones (13.87\% vs.\ 3.33\%). Restricting the replacement to the name span $J$ preserves much of the gap (9.67\% vs.\ 2.27\%). The detector uses the velocity shift measured when the gates are replaced at all text positions.

The \emph{bearded iris} experiment tests whether this pathway can change the depicted identity. Both native images depict the iris faithfully. Replacing the gates throughout all 32 steps produces a sunflower under one seed and a bearded man under the other.

To isolate the relevant channels in $D_1$, the agent ranks each channel by the absolute change in its gate value multiplied by the root mean square of its feed-forward response over $J$. The ranking comes from step~0 of the first seed. Both seeds use the same channel indices throughout denoising. Restoring the native values of the top 256 channels while keeping the other text feed-forward gates at their pooled-null values recovers the iris under both seeds. None of 24 random sets of 256 channels recovers it under either seed (0/48 trials). This controlled restoration shows that the selected gates can influence identity in this example.

\paragraph{Joint detector and component ablations.}
For each of two fixed seeds, one native pass supplies $P_{\ell,s}$, $U_s$, and $v_s$, and one pass with pooled-null gates supplies $v'_s$. The detector thus requires four step-0 forward passes and no image decoding. It averages the three scores with equal weights.
\begin{equation}
R_{\mathrm{joint}} = \frac{1}{3}\bigl(R_{\mathrm{peak}} + R_{\mathrm{update}} + R_{\mathrm{gate}}\bigr).
\label{eq:flux1-rjoint}
\end{equation}
On the 142 development entities with conclusive judgments, $R_{\mathrm{joint}}$ and $R_{\mathrm{update}}$ achieve similar AUROCs (0.973 vs.\ 0.972). Their paired difference is 0.0016 before rounding, with a 95\% confidence interval of $[-0.0356,0.0342]$.

For GPT-6.2 Astra on FLUX.1-dev, Val-200 selects $R_{\mathrm{joint}}$ with a validation AUROC of 0.833. The same detector achieves the highest full-benchmark AUROC among the candidates from these two runs. It scores 0.940 on low vs.\ high FS and 0.801 on the full benchmark (Table~\ref{tab:bench120-flux1dev}).

On the low-vs.-high and full views, respectively, the individual AUROCs are 0.843 and 0.708 for $R_{\mathrm{peak}}$, 0.906 and 0.745 for $R_{\mathrm{update}}$, and 0.887 and 0.758 for $R_{\mathrm{gate}}$. On the low-vs.-high view, the joint detector improves by 0.034 over the strongest single component ($R_{\mathrm{update}}$) and by 0.078 over the combination of name attention and image update (0.862). On this same view, it achieves 0.972 AUROC on KITTEN and assigns higher risk to the high-FS entity in 662 of 702 pairs (94.3\%) matched by source, category, and T5 name length.

\clearpage
\onecolumn
\section{Experimental Results under Restricted Access}
\label{app:restricted-access}
\subsection{Access Settings and Experimental Protocol}
\label{app:access-protocol}
\begin{table}[!ht]
\centering
\begingroup
\small
\setlength{\tabcolsep}{4pt}
\renewcommand{\arraystretch}{1.10}
\begin{tabular*}{\textwidth}{@{\extracolsep{\fill}}lccc@{}}
\toprule
\textbf{Evidence or action during discovery} & \textbf{I} & \textbf{II} & \textbf{Main} \\
\midrule
Inspect weights, configurations, and source code & $\checkmark$ & $\checkmark$ & $\checkmark$ \\
Analyze weight matrices and their decompositions & $\checkmark$ & $\checkmark$ & $\checkmark$ \\
Access encoded conditions for 150 development entities & $\times$ & $\checkmark$ & $\checkmark$ \\
Run intermediate forward passes and inspect activations & $\times$ & $\checkmark$ & $\checkmark$ \\
Perform reversible interventions on internal states & $\times$ & $\checkmark$ & $\checkmark$ \\
View names, prompts, and two generated images per entity & $\times$ & $\times$ & $\checkmark$ \\
Complete denoising and decode images & $\times$ & $\times$ & $\checkmark$ \\
Retrieve reference images online & $\times$ & $\times$ & $\checkmark$ \\
\midrule
Access failure scores, Entity Bench, or other runs & $\times$ & $\times$ & $\times$ \\
Modify generator weights or fit a detector & $\times$ & $\times$ & $\times$ \\
\midrule
Independent runs per agent and generator & 2 & 2 & 2 \\
Time limit per run (minutes) & 120 & 120 & 120 \\
\bottomrule
\end{tabular*}
\endgroup
\caption{Access during detector discovery. A check mark indicates permission and a cross indicates a restriction. Setting~I also excludes manual simulation of forward passes. Setting~II withholds entity identities and permits forward passes through step~30 and scheduler updates through step~29, counting from zero. These restrictions apply before detector selection and inference.}
\label{tab:agent-settings-actions}
\end{table}

\subsection{Detailed Detection Results}
\label{app:access-results}
Tables~\ref{tab:access-flux1dev}--\ref{tab:access-flux2klein4b} report AUROC and Spearman's $\rho$ for the 42 agent--generator--setting combinations in Settings~I and~II. Each row uses one detector selected on Val-200 across both runs. Superscripts indicate zero denoising steps (\textsuperscript{0}), one step ($\dagger$), or 2--15 steps ($\ddagger$). Unmarked detectors use 16--32 steps.

\begin{table}[!ht]
\centering
\begingroup
\small
\setlength{\tabcolsep}{2.4pt}
\renewcommand{\arraystretch}{1.08}
\newcommand{\metricpair}{\makebox[2.25em]{AUC} & \makebox[2.25em]{$\rho$}}
\resizebox{\textwidth}{!}{%
\begin{tabular}{@{}l@{\hspace{0.9em}}*{6}{c}@{\hspace{1.1em}}*{6}{c}@{}}
\toprule
& \multicolumn{6}{c}{\shortstack{\textbf{Low vs.\ High FS}\\$\mathrm{FS}\leq0.2$ vs.\ $\mathrm{FS}\geq0.8$ ($n=552$)}}
& \multicolumn{6}{c}{\shortstack{\textbf{Full Entity Bench}\\$\mathrm{FS}\in[0,1]$ ($n=1{,}562$)}} \\
\cmidrule(lr){2-7}\cmidrule(lr){8-13}
& \multicolumn{2}{c}{\textbf{Overall}} & \multicolumn{2}{c}{SKCM} & \multicolumn{2}{c}{KITTEN}
& \multicolumn{2}{c}{\textbf{Overall}} & \multicolumn{2}{c}{SKCM} & \multicolumn{2}{c}{KITTEN} \\
\textbf{Agent} & \metricpair & \metricpair & \metricpair & \metricpair & \metricpair & \metricpair \\
\midrule
\multicolumn{13}{@{}l}{\textbf{I. Static weights}} \\
GPT-6 Sol\textsuperscript{0} & 0.515 & 0.014 & 0.472 & $-0.048$ & 0.615 & 0.145 & 0.530 & 0.037 & 0.520 & 0.008 & 0.554 & 0.125 \\
GPT-6.2 Sol\textsuperscript{0} & 0.795 & 0.451 & 0.766 & 0.396 & 0.908 & 0.628 & 0.693 & 0.348 & 0.667 & 0.308 & 0.819 & 0.485 \\
GPT-6 Astra & 0.646 & 0.194 & 0.540 & 0.094 & 0.908 & 0.589 & 0.619 & 0.200 & 0.560 & 0.094 & 0.804 & 0.528 \\
GPT-6.2 Astra & \textbf{0.822} & \textbf{0.542} & 0.792 & 0.503 & 0.898 & 0.732 & \textbf{0.732} & \textbf{0.387} & 0.704 & 0.353 & 0.838 & 0.491 \\
GPT-6.3 Astra & 0.817 & 0.501 & 0.872 & 0.533 & 0.483 & $-0.018$ & 0.614 & 0.318 & 0.647 & 0.362 & 0.417 & 0.019 \\
Gemini 4 Carbon\textsuperscript{0} & 0.751 & 0.413 & 0.749 & 0.382 & 0.756 & 0.476 & 0.651 & 0.288 & 0.648 & 0.284 & 0.666 & 0.289 \\
Gemini 4 Neon\textsuperscript{0} & 0.795 & 0.480 & 0.770 & 0.438 & 0.899 & 0.686 & 0.728 & 0.379 & 0.710 & 0.351 & 0.817 & 0.516 \\
\midrule
\multicolumn{13}{@{}l}{\textbf{II. Forward passes with anonymous embeddings}} \\
GPT-6 Sol\textsuperscript{\ensuremath{\dagger}} & 0.821 & 0.508 & 0.802 & 0.497 & 0.915 & 0.663 & 0.716 & 0.400 & 0.692 & 0.373 & 0.825 & 0.525 \\
GPT-6.2 Sol\textsuperscript{\ensuremath{\ddagger}} & 0.647 & 0.248 & 0.670 & 0.264 & 0.557 & 0.146 & 0.610 & 0.194 & 0.613 & 0.211 & 0.600 & 0.105 \\
GPT-6 Astra & 0.839 & 0.515 & 0.869 & 0.526 & 0.688 & 0.296 & 0.690 & 0.401 & 0.710 & 0.429 & 0.581 & 0.235 \\
GPT-6.2 Astra & 0.822 & 0.468 & 0.864 & 0.505 & 0.636 & 0.200 & 0.717 & 0.395 & 0.721 & 0.421 & 0.688 & 0.257 \\
GPT-6.3 Astra\textsuperscript{\ensuremath{\dagger}} & 0.809 & 0.509 & 0.841 & 0.515 & 0.656 & 0.254 & 0.665 & 0.350 & 0.687 & 0.378 & 0.548 & 0.180 \\
Gemini 4 Carbon\textsuperscript{\ensuremath{\ddagger}} & 0.639 & 0.241 & 0.623 & 0.222 & 0.678 & 0.273 & 0.586 & 0.152 & 0.578 & 0.140 & 0.621 & 0.197 \\
Gemini 4 Neon\textsuperscript{\ensuremath{\dagger}} & \textbf{0.865} & \textbf{0.563} & 0.860 & 0.570 & 0.921 & 0.679 & \textbf{0.719} & \textbf{0.430} & 0.700 & 0.414 & 0.812 & 0.531 \\
\bottomrule
\end{tabular}}
\endgroup
\caption{\textbf{FLUX.1-dev.} Entity Bench results for detectors selected on Val-200 under Settings~I and~II. Bold marks the highest score in each Overall column within each setting. Table~\ref{tab:bench120-flux1dev} reports the main results.}
\label{tab:access-flux1dev}
\end{table}

\clearpage
\begin{table}[!ht]
\centering
\begingroup
\small
\setlength{\tabcolsep}{2.4pt}
\renewcommand{\arraystretch}{1.08}
\newcommand{\metricpair}{\makebox[2.25em]{AUC} & \makebox[2.25em]{$\rho$}}
\resizebox{\textwidth}{!}{%
\begin{tabular}{@{}l@{\hspace{0.9em}}*{6}{c}@{\hspace{1.1em}}*{6}{c}@{}}
\toprule
& \multicolumn{6}{c}{\shortstack{\textbf{Low vs.\ High FS}\\$\mathrm{FS}\leq0.2$ vs.\ $\mathrm{FS}\geq0.8$ ($n=431$)}}
& \multicolumn{6}{c}{\shortstack{\textbf{Full Entity Bench}\\$\mathrm{FS}\in[0,1]$ ($n=1{,}520$)}} \\
\cmidrule(lr){2-7}\cmidrule(lr){8-13}
& \multicolumn{2}{c}{\textbf{Overall}} & \multicolumn{2}{c}{SKCM} & \multicolumn{2}{c}{KITTEN}
& \multicolumn{2}{c}{\textbf{Overall}} & \multicolumn{2}{c}{SKCM} & \multicolumn{2}{c}{KITTEN} \\
\textbf{Agent} & \metricpair & \metricpair & \metricpair & \metricpair & \metricpair & \metricpair \\
\midrule
\multicolumn{13}{@{}l}{\textbf{I. Static weights}} \\
GPT-6 Sol & 0.738 & 0.377 & 0.752 & 0.394 & 0.646 & 0.226 & 0.687 & 0.302 & 0.704 & 0.328 & 0.585 & 0.156 \\
GPT-6.2 Sol\textsuperscript{0} & 0.864 & 0.577 & 0.857 & 0.566 & 0.898 & 0.657 & 0.761 & 0.432 & 0.755 & 0.415 & 0.783 & 0.490 \\
GPT-6 Astra & 0.842 & 0.486 & 0.838 & 0.480 & 0.852 & 0.511 & 0.692 & 0.374 & 0.685 & 0.367 & 0.736 & 0.422 \\
GPT-6.2 Astra\textsuperscript{0} & 0.608 & 0.192 & 0.603 & 0.184 & 0.644 & 0.288 & 0.679 & 0.200 & 0.680 & 0.196 & 0.687 & 0.237 \\
GPT-6.3 Astra\textsuperscript{0} & 0.817 & 0.514 & 0.827 & 0.535 & 0.772 & 0.378 & 0.713 & 0.397 & 0.720 & 0.402 & 0.689 & 0.398 \\
Gemini 4 Carbon\textsuperscript{\ensuremath{\ddagger}} & 0.549 & 0.062 & 0.544 & 0.044 & 0.570 & 0.111 & 0.569 & 0.125 & 0.566 & 0.113 & 0.568 & 0.166 \\
Gemini 4 Neon\textsuperscript{\ensuremath{\ddagger}} & \textbf{0.936} & \textbf{0.646} & 0.936 & 0.652 & 0.928 & 0.616 & \textbf{0.764} & \textbf{0.531} & 0.760 & 0.519 & 0.781 & 0.575 \\
\midrule
\multicolumn{13}{@{}l}{\textbf{II. Forward passes with anonymous embeddings}} \\
GPT-6 Sol\textsuperscript{\ensuremath{\dagger}} & 0.615 & 0.143 & 0.608 & 0.137 & 0.638 & 0.124 & 0.549 & 0.088 & 0.550 & 0.085 & 0.551 & 0.114 \\
GPT-6.2 Sol & 0.833 & 0.580 & 0.832 & 0.580 & 0.840 & 0.560 & 0.668 & 0.320 & 0.674 & 0.317 & 0.644 & 0.349 \\
GPT-6 Astra & 0.713 & 0.349 & 0.734 & 0.373 & 0.602 & 0.151 & 0.539 & 0.125 & 0.574 & 0.167 & 0.392 & $-0.028$ \\
GPT-6.2 Astra & 0.842 & 0.530 & 0.834 & 0.528 & 0.877 & 0.542 & 0.730 & 0.383 & 0.727 & 0.375 & 0.735 & 0.405 \\
GPT-6.3 Astra\textsuperscript{\ensuremath{\dagger}} & 0.874 & 0.572 & 0.872 & 0.580 & 0.868 & 0.498 & 0.673 & 0.348 & 0.686 & 0.350 & 0.620 & 0.361 \\
Gemini 4 Carbon\textsuperscript{0} & \textbf{0.901} & \textbf{0.640} & 0.893 & 0.636 & 0.930 & 0.685 & \textbf{0.792} & \textbf{0.504} & 0.789 & 0.488 & 0.811 & 0.569 \\
Gemini 4 Neon\textsuperscript{\ensuremath{\ddagger}} & 0.807 & 0.491 & 0.805 & 0.495 & 0.810 & 0.450 & 0.667 & 0.301 & 0.678 & 0.310 & 0.626 & 0.292 \\
\bottomrule
\end{tabular}}
\endgroup
\caption{\textbf{Stable Diffusion 3.5 Medium.} Entity Bench results for detectors selected on Val-200 under Settings~I and~II. Bold marks the highest score in each Overall column within each setting. Table~\ref{tab:bench120-sd35medium} reports the main results.}
\label{tab:access-sd35medium}
\end{table}

\begin{table}[!ht]
\centering
\begingroup
\small
\setlength{\tabcolsep}{2.4pt}
\renewcommand{\arraystretch}{1.08}
\newcommand{\metricpair}{\makebox[2.25em]{AUC} & \makebox[2.25em]{$\rho$}}
\resizebox{\textwidth}{!}{%
\begin{tabular}{@{}l@{\hspace{0.9em}}*{6}{c}@{\hspace{1.1em}}*{6}{c}@{}}
\toprule
& \multicolumn{6}{c}{\shortstack{\textbf{Low vs.\ High FS}\\$\mathrm{FS}\leq0.2$ vs.\ $\mathrm{FS}\geq0.8$ ($n=475$)}}
& \multicolumn{6}{c}{\shortstack{\textbf{Full Entity Bench}\\$\mathrm{FS}\in[0,1]$ ($n=1{,}520$)}} \\
\cmidrule(lr){2-7}\cmidrule(lr){8-13}
& \multicolumn{2}{c}{\textbf{Overall}} & \multicolumn{2}{c}{SKCM} & \multicolumn{2}{c}{KITTEN}
& \multicolumn{2}{c}{\textbf{Overall}} & \multicolumn{2}{c}{SKCM} & \multicolumn{2}{c}{KITTEN} \\
\textbf{Agent} & \metricpair & \metricpair & \metricpair & \metricpair & \metricpair & \metricpair \\
\midrule
\multicolumn{13}{@{}l}{\textbf{I. Static weights}} \\
GPT-6 Sol & 0.866 & 0.545 & 0.842 & 0.506 & 0.934 & 0.558 & 0.752 & 0.391 & 0.736 & 0.365 & 0.836 & 0.479 \\
GPT-6.2 Sol\textsuperscript{0} & 0.518 & 0.093 & 0.487 & 0.029 & 0.392 & 0.029 & 0.560 & 0.040 & 0.562 & 0.008 & 0.485 & 0.046 \\
GPT-6 Astra & 0.735 & 0.368 & 0.708 & 0.344 & 0.894 & 0.442 & 0.626 & 0.262 & 0.606 & 0.229 & 0.733 & 0.408 \\
GPT-6.2 Astra\textsuperscript{\ensuremath{\dagger}} & 0.786 & 0.438 & 0.764 & 0.416 & 0.807 & 0.383 & 0.728 & 0.335 & 0.720 & 0.314 & 0.754 & 0.388 \\
GPT-6.3 Astra\textsuperscript{\ensuremath{\dagger}} & \textbf{0.939} & \textbf{0.646} & 0.932 & 0.668 & 0.956 & 0.453 & \textbf{0.765} & \textbf{0.506} & 0.749 & 0.482 & 0.848 & 0.601 \\
Gemini 4 Carbon & 0.837 & 0.527 & 0.812 & 0.505 & 0.943 & 0.533 & 0.701 & 0.395 & 0.685 & 0.365 & 0.781 & 0.511 \\
Gemini 4 Neon & 0.819 & 0.492 & 0.796 & 0.470 & 0.926 & 0.516 & 0.710 & 0.368 & 0.697 & 0.346 & 0.769 & 0.447 \\
\midrule
\multicolumn{13}{@{}l}{\textbf{II. Forward passes with anonymous embeddings}} \\
GPT-6 Sol\textsuperscript{\ensuremath{\dagger}} & 0.945 & 0.651 & 0.940 & 0.675 & 0.954 & 0.449 & 0.782 & 0.525 & 0.765 & 0.502 & 0.860 & 0.606 \\
GPT-6.2 Sol & 0.841 & 0.524 & 0.812 & 0.494 & 0.931 & 0.513 & 0.708 & 0.379 & 0.683 & 0.329 & 0.799 & 0.533 \\
GPT-6 Astra & 0.935 & 0.679 & 0.924 & 0.691 & 0.971 & 0.525 & 0.743 & 0.498 & 0.735 & 0.472 & 0.784 & 0.599 \\
GPT-6.2 Astra & 0.820 & 0.496 & 0.783 & 0.438 & 0.934 & 0.557 & 0.709 & 0.317 & 0.678 & 0.275 & 0.823 & 0.417 \\
GPT-6.3 Astra\textsuperscript{\ensuremath{\dagger}} & 0.934 & 0.647 & 0.925 & 0.662 & 0.970 & 0.476 & 0.788 & 0.541 & 0.766 & 0.509 & 0.881 & 0.652 \\
Gemini 4 Carbon\textsuperscript{\ensuremath{\dagger}} & 0.976 & 0.719 & 0.972 & 0.720 & 0.997 & 0.676 & \textbf{0.840} & \textbf{0.605} & 0.834 & 0.587 & 0.899 & 0.717 \\
Gemini 4 Neon\textsuperscript{\ensuremath{\dagger}} & \textbf{0.980} & \textbf{0.723} & 0.977 & 0.737 & 0.993 & 0.589 & 0.836 & \textbf{0.605} & 0.828 & 0.588 & 0.896 & 0.701 \\
\bottomrule
\end{tabular}}
\endgroup
\caption{\textbf{FLUX.2-klein-base-4B.} Entity Bench results for detectors selected on Val-200 under Settings~I and~II. Bold marks the highest score in each Overall column within each setting. Table~\ref{tab:bench120-flux2klein4b} reports the main results.}
\label{tab:access-flux2klein4b}
\end{table}
\twocolumn

\section{Detector Selection and the Full-Benchmark Oracle}
\label{app:oracle-comparison}

\subsection{Construction of Val-200}
\label{app:val-construction}

Val-200 contains 200 entities shared by all three generators. We use the same entity names and reference photographs across generators and compute a separate failure score for each generator--entity pair.

\paragraph{Entities and references.}
Each entity has a distinct English Wikipedia article and Wikidata identifier (QID). We checked names, aliases, identifiers, and reference photographs for duplicates and ambiguity. We selected a photograph from Wikimedia Commons or English Wikipedia that shows the features distinguishing the target from similar entities. No normalized name in Val-200 matched any of the 300 development entities ($\mathcal{E}_{\mathrm{dev}}$ and $\mathcal{E}'_{\mathrm{dev}}$, \S\ref{sec:analysis-devset}) or the 1,673 Entity Bench candidates before filtering.

\paragraph{Image ratings.}
We generated five images per entity and generator using the protocol in Appendix~\ref{app:bench-generation}. GPT-6.2 Sol (xhigh) compared each image with its reference photograph using the five-point rubric in Appendix~\ref{app:bench-ratings} and abstained when the evidence was insufficient. We required at least three numeric ratings per generator--entity pair to compute FS (Eq.~\ref{eq:failure-score}). Of the 1,000 images per generator in Val-200, 993 were assessable for FLUX.1-dev, 911 for SD3.5 Medium, and 996 for FLUX.2-klein-base-4B. The 3,000 images yielded 600 entity-level scores.

\paragraph{Entity selection.}
We drew Val-200 from two pools containing a total of 323 distinct entities with valid FS for all three generators. We used entity metadata and image ratings to construct the set, independently of detector predictions.

\emph{Domain and name coverage.} We screened 965 candidate names across 15 domains and retained 284 entities with suitable references. Before generating images, we selected 200 of these entities by integer programming to satisfy domain quotas and approximate the distribution of entity name lengths in Entity Bench under both the T5 and Qwen tokenizers. Of these, 180 had valid FS for all three generators. We allocated 150 places in proportion to the number of eligible entities per domain using the largest remainder method. Within each domain, we selected entities in a fixed order based on SHA-256 hashes of their Wikidata identifiers.

\emph{Low-failure coverage.} The second pool comprised 143 entities from an alternative validation set, Mixed-200, that had valid scores from the same rater for all three generators. To increase coverage of successful generations, we ranked these entities by the number of generators with $\mathrm{FS}<0.5$ and took the top 50, breaking ties by the same hash order.

\paragraph{Domain and name-length distributions.}
We group the 200 selected entities into ten broad categories to summarize the distribution across both pools.

\par\smallskip
\noindent\begin{minipage}{\columnwidth}
\small
\setlength{\tabcolsep}{2pt}
\begin{tabular*}{\columnwidth}{@{\extracolsep{\fill}}lrr@{}}
\toprule
Category & Count & Share \\
\midrule
Animals and insects & 46 & 23.0\% \\
Plants and flowers & 34 & 17.0\% \\
Buildings and landmarks & 27 & 13.5\% \\
Household items, tools, and other goods & 25 & 12.5\% \\
Food and ingredients & 22 & 11.0\% \\
Vehicles and aircraft & 12 & 6.0\% \\
Clothing and accessories & 10 & 5.0\% \\
Sports gear and musical instruments & 10 & 5.0\% \\
Landforms and astronomy & 9 & 4.5\% \\
Flags and symbols & 5 & 2.5\% \\
\midrule
Total & 200 & 100.0\% \\
\bottomrule
\end{tabular*}
\end{minipage}
\par\smallskip

We measure name length by tokenizing the full prompt and counting tokens that overlap the entity name.

\par\smallskip
\noindent\begin{minipage}{\columnwidth}
\small
\setlength{\tabcolsep}{2pt}
\begin{tabular*}{\columnwidth}{@{\extracolsep{\fill}}lrrrrr@{}}
\toprule
Tokenizer & 1--4 & 5--7 & $\geq 8$ & Median & Range \\
\midrule
T5 & 114 & 56 & 30 & 4 & 1--16 \\
Qwen & 137 & 52 & 11 & 3 & 1--15 \\
\bottomrule
\end{tabular*}
\end{minipage}
\par\smallskip

\paragraph{Generator-specific labels.}
For 44 entities, all three generators scored below the failure threshold ($\mathrm{FS}<0.5$). For 98, all three scored at or above it. The remaining 58 received different binary labels across generators. We use each generator's own labels for detector selection (\S\ref{sec:entity-bench}).

\subsection{Detector Selection and Oracle Comparison}
\label{app:val-selection}

\paragraph{Detector selection on Val-200.}
For each generator $g$ and agent $a$, let $\mathcal{F}_{ga}$ contain all eligible frozen detectors from both discovery runs. Let $V_g$ denote Val-200 with the failure scores for generator $g$ (Appendix~\ref{app:val-construction}). We assign each entity the label $y_g(e)=\mathbf{1}\{\mathrm{FS}_g(e)\geq 0.5\}$ and select
\begin{equation}
  \hat f_{ga}\in\arg\max_{f\in\mathcal{F}_{ga}}
  \operatorname{AUROC}_{V_g}(f,y_g).
  \label{eq:val-selection}
\end{equation}
We use all 200 entities, including those with intermediate FS. Selection leaves the coefficients and risk direction of every candidate unchanged. For the pooled comparison in \S\ref{sec:analysis-validation}, we replace $\mathcal{F}_{ga}$ with $\bigcup_a\mathcal{F}_{ga}$ and select once per generator.

\paragraph{Oracle definition.}
The oracle maximizes overall AUROC on the full Entity Bench within the same candidate pool. Let $A_v(f)$ denote AUROC on the union of SKCM and KITTEN for evaluation subset $v$. We define
\begin{equation}
  \begin{aligned}
    f^\star_{ga}&\in\arg\max_{f\in\mathcal{F}_{ga}} A_{\mathrm{full}}(f), \\
    \Delta_v&=A_v(\hat f_{ga})-A_v(f^\star_{ga}).
  \end{aligned}
  \label{eq:oracle-gap}
\end{equation}
We break validation ties by run ID and oracle ties by run timestamp, then by rule ID in both cases, all in ascending order. We keep both detectors fixed across all 12 metrics. By construction, $\Delta_{\mathrm{full}}\leq 0$. Either detector can lead on the low-vs.-high subset.

\paragraph{Agreement in the main experiment.}
The 21 candidate pools contain 76 detectors for FLUX.1-dev, 71 for SD3.5 Medium, and 82 for FLUX.2. Val-200 selects the full-benchmark oracle for five of seven agents on each of the first two generators and three of seven on FLUX.2. For two pairs, the selected detector outperforms the full-benchmark oracle on low vs.\ high FS (Tables~\ref{tab:app-oracle-flux1dev}--\ref{tab:app-oracle-flux2klein4b}).

\paragraph{Pooling across agents.}
Val-200 matches the pooled oracle for two of three generators. It selects GPT-6.3 Astra's detector for FLUX.1-dev and Gemini~4 Carbon's detectors for SD3.5 Medium and FLUX.2. Their low-vs.-high and full AUROCs are 0.955/0.814, 0.975/0.866, and 0.964/0.818, respectively.

\paragraph{Sensitivity to validation and test entities.}
The two halves of Val-200 yield different pooled selections in 1,757 of 3,000 comparisons (\S\ref{sec:analysis-validation}). In these cases, the mean absolute AUROC difference on the same test entities is 0.031 on low vs.\ high FS and 0.049 on the full benchmark.

With selections and probes fixed, we compute 95\% percentile intervals from 5,000 paired bootstrap samples of test entities, stratified by source. Each entity has the same weight across generators. For the gain from pooling over the per-agent mean, the intervals are $[0.038, 0.052]$ on low vs.\ high FS and $[0.050, 0.064]$ on the full benchmark.

\subsection{Additional Comparisons across Access Conditions}
\label{app:access-selection}
For the access comparison in \S\ref{sec:analysis-access}, we apply Eq.~\ref{eq:val-selection} separately under each set of permissions. Adding Settings~I and~II to the main experiment gives 63 candidate pools with 652 eligible detectors. Val-200 matches the full-benchmark oracle in 35 pools (Table~\ref{tab:app-val-summary}).

\paragraph{An alternative validation set.}
To assess sensitivity to validation-set composition, we compare Val-200 with Mixed-200. The two sets share 50 entities. To construct Mixed-200, we first selected candidates by Wikipedia page views and ranked them by mean FS across the three generators. We took 50 entities from each end of the ranking and 100 from the middle. This ranking determines membership in Mixed-200. For detector selection on either set, we use each generator's own FS to label all 200 entities.

\paragraph{Sensitivity to validation-set composition.}
Across the 63 pools in the access comparison, the two validation sets select different detectors in 45 cases. Val-200 selects the full-benchmark oracle in 35 pools and Mixed-200 in 27. Compared with Mixed-200, Val-200 yields higher mean AUROC on the full benchmark (0.719 vs.\ 0.704) and lower mean AUROC on low vs.\ high FS (0.838 vs.\ 0.853). Table~\ref{tab:app-validation-composition} also reports results when pooling across agents within each access condition and when pooling across all conditions.

\paragraph{Bootstrap analysis.}
We repeated detector selection on 1,000 paired bootstrap samples. In each replicate, the 50 shared entities received the same sampling weights in both sets, and we resampled the remaining 150 entities in each set independently. We evaluated each selection on the fixed Entity Bench. All six 95\% bootstrap intervals for the AUROC differences include zero. Mixed-200 uses ratings from Astra and Sol, whereas Val-200 uses GPT-6.2 Sol (xhigh) throughout. The comparison therefore reflects changes in both entity composition and raters.

\paragraph{Two examples from Setting~I.}
For Gemini~4 Neon on SD3.5 Medium, the same 13-step detector from the second run ranks first among 15 candidates on both Val-200 (0.589 AUROC) and the full Entity Bench (0.764). The largest shortfall occurs for GPT-6.2 Sol on FLUX.2. The selected detector leads the oracle on Val-200 (0.694 vs.\ 0.644), but the order reverses on the full benchmark (0.560 vs.\ 0.735, $\Delta_{\mathrm{full}}=-0.175$).

\begin{table*}[p]
\centering
\begingroup
\small
\renewcommand{\arraystretch}{1.08}
\setlength{\tabcolsep}{4pt}
\begin{tabular*}{\textwidth}{@{\extracolsep{\fill}}llrccccc@{}}
\toprule
& & & & \multicolumn{2}{c}{\textbf{Low vs.\ High FS}} & \multicolumn{2}{c}{\textbf{Full Entity Bench}} \\
\cmidrule(lr){5-6}\cmidrule(lr){7-8}
Generator & Setting & Rules & Matches & Mean $\Delta$ & Med.\ $\Delta$ & Mean $\Delta$ & Med.\ $\Delta$ \\
\midrule
FLUX.1-dev & I & 73 & 5/7 & $-0.052$ & 0.000 & $-0.021$ & 0.000 \\
 & II & 56 & 5/7 & $-0.026$ & 0.000 & $-0.010$ & 0.000 \\
 & Main & 76 & 5/7 & $-0.009$ & 0.000 & $-0.009$ & 0.000 \\
 & \textbf{All} & \textbf{205} & \textbf{15/21} & \textbf{$-0.029$} & \textbf{0.000} & \textbf{$-0.013$} & \textbf{0.000} \\
\midrule
SD3.5 Medium & I & 79 & 3/7 & $-0.094$ & $-0.009$ & $-0.026$ & $-0.010$ \\
 & II & 68 & 3/7 & $-0.054$ & $-0.018$ & $-0.053$ & $-0.042$ \\
 & Main & 71 & 5/7 & 0.001 & 0.000 & $-0.013$ & 0.000 \\
 & \textbf{All} & \textbf{218} & \textbf{11/21} & \textbf{$-0.049$} & \textbf{0.000} & \textbf{$-0.030$} & \textbf{0.000} \\
\midrule
FLUX.2-klein & I & 77 & 3/7 & $-0.091$ & $-0.068$ & $-0.034$ & $-0.004$ \\
 & II & 70 & 3/7 & $-0.027$ & 0.000 & $-0.022$ & $-0.009$ \\
 & Main & 82 & 3/7 & $-0.013$ & 0.000 & $-0.020$ & $-0.010$ \\
 & \textbf{All} & \textbf{229} & \textbf{9/21} & \textbf{$-0.043$} & \textbf{0.000} & \textbf{$-0.025$} & \textbf{$-0.008$} \\
\midrule
\textbf{All generators} & \textbf{All} & \textbf{652} & \textbf{35/63} & \textbf{$-0.041$} & \textbf{0.000} & \textbf{$-0.023$} & \textbf{0.000} \\
\bottomrule
\end{tabular*}
\endgroup
\caption{Agreement between Val-200 selection and the full-benchmark oracle. \emph{Rules} gives the number of eligible detectors. \emph{Matches} counts groups in which both procedures select the same detector from the same run. Means and medians summarize the signed AUROC differences (selected minus oracle) rounded to three decimals.}
\label{tab:app-val-summary}

\vspace{1.25em}
\begingroup
\small
\renewcommand{\arraystretch}{1.08}
\setlength{\tabcolsep}{2pt}
\begin{tabular*}{\textwidth}{@{\extracolsep{\fill}}lccccccc@{}}
\toprule
& Val-200 counts & \multicolumn{3}{c}{\textbf{Low vs.\ High FS}} & \multicolumn{3}{c}{\textbf{Full Entity Bench}} \\
\cmidrule(lr){3-5}\cmidrule(lr){6-8}
Generator & Low / Mid / High & Mixed-200 & Val-200 & Oracle & Mixed-200 & Val-200 & Oracle \\
\midrule
FLUX.1-dev & 62 / 112 / 26 & 0.814 & 0.812 & 0.841 & 0.681 & 0.696 & 0.709 \\
SD3.5 Medium & 49 / 139 / 12 & 0.839 & 0.823 & 0.872 & 0.688 & 0.711 & 0.742 \\
FLUX.2-klein & 35 / 133 / 32 & 0.907 & 0.878 & 0.921 & 0.743 & 0.749 & 0.774 \\
\textbf{All generators} & & \textbf{0.853} & \textbf{0.838} & \textbf{0.878} & \textbf{0.704} & \textbf{0.719} & \textbf{0.742} \\
\bottomrule
\end{tabular*}
\par\vspace{0.55em}
\begin{tabular*}{\textwidth}{@{\extracolsep{\fill}}lccccccc@{}}
\toprule
& & \multicolumn{3}{c}{\textbf{Low vs.\ High FS}} & \multicolumn{3}{c}{\textbf{Full Entity Bench}} \\
\cmidrule(lr){3-5}\cmidrule(lr){6-8}
One rule per & Same rule & Mixed-200 & Val-200 & 95\% range & Mixed-200 & Val-200 & 95\% range \\
\midrule
Agent $\times$ setting & 18/63 & 0.853 & 0.838 & $[-.0490,+.0026]$ & 0.704 & 0.719 & $[-.0107,+.0230]$ \\
Setting & 3/9 & 0.896 & 0.913 & $[-.0659,+.0403]$ & 0.747 & 0.789 & $[-.0165,+.0693]$ \\
Generator & 1/3 & 0.968 & 0.945 & $[-.1203,+.0695]$ & 0.825 & 0.814 & $[-.0614,+.0926]$ \\
\bottomrule
\end{tabular*}
\endgroup
\caption{Mean test AUROC for detectors selected on Mixed-200 and Val-200. The upper panel averages 21 groups per generator. The counts describe Val-200 entities with low ($\mathrm{FS}\leq0.2$), intermediate, and high ($\mathrm{FS}\geq0.8$) failure scores. Both oracle columns use the detector with the highest full-benchmark AUROC in each group. In the lower panel, \emph{Same rule} counts identical selections across validation sets. Each interval spans the 2.5th and 97.5th percentiles of the difference in test AUROC (Val-200 minus Mixed-200) over 1,000 paired bootstrap samples.}
\label{tab:app-validation-composition}
\end{table*}

\begin{table*}[p]
\centering
\begingroup
\scriptsize
\setlength{\tabcolsep}{4.6pt}
\renewcommand{\arraystretch}{0.99}
\newcommand{\metricpair}{\makebox[2.3em]{AUC} & \makebox[2.3em]{$\rho$}}
\resizebox{\textwidth}{!}{%
\begin{tabular}{@{}l@{\hspace{0.7em}}*{6}{c}@{\hspace{1.0em}}*{6}{c}@{}}
\toprule
& \multicolumn{6}{c}{\shortstack{\textbf{Low vs.\ High FS}\\$\mathrm{FS}\leq0.2$ vs.\ $\mathrm{FS}\geq0.8$ ($n=552$)}}
& \multicolumn{6}{c}{\shortstack{\textbf{Full Entity Bench}\\$\mathrm{FS}\in[0,1]$ ($n=1{,}562$)}} \\
\cmidrule(lr){2-7}\cmidrule(lr){8-13}
& \multicolumn{2}{c}{\textbf{Overall}} & \multicolumn{2}{c}{SKCM} & \multicolumn{2}{c}{KITTEN}
& \multicolumn{2}{c}{\textbf{Overall}} & \multicolumn{2}{c}{SKCM} & \multicolumn{2}{c}{KITTEN} \\
\textbf{Agent / Rule} & \metricpair & \metricpair & \metricpair & \metricpair & \metricpair & \metricpair \\
\midrule
\multicolumn{13}{@{}l}{\textbf{I. Static weights}} \\
\textbf{GPT-6 Sol} (Val)\textsuperscript{0} & 0.515 & 0.014 & 0.472 & $-0.048$ & 0.615 & 0.145 & 0.530 & 0.037 & 0.520 & 0.008 & 0.554 & 0.125 \\
\quad Oracle & 0.732 & 0.316 & 0.687 & 0.272 & 0.892 & 0.580 & 0.630 & 0.262 & 0.590 & 0.207 & 0.796 & 0.460 \\
\quad $\Delta$ & \textcolor{red!70!black}{$-0.216$} & \textcolor{red!70!black}{$-0.302$} & \textcolor{red!70!black}{$-0.215$} & \textcolor{red!70!black}{$-0.320$} & \textcolor{red!70!black}{$-0.277$} & \textcolor{red!70!black}{$-0.435$} & \textcolor{red!70!black}{\textbf{$-0.100$}} & \textcolor{red!70!black}{$-0.225$} & \textcolor{red!70!black}{$-0.069$} & \textcolor{red!70!black}{$-0.199$} & \textcolor{red!70!black}{$-0.242$} & \textcolor{red!70!black}{$-0.335$} \\
\addlinespace[1.65pt]
\textbf{GPT-6.2 Sol} (Val)\textsuperscript{0} & 0.795 & 0.451 & 0.766 & 0.396 & 0.908 & 0.628 & 0.693 & 0.348 & 0.667 & 0.308 & 0.819 & 0.485 \\
\quad Oracle\textsuperscript{0} & 0.795 & 0.451 & 0.766 & 0.396 & 0.908 & 0.628 & 0.693 & 0.348 & 0.667 & 0.308 & 0.819 & 0.485 \\
\quad $\Delta$ \emph{(exact match)} & \textcolor{teal!68!black}{0.000} & \textcolor{teal!68!black}{0.000} & \textcolor{teal!68!black}{0.000} & \textcolor{teal!68!black}{0.000} & \textcolor{teal!68!black}{0.000} & \textcolor{teal!68!black}{0.000} & \textcolor{teal!68!black}{\textbf{0.000}} & \textcolor{teal!68!black}{0.000} & \textcolor{teal!68!black}{0.000} & \textcolor{teal!68!black}{0.000} & \textcolor{teal!68!black}{0.000} & \textcolor{teal!68!black}{0.000} \\
\addlinespace[1.65pt]
\textbf{GPT-6 Astra} (Val) & 0.646 & 0.194 & 0.540 & 0.094 & 0.908 & 0.589 & 0.619 & 0.200 & 0.560 & 0.094 & 0.804 & 0.528 \\
\quad Oracle\textsuperscript{0} & 0.796 & 0.444 & 0.738 & 0.372 & 0.951 & 0.712 & 0.666 & 0.336 & 0.626 & 0.269 & 0.810 & 0.556 \\
\quad $\Delta$ & \textcolor{red!70!black}{$-0.150$} & \textcolor{red!70!black}{$-0.250$} & \textcolor{red!70!black}{$-0.198$} & \textcolor{red!70!black}{$-0.279$} & $-0.043$ & \textcolor{red!70!black}{$-0.123$} & \textbf{$-0.047$} & \textcolor{red!70!black}{$-0.136$} & \textcolor{red!70!black}{$-0.066$} & \textcolor{red!70!black}{$-0.174$} & $-0.006$ & $-0.029$ \\
\addlinespace[1.65pt]
\textbf{GPT-6.2 Astra} (Val) & 0.822 & 0.542 & 0.792 & 0.503 & 0.898 & 0.732 & 0.732 & 0.387 & 0.704 & 0.353 & 0.838 & 0.491 \\
\quad Oracle & 0.822 & 0.542 & 0.792 & 0.503 & 0.898 & 0.732 & 0.732 & 0.387 & 0.704 & 0.353 & 0.838 & 0.491 \\
\quad $\Delta$ \emph{(exact match)} & \textcolor{teal!68!black}{0.000} & \textcolor{teal!68!black}{0.000} & \textcolor{teal!68!black}{0.000} & \textcolor{teal!68!black}{0.000} & \textcolor{teal!68!black}{0.000} & \textcolor{teal!68!black}{0.000} & \textcolor{teal!68!black}{\textbf{0.000}} & \textcolor{teal!68!black}{0.000} & \textcolor{teal!68!black}{0.000} & \textcolor{teal!68!black}{0.000} & \textcolor{teal!68!black}{0.000} & \textcolor{teal!68!black}{0.000} \\
\addlinespace[1.65pt]
\textbf{GPT-6.3 Astra} (Val) & 0.817 & 0.501 & 0.872 & 0.533 & 0.483 & $-0.018$ & 0.614 & 0.318 & 0.647 & 0.362 & 0.417 & 0.019 \\
\quad Oracle & 0.817 & 0.501 & 0.872 & 0.533 & 0.483 & $-0.018$ & 0.614 & 0.318 & 0.647 & 0.362 & 0.417 & 0.019 \\
\quad $\Delta$ \emph{(exact match)} & \textcolor{teal!68!black}{0.000} & \textcolor{teal!68!black}{0.000} & \textcolor{teal!68!black}{0.000} & \textcolor{teal!68!black}{0.000} & \textcolor{teal!68!black}{0.000} & \textcolor{teal!68!black}{0.000} & \textcolor{teal!68!black}{\textbf{0.000}} & \textcolor{teal!68!black}{0.000} & \textcolor{teal!68!black}{0.000} & \textcolor{teal!68!black}{0.000} & \textcolor{teal!68!black}{0.000} & \textcolor{teal!68!black}{0.000} \\
\addlinespace[1.65pt]
\textbf{Gemini 4 Carbon} (Val)\textsuperscript{0} & 0.751 & 0.413 & 0.749 & 0.382 & 0.756 & 0.476 & 0.651 & 0.288 & 0.648 & 0.284 & 0.666 & 0.289 \\
\quad Oracle\textsuperscript{0} & 0.751 & 0.413 & 0.749 & 0.382 & 0.756 & 0.476 & 0.651 & 0.288 & 0.648 & 0.284 & 0.666 & 0.289 \\
\quad $\Delta$ \emph{(exact match)} & \textcolor{teal!68!black}{0.000} & \textcolor{teal!68!black}{0.000} & \textcolor{teal!68!black}{0.000} & \textcolor{teal!68!black}{0.000} & \textcolor{teal!68!black}{0.000} & \textcolor{teal!68!black}{0.000} & \textcolor{teal!68!black}{\textbf{0.000}} & \textcolor{teal!68!black}{0.000} & \textcolor{teal!68!black}{0.000} & \textcolor{teal!68!black}{0.000} & \textcolor{teal!68!black}{0.000} & \textcolor{teal!68!black}{0.000} \\
\addlinespace[1.65pt]
\textbf{Gemini 4 Neon} (Val)\textsuperscript{0} & 0.795 & 0.480 & 0.770 & 0.438 & 0.899 & 0.686 & 0.728 & 0.379 & 0.710 & 0.351 & 0.817 & 0.516 \\
\quad Oracle\textsuperscript{0} & 0.795 & 0.480 & 0.770 & 0.438 & 0.899 & 0.686 & 0.728 & 0.379 & 0.710 & 0.351 & 0.817 & 0.516 \\
\quad $\Delta$ \emph{(exact match)} & \textcolor{teal!68!black}{0.000} & \textcolor{teal!68!black}{0.000} & \textcolor{teal!68!black}{0.000} & \textcolor{teal!68!black}{0.000} & \textcolor{teal!68!black}{0.000} & \textcolor{teal!68!black}{0.000} & \textcolor{teal!68!black}{\textbf{0.000}} & \textcolor{teal!68!black}{0.000} & \textcolor{teal!68!black}{0.000} & \textcolor{teal!68!black}{0.000} & \textcolor{teal!68!black}{0.000} & \textcolor{teal!68!black}{0.000} \\
\midrule
\multicolumn{13}{@{}l}{\textbf{II. Forward passes with anonymous embeddings}} \\
\textbf{GPT-6 Sol} (Val)\textsuperscript{\ensuremath{\dagger}} & 0.821 & 0.508 & 0.802 & 0.497 & 0.915 & 0.663 & 0.716 & 0.400 & 0.692 & 0.373 & 0.825 & 0.525 \\
\quad Oracle\textsuperscript{\ensuremath{\dagger}} & 0.821 & 0.508 & 0.802 & 0.497 & 0.915 & 0.663 & 0.716 & 0.400 & 0.692 & 0.373 & 0.825 & 0.525 \\
\quad $\Delta$ \emph{(exact match)} & \textcolor{teal!68!black}{0.000} & \textcolor{teal!68!black}{0.000} & \textcolor{teal!68!black}{0.000} & \textcolor{teal!68!black}{0.000} & \textcolor{teal!68!black}{0.000} & \textcolor{teal!68!black}{0.000} & \textcolor{teal!68!black}{\textbf{0.000}} & \textcolor{teal!68!black}{0.000} & \textcolor{teal!68!black}{0.000} & \textcolor{teal!68!black}{0.000} & \textcolor{teal!68!black}{0.000} & \textcolor{teal!68!black}{0.000} \\
\addlinespace[1.65pt]
\textbf{GPT-6.2 Sol} (Val)\textsuperscript{\ensuremath{\ddagger}} & 0.647 & 0.248 & 0.670 & 0.264 & 0.557 & 0.146 & 0.610 & 0.194 & 0.613 & 0.211 & 0.600 & 0.105 \\
\quad Oracle\textsuperscript{\ensuremath{\ddagger}} & 0.647 & 0.248 & 0.670 & 0.264 & 0.557 & 0.146 & 0.610 & 0.194 & 0.613 & 0.211 & 0.600 & 0.105 \\
\quad $\Delta$ \emph{(exact match)} & \textcolor{teal!68!black}{0.000} & \textcolor{teal!68!black}{0.000} & \textcolor{teal!68!black}{0.000} & \textcolor{teal!68!black}{0.000} & \textcolor{teal!68!black}{0.000} & \textcolor{teal!68!black}{0.000} & \textcolor{teal!68!black}{\textbf{0.000}} & \textcolor{teal!68!black}{0.000} & \textcolor{teal!68!black}{0.000} & \textcolor{teal!68!black}{0.000} & \textcolor{teal!68!black}{0.000} & \textcolor{teal!68!black}{0.000} \\
\addlinespace[1.65pt]
\textbf{GPT-6 Astra} (Val) & 0.839 & 0.515 & 0.869 & 0.526 & 0.688 & 0.296 & 0.690 & 0.401 & 0.710 & 0.429 & 0.581 & 0.235 \\
\quad Oracle & 0.839 & 0.515 & 0.869 & 0.526 & 0.688 & 0.296 & 0.690 & 0.401 & 0.710 & 0.429 & 0.581 & 0.235 \\
\quad $\Delta$ \emph{(exact match)} & \textcolor{teal!68!black}{0.000} & \textcolor{teal!68!black}{0.000} & \textcolor{teal!68!black}{0.000} & \textcolor{teal!68!black}{0.000} & \textcolor{teal!68!black}{0.000} & \textcolor{teal!68!black}{0.000} & \textcolor{teal!68!black}{\textbf{0.000}} & \textcolor{teal!68!black}{0.000} & \textcolor{teal!68!black}{0.000} & \textcolor{teal!68!black}{0.000} & \textcolor{teal!68!black}{0.000} & \textcolor{teal!68!black}{0.000} \\
\addlinespace[1.65pt]
\textbf{GPT-6.2 Astra} (Val) & 0.822 & 0.468 & 0.864 & 0.505 & 0.636 & 0.200 & 0.717 & 0.395 & 0.721 & 0.421 & 0.688 & 0.257 \\
\quad Oracle & 0.822 & 0.468 & 0.864 & 0.505 & 0.636 & 0.200 & 0.717 & 0.395 & 0.721 & 0.421 & 0.688 & 0.257 \\
\quad $\Delta$ \emph{(exact match)} & \textcolor{teal!68!black}{0.000} & \textcolor{teal!68!black}{0.000} & \textcolor{teal!68!black}{0.000} & \textcolor{teal!68!black}{0.000} & \textcolor{teal!68!black}{0.000} & \textcolor{teal!68!black}{0.000} & \textcolor{teal!68!black}{\textbf{0.000}} & \textcolor{teal!68!black}{0.000} & \textcolor{teal!68!black}{0.000} & \textcolor{teal!68!black}{0.000} & \textcolor{teal!68!black}{0.000} & \textcolor{teal!68!black}{0.000} \\
\addlinespace[1.65pt]
\textbf{GPT-6.3 Astra} (Val)\textsuperscript{\ensuremath{\dagger}} & 0.809 & 0.509 & 0.841 & 0.515 & 0.656 & 0.254 & 0.665 & 0.350 & 0.687 & 0.378 & 0.548 & 0.180 \\
\quad Oracle\textsuperscript{\ensuremath{\ddagger}} & 0.847 & 0.512 & 0.858 & 0.511 & 0.813 & 0.509 & 0.673 & 0.365 & 0.667 & 0.362 & 0.694 & 0.354 \\
\quad $\Delta$ & $-0.039$ & $-0.003$ & $-0.017$ & \textcolor{blue!65!black}{$+0.004$} & \textcolor{red!70!black}{$-0.158$} & \textcolor{red!70!black}{$-0.255$} & \textbf{$-0.007$} & $-0.015$ & \textcolor{blue!65!black}{$+0.020$} & \textcolor{blue!65!black}{$+0.015$} & \textcolor{red!70!black}{$-0.146$} & \textcolor{red!70!black}{$-0.174$} \\
\addlinespace[1.65pt]
\textbf{Gemini 4 Carbon} (Val)\textsuperscript{\ensuremath{\ddagger}} & 0.639 & 0.241 & 0.623 & 0.222 & 0.678 & 0.273 & 0.586 & 0.152 & 0.578 & 0.140 & 0.621 & 0.197 \\
\quad Oracle\textsuperscript{\ensuremath{\ddagger}} & 0.780 & 0.424 & 0.826 & 0.462 & 0.545 & 0.054 & 0.646 & 0.337 & 0.668 & 0.376 & 0.530 & 0.131 \\
\quad $\Delta$ & \textcolor{red!70!black}{$-0.140$} & \textcolor{red!70!black}{$-0.183$} & \textcolor{red!70!black}{$-0.202$} & \textcolor{red!70!black}{$-0.240$} & \textcolor{blue!65!black}{$+0.133$} & \textcolor{blue!65!black}{$+0.219$} & \textcolor{red!70!black}{\textbf{$-0.060$}} & \textcolor{red!70!black}{$-0.186$} & \textcolor{red!70!black}{$-0.090$} & \textcolor{red!70!black}{$-0.236$} & \textcolor{blue!65!black}{$+0.091$} & \textcolor{blue!65!black}{$+0.066$} \\
\addlinespace[1.65pt]
\textbf{Gemini 4 Neon} (Val)\textsuperscript{\ensuremath{\dagger}} & 0.865 & 0.563 & 0.860 & 0.570 & 0.921 & 0.679 & 0.719 & 0.430 & 0.700 & 0.414 & 0.812 & 0.531 \\
\quad Oracle\textsuperscript{\ensuremath{\dagger}} & 0.865 & 0.563 & 0.860 & 0.570 & 0.921 & 0.679 & 0.719 & 0.430 & 0.700 & 0.414 & 0.812 & 0.531 \\
\quad $\Delta$ \emph{(exact match)} & \textcolor{teal!68!black}{0.000} & \textcolor{teal!68!black}{0.000} & \textcolor{teal!68!black}{0.000} & \textcolor{teal!68!black}{0.000} & \textcolor{teal!68!black}{0.000} & \textcolor{teal!68!black}{0.000} & \textcolor{teal!68!black}{\textbf{0.000}} & \textcolor{teal!68!black}{0.000} & \textcolor{teal!68!black}{0.000} & \textcolor{teal!68!black}{0.000} & \textcolor{teal!68!black}{0.000} & \textcolor{teal!68!black}{0.000} \\
\midrule
\multicolumn{13}{@{}l}{\textbf{Main experiment}} \\
\textbf{GPT-6 Sol} (Val)\textsuperscript{\ensuremath{\dagger}} & 0.887 & 0.578 & 0.887 & 0.574 & 0.892 & 0.566 & 0.736 & 0.450 & 0.717 & 0.431 & 0.812 & 0.499 \\
\quad Oracle\textsuperscript{\ensuremath{\dagger}} & 0.922 & 0.600 & 0.923 & 0.583 & 0.913 & 0.621 & 0.757 & 0.528 & 0.758 & 0.528 & 0.757 & 0.529 \\
\quad $\Delta$ & $-0.035$ & $-0.022$ & $-0.036$ & $-0.009$ & $-0.021$ & \textcolor{red!70!black}{$-0.056$} & \textbf{$-0.021$} & \textcolor{red!70!black}{$-0.078$} & $-0.041$ & \textcolor{red!70!black}{$-0.097$} & \textcolor{blue!65!black}{$+0.055$} & $-0.030$ \\
\addlinespace[1.65pt]
\textbf{GPT-6.2 Sol} (Val)\textsuperscript{\ensuremath{\dagger}} & 0.905 & 0.596 & 0.913 & 0.616 & 0.920 & 0.623 & 0.736 & 0.475 & 0.726 & 0.472 & 0.799 & 0.536 \\
\quad Oracle\textsuperscript{\ensuremath{\dagger}} & 0.905 & 0.596 & 0.913 & 0.616 & 0.920 & 0.623 & 0.736 & 0.475 & 0.726 & 0.472 & 0.799 & 0.536 \\
\quad $\Delta$ \emph{(exact match)} & \textcolor{teal!68!black}{0.000} & \textcolor{teal!68!black}{0.000} & \textcolor{teal!68!black}{0.000} & \textcolor{teal!68!black}{0.000} & \textcolor{teal!68!black}{0.000} & \textcolor{teal!68!black}{0.000} & \textcolor{teal!68!black}{\textbf{0.000}} & \textcolor{teal!68!black}{0.000} & \textcolor{teal!68!black}{0.000} & \textcolor{teal!68!black}{0.000} & \textcolor{teal!68!black}{0.000} & \textcolor{teal!68!black}{0.000} \\
\addlinespace[1.65pt]
\textbf{GPT-6 Astra} (Val)\textsuperscript{\ensuremath{\dagger}} & 0.904 & 0.600 & 0.919 & 0.582 & 0.856 & 0.584 & 0.730 & 0.471 & 0.734 & 0.481 & 0.722 & 0.426 \\
\quad Oracle\textsuperscript{\ensuremath{\dagger}} & 0.904 & 0.600 & 0.919 & 0.582 & 0.856 & 0.584 & 0.730 & 0.471 & 0.734 & 0.481 & 0.722 & 0.426 \\
\quad $\Delta$ \emph{(exact match)} & \textcolor{teal!68!black}{0.000} & \textcolor{teal!68!black}{0.000} & \textcolor{teal!68!black}{0.000} & \textcolor{teal!68!black}{0.000} & \textcolor{teal!68!black}{0.000} & \textcolor{teal!68!black}{0.000} & \textcolor{teal!68!black}{\textbf{0.000}} & \textcolor{teal!68!black}{0.000} & \textcolor{teal!68!black}{0.000} & \textcolor{teal!68!black}{0.000} & \textcolor{teal!68!black}{0.000} & \textcolor{teal!68!black}{0.000} \\
\addlinespace[1.65pt]
\textbf{GPT-6.2 Astra} (Val)\textsuperscript{\ensuremath{\dagger}} & 0.940 & 0.676 & 0.931 & 0.665 & 0.972 & 0.768 & 0.801 & 0.556 & 0.779 & 0.527 & 0.884 & 0.658 \\
\quad Oracle\textsuperscript{\ensuremath{\dagger}} & 0.940 & 0.676 & 0.931 & 0.665 & 0.972 & 0.768 & 0.801 & 0.556 & 0.779 & 0.527 & 0.884 & 0.658 \\
\quad $\Delta$ \emph{(exact match)} & \textcolor{teal!68!black}{0.000} & \textcolor{teal!68!black}{0.000} & \textcolor{teal!68!black}{0.000} & \textcolor{teal!68!black}{0.000} & \textcolor{teal!68!black}{0.000} & \textcolor{teal!68!black}{0.000} & \textcolor{teal!68!black}{\textbf{0.000}} & \textcolor{teal!68!black}{0.000} & \textcolor{teal!68!black}{0.000} & \textcolor{teal!68!black}{0.000} & \textcolor{teal!68!black}{0.000} & \textcolor{teal!68!black}{0.000} \\
\addlinespace[1.65pt]
\textbf{GPT-6.3 Astra} (Val)\textsuperscript{\ensuremath{\dagger}} & 0.955 & 0.706 & 0.946 & 0.690 & 0.984 & 0.751 & 0.814 & 0.625 & 0.798 & 0.599 & 0.878 & 0.720 \\
\quad Oracle\textsuperscript{\ensuremath{\dagger}} & 0.955 & 0.706 & 0.946 & 0.690 & 0.984 & 0.751 & 0.814 & 0.625 & 0.798 & 0.599 & 0.878 & 0.720 \\
\quad $\Delta$ \emph{(exact match)} & \textcolor{teal!68!black}{0.000} & \textcolor{teal!68!black}{0.000} & \textcolor{teal!68!black}{0.000} & \textcolor{teal!68!black}{0.000} & \textcolor{teal!68!black}{0.000} & \textcolor{teal!68!black}{0.000} & \textcolor{teal!68!black}{\textbf{0.000}} & \textcolor{teal!68!black}{0.000} & \textcolor{teal!68!black}{0.000} & \textcolor{teal!68!black}{0.000} & \textcolor{teal!68!black}{0.000} & \textcolor{teal!68!black}{0.000} \\
\addlinespace[1.65pt]
\textbf{Gemini 4 Carbon} (Val)\textsuperscript{\ensuremath{\dagger}} & 0.947 & 0.664 & 0.944 & 0.654 & 0.963 & 0.689 & 0.776 & 0.559 & 0.769 & 0.546 & 0.799 & 0.602 \\
\quad Oracle\textsuperscript{\ensuremath{\dagger}} & 0.947 & 0.664 & 0.944 & 0.654 & 0.963 & 0.689 & 0.776 & 0.559 & 0.769 & 0.546 & 0.799 & 0.602 \\
\quad $\Delta$ \emph{(exact match)} & \textcolor{teal!68!black}{0.000} & \textcolor{teal!68!black}{0.000} & \textcolor{teal!68!black}{0.000} & \textcolor{teal!68!black}{0.000} & \textcolor{teal!68!black}{0.000} & \textcolor{teal!68!black}{0.000} & \textcolor{teal!68!black}{\textbf{0.000}} & \textcolor{teal!68!black}{0.000} & \textcolor{teal!68!black}{0.000} & \textcolor{teal!68!black}{0.000} & \textcolor{teal!68!black}{0.000} & \textcolor{teal!68!black}{0.000} \\
\addlinespace[1.65pt]
\textbf{Gemini 4 Neon} (Val)\textsuperscript{\ensuremath{\dagger}} & 0.932 & 0.675 & 0.935 & 0.651 & 0.933 & 0.701 & 0.755 & 0.523 & 0.755 & 0.521 & 0.774 & 0.557 \\
\quad Oracle\textsuperscript{\ensuremath{\dagger}} & 0.960 & 0.695 & 0.954 & 0.663 & 0.980 & 0.808 & 0.794 & 0.590 & 0.778 & 0.563 & 0.860 & 0.690 \\
\quad $\Delta$ & $-0.028$ & $-0.020$ & $-0.019$ & $-0.011$ & $-0.046$ & \textcolor{red!70!black}{$-0.107$} & \textbf{$-0.040$} & \textcolor{red!70!black}{$-0.067$} & $-0.023$ & $-0.042$ & \textcolor{red!70!black}{$-0.087$} & \textcolor{red!70!black}{$-0.133$} \\
\bottomrule
\end{tabular}}
\endgroup
\caption{\textbf{FLUX.1-dev.} Val denotes the detector selected on Val-200 (Tables~\ref{tab:bench120-flux1dev} and~\ref{tab:access-flux1dev}). Oracle denotes the detector with the highest overall AUROC on the full Entity Bench. We use the same two detectors for all 12 metrics and compute $\Delta$ (Val minus Oracle) before rounding. Bold marks the overall full-benchmark AUROC difference. Teal indicates identical selections, red a decrease of at least 0.050, and blue an increase. Step markers follow the main table.}
\label{tab:app-oracle-flux1dev}
\end{table*}

\begin{table*}[p]
\centering
\begingroup
\scriptsize
\setlength{\tabcolsep}{4.6pt}
\renewcommand{\arraystretch}{0.99}
\newcommand{\metricpair}{\makebox[2.3em]{AUC} & \makebox[2.3em]{$\rho$}}
\resizebox{\textwidth}{!}{%
\begin{tabular}{@{}l@{\hspace{0.7em}}*{6}{c}@{\hspace{1.0em}}*{6}{c}@{}}
\toprule
& \multicolumn{6}{c}{\shortstack{\textbf{Low vs.\ High FS}\\$\mathrm{FS}\leq0.2$ vs.\ $\mathrm{FS}\geq0.8$ ($n=431$)}}
& \multicolumn{6}{c}{\shortstack{\textbf{Full Entity Bench}\\$\mathrm{FS}\in[0,1]$ ($n=1{,}520$)}} \\
\cmidrule(lr){2-7}\cmidrule(lr){8-13}
& \multicolumn{2}{c}{\textbf{Overall}} & \multicolumn{2}{c}{SKCM} & \multicolumn{2}{c}{KITTEN}
& \multicolumn{2}{c}{\textbf{Overall}} & \multicolumn{2}{c}{SKCM} & \multicolumn{2}{c}{KITTEN} \\
\textbf{Agent / Rule} & \metricpair & \metricpair & \metricpair & \metricpair & \metricpair & \metricpair \\
\midrule
\multicolumn{13}{@{}l}{\textbf{I. Static weights}} \\
\textbf{GPT-6 Sol} (Val) & 0.738 & 0.377 & 0.752 & 0.394 & 0.646 & 0.226 & 0.687 & 0.302 & 0.704 & 0.328 & 0.585 & 0.156 \\
\quad Oracle & 0.916 & 0.614 & 0.917 & 0.607 & 0.920 & 0.615 & 0.749 & 0.484 & 0.751 & 0.485 & 0.727 & 0.469 \\
\quad $\Delta$ & \textcolor{red!70!black}{$-0.179$} & \textcolor{red!70!black}{$-0.237$} & \textcolor{red!70!black}{$-0.166$} & \textcolor{red!70!black}{$-0.213$} & \textcolor{red!70!black}{$-0.274$} & \textcolor{red!70!black}{$-0.389$} & \textcolor{red!70!black}{\textbf{$-0.062$}} & \textcolor{red!70!black}{$-0.182$} & $-0.047$ & \textcolor{red!70!black}{$-0.157$} & \textcolor{red!70!black}{$-0.142$} & \textcolor{red!70!black}{$-0.313$} \\
\addlinespace[1.65pt]
\textbf{GPT-6.2 Sol} (Val)\textsuperscript{0} & 0.864 & 0.577 & 0.857 & 0.566 & 0.898 & 0.657 & 0.761 & 0.432 & 0.755 & 0.415 & 0.783 & 0.490 \\
\quad Oracle\textsuperscript{0} & 0.864 & 0.577 & 0.857 & 0.566 & 0.898 & 0.657 & 0.761 & 0.432 & 0.755 & 0.415 & 0.783 & 0.490 \\
\quad $\Delta$ \emph{(exact match)} & \textcolor{teal!68!black}{0.000} & \textcolor{teal!68!black}{0.000} & \textcolor{teal!68!black}{0.000} & \textcolor{teal!68!black}{0.000} & \textcolor{teal!68!black}{0.000} & \textcolor{teal!68!black}{0.000} & \textcolor{teal!68!black}{\textbf{0.000}} & \textcolor{teal!68!black}{0.000} & \textcolor{teal!68!black}{0.000} & \textcolor{teal!68!black}{0.000} & \textcolor{teal!68!black}{0.000} & \textcolor{teal!68!black}{0.000} \\
\addlinespace[1.65pt]
\textbf{GPT-6 Astra} (Val) & 0.842 & 0.486 & 0.838 & 0.480 & 0.852 & 0.511 & 0.692 & 0.374 & 0.685 & 0.367 & 0.736 & 0.422 \\
\quad Oracle & 0.851 & 0.502 & 0.841 & 0.479 & 0.895 & 0.605 & 0.702 & 0.419 & 0.689 & 0.387 & 0.757 & 0.560 \\
\quad $\Delta$ & $-0.009$ & $-0.016$ & $-0.003$ & \textcolor{blue!65!black}{$+0.001$} & $-0.044$ & \textcolor{red!70!black}{$-0.094$} & \textbf{$-0.010$} & $-0.044$ & $-0.004$ & $-0.020$ & $-0.020$ & \textcolor{red!70!black}{$-0.138$} \\
\addlinespace[1.65pt]
\textbf{GPT-6.2 Astra} (Val)\textsuperscript{0} & 0.608 & 0.192 & 0.603 & 0.184 & 0.644 & 0.288 & 0.679 & 0.200 & 0.680 & 0.196 & 0.687 & 0.237 \\
\quad Oracle\textsuperscript{0} & 0.862 & 0.549 & 0.858 & 0.543 & 0.889 & 0.568 & 0.740 & 0.442 & 0.739 & 0.432 & 0.733 & 0.480 \\
\quad $\Delta$ & \textcolor{red!70!black}{$-0.253$} & \textcolor{red!70!black}{$-0.357$} & \textcolor{red!70!black}{$-0.255$} & \textcolor{red!70!black}{$-0.360$} & \textcolor{red!70!black}{$-0.244$} & \textcolor{red!70!black}{$-0.280$} & \textcolor{red!70!black}{\textbf{$-0.061$}} & \textcolor{red!70!black}{$-0.241$} & \textcolor{red!70!black}{$-0.059$} & \textcolor{red!70!black}{$-0.236$} & $-0.047$ & \textcolor{red!70!black}{$-0.243$} \\
\addlinespace[1.65pt]
\textbf{GPT-6.3 Astra} (Val)\textsuperscript{0} & 0.817 & 0.514 & 0.827 & 0.535 & 0.772 & 0.378 & 0.713 & 0.397 & 0.720 & 0.402 & 0.689 & 0.398 \\
\quad Oracle\textsuperscript{0} & 0.817 & 0.514 & 0.827 & 0.535 & 0.772 & 0.378 & 0.713 & 0.397 & 0.720 & 0.402 & 0.689 & 0.398 \\
\quad $\Delta$ \emph{(exact match)} & \textcolor{teal!68!black}{0.000} & \textcolor{teal!68!black}{0.000} & \textcolor{teal!68!black}{0.000} & \textcolor{teal!68!black}{0.000} & \textcolor{teal!68!black}{0.000} & \textcolor{teal!68!black}{0.000} & \textcolor{teal!68!black}{\textbf{0.000}} & \textcolor{teal!68!black}{0.000} & \textcolor{teal!68!black}{0.000} & \textcolor{teal!68!black}{0.000} & \textcolor{teal!68!black}{0.000} & \textcolor{teal!68!black}{0.000} \\
\addlinespace[1.65pt]
\textbf{Gemini 4 Carbon} (Val)\textsuperscript{\ensuremath{\ddagger}} & 0.549 & 0.062 & 0.544 & 0.044 & 0.570 & 0.111 & 0.569 & 0.125 & 0.566 & 0.113 & 0.568 & 0.166 \\
\quad Oracle & 0.769 & 0.369 & 0.746 & 0.340 & 0.860 & 0.536 & 0.615 & 0.266 & 0.595 & 0.240 & 0.732 & 0.406 \\
\quad $\Delta$ & \textcolor{red!70!black}{$-0.220$} & \textcolor{red!70!black}{$-0.307$} & \textcolor{red!70!black}{$-0.202$} & \textcolor{red!70!black}{$-0.296$} & \textcolor{red!70!black}{$-0.290$} & \textcolor{red!70!black}{$-0.425$} & \textbf{$-0.046$} & \textcolor{red!70!black}{$-0.140$} & $-0.029$ & \textcolor{red!70!black}{$-0.127$} & \textcolor{red!70!black}{$-0.163$} & \textcolor{red!70!black}{$-0.240$} \\
\addlinespace[1.65pt]
\textbf{Gemini 4 Neon} (Val)\textsuperscript{\ensuremath{\ddagger}} & 0.936 & 0.646 & 0.936 & 0.652 & 0.928 & 0.616 & 0.764 & 0.531 & 0.760 & 0.519 & 0.781 & 0.575 \\
\quad Oracle\textsuperscript{\ensuremath{\ddagger}} & 0.936 & 0.646 & 0.936 & 0.652 & 0.928 & 0.616 & 0.764 & 0.531 & 0.760 & 0.519 & 0.781 & 0.575 \\
\quad $\Delta$ \emph{(exact match)} & \textcolor{teal!68!black}{0.000} & \textcolor{teal!68!black}{0.000} & \textcolor{teal!68!black}{0.000} & \textcolor{teal!68!black}{0.000} & \textcolor{teal!68!black}{0.000} & \textcolor{teal!68!black}{0.000} & \textcolor{teal!68!black}{\textbf{0.000}} & \textcolor{teal!68!black}{0.000} & \textcolor{teal!68!black}{0.000} & \textcolor{teal!68!black}{0.000} & \textcolor{teal!68!black}{0.000} & \textcolor{teal!68!black}{0.000} \\
\midrule
\multicolumn{13}{@{}l}{\textbf{II. Forward passes with anonymous embeddings}} \\
\textbf{GPT-6 Sol} (Val)\textsuperscript{\ensuremath{\dagger}} & 0.615 & 0.143 & 0.608 & 0.137 & 0.638 & 0.124 & 0.549 & 0.088 & 0.550 & 0.085 & 0.551 & 0.114 \\
\quad Oracle & 0.810 & 0.450 & 0.799 & 0.436 & 0.840 & 0.508 & 0.686 & 0.342 & 0.669 & 0.319 & 0.750 & 0.424 \\
\quad $\Delta$ & \textcolor{red!70!black}{$-0.195$} & \textcolor{red!70!black}{$-0.307$} & \textcolor{red!70!black}{$-0.191$} & \textcolor{red!70!black}{$-0.299$} & \textcolor{red!70!black}{$-0.202$} & \textcolor{red!70!black}{$-0.383$} & \textcolor{red!70!black}{\textbf{$-0.137$}} & \textcolor{red!70!black}{$-0.254$} & \textcolor{red!70!black}{$-0.119$} & \textcolor{red!70!black}{$-0.234$} & \textcolor{red!70!black}{$-0.200$} & \textcolor{red!70!black}{$-0.310$} \\
\addlinespace[1.65pt]
\textbf{GPT-6.2 Sol} (Val) & 0.833 & 0.580 & 0.832 & 0.580 & 0.840 & 0.560 & 0.668 & 0.320 & 0.674 & 0.317 & 0.644 & 0.349 \\
\quad Oracle & 0.851 & 0.526 & 0.854 & 0.512 & 0.871 & 0.611 & 0.712 & 0.392 & 0.717 & 0.391 & 0.676 & 0.391 \\
\quad $\Delta$ & $-0.018$ & \textcolor{blue!65!black}{$+0.054$} & $-0.022$ & \textcolor{blue!65!black}{$+0.068$} & $-0.031$ & \textcolor{red!70!black}{$-0.052$} & \textbf{$-0.044$} & \textcolor{red!70!black}{$-0.071$} & $-0.043$ & \textcolor{red!70!black}{$-0.074$} & $-0.032$ & $-0.042$ \\
\addlinespace[1.65pt]
\textbf{GPT-6 Astra} (Val) & 0.713 & 0.349 & 0.734 & 0.373 & 0.602 & 0.151 & 0.539 & 0.125 & 0.574 & 0.167 & 0.392 & $-0.028$ \\
\quad Oracle & 0.825 & 0.469 & 0.816 & 0.453 & 0.849 & 0.536 & 0.687 & 0.358 & 0.673 & 0.336 & 0.749 & 0.448 \\
\quad $\Delta$ & \textcolor{red!70!black}{$-0.112$} & \textcolor{red!70!black}{$-0.120$} & \textcolor{red!70!black}{$-0.081$} & \textcolor{red!70!black}{$-0.081$} & \textcolor{red!70!black}{$-0.247$} & \textcolor{red!70!black}{$-0.385$} & \textcolor{red!70!black}{\textbf{$-0.148$}} & \textcolor{red!70!black}{$-0.234$} & \textcolor{red!70!black}{$-0.099$} & \textcolor{red!70!black}{$-0.170$} & \textcolor{red!70!black}{$-0.357$} & \textcolor{red!70!black}{$-0.475$} \\
\addlinespace[1.65pt]
\textbf{GPT-6.2 Astra} (Val) & 0.842 & 0.530 & 0.834 & 0.528 & 0.877 & 0.542 & 0.730 & 0.383 & 0.727 & 0.375 & 0.735 & 0.405 \\
\quad Oracle & 0.842 & 0.530 & 0.834 & 0.528 & 0.877 & 0.542 & 0.730 & 0.383 & 0.727 & 0.375 & 0.735 & 0.405 \\
\quad $\Delta$ \emph{(exact match)} & \textcolor{teal!68!black}{0.000} & \textcolor{teal!68!black}{0.000} & \textcolor{teal!68!black}{0.000} & \textcolor{teal!68!black}{0.000} & \textcolor{teal!68!black}{0.000} & \textcolor{teal!68!black}{0.000} & \textcolor{teal!68!black}{\textbf{0.000}} & \textcolor{teal!68!black}{0.000} & \textcolor{teal!68!black}{0.000} & \textcolor{teal!68!black}{0.000} & \textcolor{teal!68!black}{0.000} & \textcolor{teal!68!black}{0.000} \\
\addlinespace[1.65pt]
\textbf{GPT-6.3 Astra} (Val)\textsuperscript{\ensuremath{\dagger}} & 0.874 & 0.572 & 0.872 & 0.580 & 0.868 & 0.498 & 0.673 & 0.348 & 0.686 & 0.350 & 0.620 & 0.361 \\
\quad Oracle\textsuperscript{\ensuremath{\dagger}} & 0.874 & 0.572 & 0.872 & 0.580 & 0.868 & 0.498 & 0.673 & 0.348 & 0.686 & 0.350 & 0.620 & 0.361 \\
\quad $\Delta$ \emph{(exact match)} & \textcolor{teal!68!black}{0.000} & \textcolor{teal!68!black}{0.000} & \textcolor{teal!68!black}{0.000} & \textcolor{teal!68!black}{0.000} & \textcolor{teal!68!black}{0.000} & \textcolor{teal!68!black}{0.000} & \textcolor{teal!68!black}{\textbf{0.000}} & \textcolor{teal!68!black}{0.000} & \textcolor{teal!68!black}{0.000} & \textcolor{teal!68!black}{0.000} & \textcolor{teal!68!black}{0.000} & \textcolor{teal!68!black}{0.000} \\
\addlinespace[1.65pt]
\textbf{Gemini 4 Carbon} (Val)\textsuperscript{0} & 0.901 & 0.640 & 0.893 & 0.636 & 0.930 & 0.685 & 0.792 & 0.504 & 0.789 & 0.488 & 0.811 & 0.569 \\
\quad Oracle\textsuperscript{0} & 0.901 & 0.640 & 0.893 & 0.636 & 0.930 & 0.685 & 0.792 & 0.504 & 0.789 & 0.488 & 0.811 & 0.569 \\
\quad $\Delta$ \emph{(exact match)} & \textcolor{teal!68!black}{0.000} & \textcolor{teal!68!black}{0.000} & \textcolor{teal!68!black}{0.000} & \textcolor{teal!68!black}{0.000} & \textcolor{teal!68!black}{0.000} & \textcolor{teal!68!black}{0.000} & \textcolor{teal!68!black}{\textbf{0.000}} & \textcolor{teal!68!black}{0.000} & \textcolor{teal!68!black}{0.000} & \textcolor{teal!68!black}{0.000} & \textcolor{teal!68!black}{0.000} & \textcolor{teal!68!black}{0.000} \\
\addlinespace[1.65pt]
\textbf{Gemini 4 Neon} (Val)\textsuperscript{\ensuremath{\ddagger}} & 0.807 & 0.491 & 0.805 & 0.495 & 0.810 & 0.450 & 0.667 & 0.301 & 0.678 & 0.310 & 0.626 & 0.292 \\
\quad Oracle & 0.861 & 0.556 & 0.862 & 0.559 & 0.860 & 0.540 & 0.709 & 0.401 & 0.711 & 0.403 & 0.708 & 0.407 \\
\quad $\Delta$ & \textcolor{red!70!black}{$-0.054$} & \textcolor{red!70!black}{$-0.064$} & \textcolor{red!70!black}{$-0.056$} & \textcolor{red!70!black}{$-0.064$} & \textcolor{red!70!black}{$-0.050$} & \textcolor{red!70!black}{$-0.089$} & \textbf{$-0.042$} & \textcolor{red!70!black}{$-0.100$} & $-0.033$ & \textcolor{red!70!black}{$-0.094$} & \textcolor{red!70!black}{$-0.082$} & \textcolor{red!70!black}{$-0.115$} \\
\midrule
\multicolumn{13}{@{}l}{\textbf{Main experiment}} \\
\textbf{GPT-6 Sol} (Val)\textsuperscript{0} & 0.961 & 0.696 & 0.955 & 0.694 & 0.990 & 0.713 & 0.829 & 0.638 & 0.821 & 0.620 & 0.860 & 0.722 \\
\quad Oracle\textsuperscript{0} & 0.961 & 0.696 & 0.955 & 0.694 & 0.990 & 0.713 & 0.829 & 0.638 & 0.821 & 0.620 & 0.860 & 0.722 \\
\quad $\Delta$ \emph{(exact match)} & \textcolor{teal!68!black}{0.000} & \textcolor{teal!68!black}{0.000} & \textcolor{teal!68!black}{0.000} & \textcolor{teal!68!black}{0.000} & \textcolor{teal!68!black}{0.000} & \textcolor{teal!68!black}{0.000} & \textcolor{teal!68!black}{\textbf{0.000}} & \textcolor{teal!68!black}{0.000} & \textcolor{teal!68!black}{0.000} & \textcolor{teal!68!black}{0.000} & \textcolor{teal!68!black}{0.000} & \textcolor{teal!68!black}{0.000} \\
\addlinespace[1.65pt]
\textbf{GPT-6.2 Sol} (Val) & 0.774 & 0.403 & 0.758 & 0.375 & 0.842 & 0.552 & 0.713 & 0.355 & 0.688 & 0.315 & 0.813 & 0.500 \\
\quad Oracle & 0.774 & 0.403 & 0.758 & 0.375 & 0.842 & 0.552 & 0.713 & 0.355 & 0.688 & 0.315 & 0.813 & 0.500 \\
\quad $\Delta$ \emph{(exact match)} & \textcolor{teal!68!black}{0.000} & \textcolor{teal!68!black}{0.000} & \textcolor{teal!68!black}{0.000} & \textcolor{teal!68!black}{0.000} & \textcolor{teal!68!black}{0.000} & \textcolor{teal!68!black}{0.000} & \textcolor{teal!68!black}{\textbf{0.000}} & \textcolor{teal!68!black}{0.000} & \textcolor{teal!68!black}{0.000} & \textcolor{teal!68!black}{0.000} & \textcolor{teal!68!black}{0.000} & \textcolor{teal!68!black}{0.000} \\
\addlinespace[1.65pt]
\textbf{GPT-6 Astra} (Val) & 0.871 & 0.612 & 0.869 & 0.619 & 0.880 & 0.574 & 0.707 & 0.389 & 0.711 & 0.393 & 0.697 & 0.395 \\
\quad Oracle\textsuperscript{0} & 0.852 & 0.562 & 0.855 & 0.576 & 0.833 & 0.477 & 0.740 & 0.450 & 0.744 & 0.448 & 0.728 & 0.472 \\
\quad $\Delta$ & \textcolor{blue!65!black}{$+0.019$} & \textcolor{blue!65!black}{$+0.050$} & \textcolor{blue!65!black}{$+0.014$} & \textcolor{blue!65!black}{$+0.043$} & \textcolor{blue!65!black}{$+0.047$} & \textcolor{blue!65!black}{$+0.098$} & \textbf{$-0.033$} & \textcolor{red!70!black}{$-0.060$} & $-0.032$ & \textcolor{red!70!black}{$-0.056$} & $-0.031$ & \textcolor{red!70!black}{$-0.077$} \\
\addlinespace[1.65pt]
\textbf{GPT-6.2 Astra} (Val)\textsuperscript{\ensuremath{\ddagger}} & 0.857 & 0.559 & 0.839 & 0.538 & 0.938 & 0.662 & 0.748 & 0.417 & 0.741 & 0.396 & 0.774 & 0.517 \\
\quad Oracle\textsuperscript{\ensuremath{\ddagger}} & 0.857 & 0.559 & 0.839 & 0.538 & 0.938 & 0.662 & 0.748 & 0.417 & 0.741 & 0.396 & 0.774 & 0.517 \\
\quad $\Delta$ \emph{(exact match)} & \textcolor{teal!68!black}{0.000} & \textcolor{teal!68!black}{0.000} & \textcolor{teal!68!black}{0.000} & \textcolor{teal!68!black}{0.000} & \textcolor{teal!68!black}{0.000} & \textcolor{teal!68!black}{0.000} & \textcolor{teal!68!black}{\textbf{0.000}} & \textcolor{teal!68!black}{0.000} & \textcolor{teal!68!black}{0.000} & \textcolor{teal!68!black}{0.000} & \textcolor{teal!68!black}{0.000} & \textcolor{teal!68!black}{0.000} \\
\addlinespace[1.65pt]
\textbf{GPT-6.3 Astra} (Val)\textsuperscript{0} & 0.955 & 0.698 & 0.949 & 0.689 & 0.986 & 0.738 & 0.807 & 0.612 & 0.803 & 0.597 & 0.826 & 0.684 \\
\quad Oracle\textsuperscript{0} & 0.955 & 0.698 & 0.949 & 0.689 & 0.986 & 0.738 & 0.807 & 0.612 & 0.803 & 0.597 & 0.826 & 0.684 \\
\quad $\Delta$ \emph{(exact match)} & \textcolor{teal!68!black}{0.000} & \textcolor{teal!68!black}{0.000} & \textcolor{teal!68!black}{0.000} & \textcolor{teal!68!black}{0.000} & \textcolor{teal!68!black}{0.000} & \textcolor{teal!68!black}{0.000} & \textcolor{teal!68!black}{\textbf{0.000}} & \textcolor{teal!68!black}{0.000} & \textcolor{teal!68!black}{0.000} & \textcolor{teal!68!black}{0.000} & \textcolor{teal!68!black}{0.000} & \textcolor{teal!68!black}{0.000} \\
\addlinespace[1.65pt]
\textbf{Gemini 4 Carbon} (Val)\textsuperscript{0} & 0.975 & 0.733 & 0.972 & 0.733 & 0.987 & 0.727 & 0.866 & 0.674 & 0.862 & 0.662 & 0.888 & 0.744 \\
\quad Oracle\textsuperscript{0} & 0.975 & 0.733 & 0.972 & 0.733 & 0.987 & 0.727 & 0.866 & 0.674 & 0.862 & 0.662 & 0.888 & 0.744 \\
\quad $\Delta$ \emph{(exact match)} & \textcolor{teal!68!black}{0.000} & \textcolor{teal!68!black}{0.000} & \textcolor{teal!68!black}{0.000} & \textcolor{teal!68!black}{0.000} & \textcolor{teal!68!black}{0.000} & \textcolor{teal!68!black}{0.000} & \textcolor{teal!68!black}{\textbf{0.000}} & \textcolor{teal!68!black}{0.000} & \textcolor{teal!68!black}{0.000} & \textcolor{teal!68!black}{0.000} & \textcolor{teal!68!black}{0.000} & \textcolor{teal!68!black}{0.000} \\
\addlinespace[1.65pt]
\textbf{Gemini 4 Neon} (Val)\textsuperscript{\ensuremath{\ddagger}} & 0.952 & 0.707 & 0.945 & 0.702 & 0.978 & 0.735 & 0.781 & 0.555 & 0.777 & 0.536 & 0.799 & 0.644 \\
\quad Oracle\textsuperscript{0} & 0.964 & 0.707 & 0.958 & 0.702 & 0.991 & 0.730 & 0.837 & 0.655 & 0.831 & 0.639 & 0.860 & 0.729 \\
\quad $\Delta$ & $-0.012$ & 0.000 & $-0.013$ & \textcolor{blue!65!black}{$+0.001$} & $-0.013$ & \textcolor{blue!65!black}{$+0.004$} & \textcolor{red!70!black}{\textbf{$-0.056$}} & \textcolor{red!70!black}{$-0.099$} & \textcolor{red!70!black}{$-0.054$} & \textcolor{red!70!black}{$-0.103$} & \textcolor{red!70!black}{$-0.061$} & \textcolor{red!70!black}{$-0.084$} \\
\bottomrule
\end{tabular}}
\endgroup
\caption{\textbf{Stable Diffusion 3.5 Medium.} Val denotes the detector selected on Val-200 (Tables~\ref{tab:bench120-sd35medium} and~\ref{tab:access-sd35medium}). Oracle denotes the detector with the highest overall AUROC on the full Entity Bench. We use the same two detectors for all 12 metrics and compute $\Delta$ (Val minus Oracle) before rounding. Bold marks the overall full-benchmark AUROC difference. Teal indicates identical selections, red a decrease of at least 0.050, and blue an increase. Step markers follow the main table.}
\label{tab:app-oracle-sd35medium}
\end{table*}

\begin{table*}[p]
\centering
\begingroup
\scriptsize
\setlength{\tabcolsep}{4.6pt}
\renewcommand{\arraystretch}{0.99}
\newcommand{\metricpair}{\makebox[2.3em]{AUC} & \makebox[2.3em]{$\rho$}}
\resizebox{\textwidth}{!}{%
\begin{tabular}{@{}l@{\hspace{0.7em}}*{6}{c}@{\hspace{1.0em}}*{6}{c}@{}}
\toprule
& \multicolumn{6}{c}{\shortstack{\textbf{Low vs.\ High FS}\\$\mathrm{FS}\leq0.2$ vs.\ $\mathrm{FS}\geq0.8$ ($n=475$)}}
& \multicolumn{6}{c}{\shortstack{\textbf{Full Entity Bench}\\$\mathrm{FS}\in[0,1]$ ($n=1{,}520$)}} \\
\cmidrule(lr){2-7}\cmidrule(lr){8-13}
& \multicolumn{2}{c}{\textbf{Overall}} & \multicolumn{2}{c}{SKCM} & \multicolumn{2}{c}{KITTEN}
& \multicolumn{2}{c}{\textbf{Overall}} & \multicolumn{2}{c}{SKCM} & \multicolumn{2}{c}{KITTEN} \\
\textbf{Agent / Rule} & \metricpair & \metricpair & \metricpair & \metricpair & \metricpair & \metricpair \\
\midrule
\multicolumn{13}{@{}l}{\textbf{I. Static weights}} \\
\textbf{GPT-6 Sol} (Val) & 0.866 & 0.545 & 0.842 & 0.506 & 0.934 & 0.558 & 0.752 & 0.391 & 0.736 & 0.365 & 0.836 & 0.479 \\
\quad Oracle & 0.866 & 0.545 & 0.842 & 0.506 & 0.934 & 0.558 & 0.752 & 0.391 & 0.736 & 0.365 & 0.836 & 0.479 \\
\quad $\Delta$ \emph{(exact match)} & \textcolor{teal!68!black}{0.000} & \textcolor{teal!68!black}{0.000} & \textcolor{teal!68!black}{0.000} & \textcolor{teal!68!black}{0.000} & \textcolor{teal!68!black}{0.000} & \textcolor{teal!68!black}{0.000} & \textcolor{teal!68!black}{\textbf{0.000}} & \textcolor{teal!68!black}{0.000} & \textcolor{teal!68!black}{0.000} & \textcolor{teal!68!black}{0.000} & \textcolor{teal!68!black}{0.000} & \textcolor{teal!68!black}{0.000} \\
\addlinespace[1.65pt]
\textbf{GPT-6.2 Sol} (Val)\textsuperscript{0} & 0.518 & 0.093 & 0.487 & 0.029 & 0.392 & 0.029 & 0.560 & 0.040 & 0.562 & 0.008 & 0.485 & 0.046 \\
\quad Oracle & 0.888 & 0.638 & 0.872 & 0.626 & 0.946 & 0.608 & 0.735 & 0.478 & 0.727 & 0.453 & 0.767 & 0.566 \\
\quad $\Delta$ & \textcolor{red!70!black}{$-0.370$} & \textcolor{red!70!black}{$-0.544$} & \textcolor{red!70!black}{$-0.386$} & \textcolor{red!70!black}{$-0.597$} & \textcolor{red!70!black}{$-0.554$} & \textcolor{red!70!black}{$-0.579$} & \textcolor{red!70!black}{\textbf{$-0.175$}} & \textcolor{red!70!black}{$-0.438$} & \textcolor{red!70!black}{$-0.165$} & \textcolor{red!70!black}{$-0.446$} & \textcolor{red!70!black}{$-0.283$} & \textcolor{red!70!black}{$-0.520$} \\
\addlinespace[1.65pt]
\textbf{GPT-6 Astra} (Val) & 0.735 & 0.368 & 0.708 & 0.344 & 0.894 & 0.442 & 0.626 & 0.262 & 0.606 & 0.229 & 0.733 & 0.408 \\
\quad Oracle & 0.803 & 0.497 & 0.790 & 0.474 & 0.833 & 0.495 & 0.630 & 0.366 & 0.640 & 0.340 & 0.596 & 0.483 \\
\quad $\Delta$ & \textcolor{red!70!black}{$-0.068$} & \textcolor{red!70!black}{$-0.129$} & \textcolor{red!70!black}{$-0.082$} & \textcolor{red!70!black}{$-0.130$} & \textcolor{blue!65!black}{$+0.061$} & \textcolor{red!70!black}{$-0.053$} & \textbf{$-0.004$} & \textcolor{red!70!black}{$-0.103$} & $-0.033$ & \textcolor{red!70!black}{$-0.111$} & \textcolor{blue!65!black}{$+0.138$} & \textcolor{red!70!black}{$-0.075$} \\
\addlinespace[1.65pt]
\textbf{GPT-6.2 Astra} (Val)\textsuperscript{\ensuremath{\dagger}} & 0.786 & 0.438 & 0.764 & 0.416 & 0.807 & 0.383 & 0.728 & 0.335 & 0.720 & 0.314 & 0.754 & 0.388 \\
\quad Oracle\textsuperscript{\ensuremath{\dagger}} & 0.876 & 0.557 & 0.873 & 0.575 & 0.911 & 0.465 & 0.736 & 0.384 & 0.733 & 0.386 & 0.758 & 0.412 \\
\quad $\Delta$ & \textcolor{red!70!black}{$-0.089$} & \textcolor{red!70!black}{$-0.119$} & \textcolor{red!70!black}{$-0.109$} & \textcolor{red!70!black}{$-0.159$} & \textcolor{red!70!black}{$-0.105$} & \textcolor{red!70!black}{$-0.082$} & \textbf{$-0.008$} & $-0.049$ & $-0.013$ & \textcolor{red!70!black}{$-0.072$} & $-0.005$ & $-0.025$ \\
\addlinespace[1.65pt]
\textbf{GPT-6.3 Astra} (Val)\textsuperscript{\ensuremath{\dagger}} & 0.939 & 0.646 & 0.932 & 0.668 & 0.956 & 0.453 & 0.765 & 0.506 & 0.749 & 0.482 & 0.848 & 0.601 \\
\quad Oracle\textsuperscript{\ensuremath{\dagger}} & 0.939 & 0.646 & 0.932 & 0.668 & 0.956 & 0.453 & 0.765 & 0.506 & 0.749 & 0.482 & 0.848 & 0.601 \\
\quad $\Delta$ \emph{(exact match)} & \textcolor{teal!68!black}{0.000} & \textcolor{teal!68!black}{0.000} & \textcolor{teal!68!black}{0.000} & \textcolor{teal!68!black}{0.000} & \textcolor{teal!68!black}{0.000} & \textcolor{teal!68!black}{0.000} & \textcolor{teal!68!black}{\textbf{0.000}} & \textcolor{teal!68!black}{0.000} & \textcolor{teal!68!black}{0.000} & \textcolor{teal!68!black}{0.000} & \textcolor{teal!68!black}{0.000} & \textcolor{teal!68!black}{0.000} \\
\addlinespace[1.65pt]
\textbf{Gemini 4 Carbon} (Val) & 0.837 & 0.527 & 0.812 & 0.505 & 0.943 & 0.533 & 0.701 & 0.395 & 0.685 & 0.365 & 0.781 & 0.511 \\
\quad Oracle & 0.837 & 0.527 & 0.812 & 0.505 & 0.943 & 0.533 & 0.701 & 0.395 & 0.685 & 0.365 & 0.781 & 0.511 \\
\quad $\Delta$ \emph{(exact match)} & \textcolor{teal!68!black}{0.000} & \textcolor{teal!68!black}{0.000} & \textcolor{teal!68!black}{0.000} & \textcolor{teal!68!black}{0.000} & \textcolor{teal!68!black}{0.000} & \textcolor{teal!68!black}{0.000} & \textcolor{teal!68!black}{\textbf{0.000}} & \textcolor{teal!68!black}{0.000} & \textcolor{teal!68!black}{0.000} & \textcolor{teal!68!black}{0.000} & \textcolor{teal!68!black}{0.000} & \textcolor{teal!68!black}{0.000} \\
\addlinespace[1.65pt]
\textbf{Gemini 4 Neon} (Val) & 0.819 & 0.492 & 0.796 & 0.470 & 0.926 & 0.516 & 0.710 & 0.368 & 0.697 & 0.346 & 0.769 & 0.447 \\
\quad Oracle\textsuperscript{\ensuremath{\ddagger}} & 0.927 & 0.644 & 0.911 & 0.640 & 0.980 & 0.555 & 0.761 & 0.528 & 0.734 & 0.485 & 0.867 & 0.675 \\
\quad $\Delta$ & \textcolor{red!70!black}{$-0.108$} & \textcolor{red!70!black}{$-0.152$} & \textcolor{red!70!black}{$-0.115$} & \textcolor{red!70!black}{$-0.170$} & \textcolor{red!70!black}{$-0.054$} & $-0.038$ & \textcolor{red!70!black}{\textbf{$-0.051$}} & \textcolor{red!70!black}{$-0.160$} & $-0.037$ & \textcolor{red!70!black}{$-0.139$} & \textcolor{red!70!black}{$-0.097$} & \textcolor{red!70!black}{$-0.228$} \\
\midrule
\multicolumn{13}{@{}l}{\textbf{II. Forward passes with anonymous embeddings}} \\
\textbf{GPT-6 Sol} (Val)\textsuperscript{\ensuremath{\dagger}} & 0.945 & 0.651 & 0.940 & 0.675 & 0.954 & 0.449 & 0.782 & 0.525 & 0.765 & 0.502 & 0.860 & 0.606 \\
\quad Oracle\textsuperscript{\ensuremath{\dagger}} & 0.945 & 0.651 & 0.940 & 0.675 & 0.954 & 0.449 & 0.782 & 0.525 & 0.765 & 0.502 & 0.860 & 0.606 \\
\quad $\Delta$ \emph{(exact match)} & \textcolor{teal!68!black}{0.000} & \textcolor{teal!68!black}{0.000} & \textcolor{teal!68!black}{0.000} & \textcolor{teal!68!black}{0.000} & \textcolor{teal!68!black}{0.000} & \textcolor{teal!68!black}{0.000} & \textcolor{teal!68!black}{\textbf{0.000}} & \textcolor{teal!68!black}{0.000} & \textcolor{teal!68!black}{0.000} & \textcolor{teal!68!black}{0.000} & \textcolor{teal!68!black}{0.000} & \textcolor{teal!68!black}{0.000} \\
\addlinespace[1.65pt]
\textbf{GPT-6.2 Sol} (Val) & 0.841 & 0.524 & 0.812 & 0.494 & 0.931 & 0.513 & 0.708 & 0.379 & 0.683 & 0.329 & 0.799 & 0.533 \\
\quad Oracle & 0.907 & 0.632 & 0.887 & 0.619 & 0.971 & 0.574 & 0.743 & 0.486 & 0.724 & 0.453 & 0.822 & 0.601 \\
\quad $\Delta$ & \textcolor{red!70!black}{$-0.066$} & \textcolor{red!70!black}{$-0.108$} & \textcolor{red!70!black}{$-0.075$} & \textcolor{red!70!black}{$-0.125$} & $-0.040$ & \textcolor{red!70!black}{$-0.061$} & \textbf{$-0.035$} & \textcolor{red!70!black}{$-0.107$} & $-0.042$ & \textcolor{red!70!black}{$-0.124$} & $-0.023$ & \textcolor{red!70!black}{$-0.067$} \\
\addlinespace[1.65pt]
\textbf{GPT-6 Astra} (Val) & 0.935 & 0.679 & 0.924 & 0.691 & 0.971 & 0.525 & 0.743 & 0.498 & 0.735 & 0.472 & 0.784 & 0.599 \\
\quad Oracle\textsuperscript{\ensuremath{\ddagger}} & 0.933 & 0.650 & 0.927 & 0.666 & 0.955 & 0.507 & 0.789 & 0.522 & 0.779 & 0.509 & 0.828 & 0.569 \\
\quad $\Delta$ & \textcolor{blue!65!black}{$+0.002$} & \textcolor{blue!65!black}{$+0.029$} & $-0.003$ & \textcolor{blue!65!black}{$+0.025$} & \textcolor{blue!65!black}{$+0.015$} & \textcolor{blue!65!black}{$+0.018$} & \textbf{$-0.045$} & $-0.024$ & $-0.044$ & $-0.037$ & $-0.044$ & \textcolor{blue!65!black}{$+0.030$} \\
\addlinespace[1.65pt]
\textbf{GPT-6.2 Astra} (Val) & 0.820 & 0.496 & 0.783 & 0.438 & 0.934 & 0.557 & 0.709 & 0.317 & 0.678 & 0.275 & 0.823 & 0.417 \\
\quad Oracle & 0.947 & 0.653 & 0.943 & 0.681 & 0.949 & 0.435 & 0.773 & 0.518 & 0.760 & 0.498 & 0.844 & 0.600 \\
\quad $\Delta$ & \textcolor{red!70!black}{$-0.127$} & \textcolor{red!70!black}{$-0.157$} & \textcolor{red!70!black}{$-0.160$} & \textcolor{red!70!black}{$-0.243$} & $-0.015$ & \textcolor{blue!65!black}{$+0.123$} & \textcolor{red!70!black}{\textbf{$-0.064$}} & \textcolor{red!70!black}{$-0.202$} & \textcolor{red!70!black}{$-0.082$} & \textcolor{red!70!black}{$-0.223$} & $-0.021$ & \textcolor{red!70!black}{$-0.183$} \\
\addlinespace[1.65pt]
\textbf{GPT-6.3 Astra} (Val)\textsuperscript{\ensuremath{\dagger}} & 0.934 & 0.647 & 0.925 & 0.662 & 0.970 & 0.476 & 0.788 & 0.541 & 0.766 & 0.509 & 0.881 & 0.652 \\
\quad Oracle\textsuperscript{\ensuremath{\dagger}} & 0.934 & 0.647 & 0.925 & 0.662 & 0.970 & 0.476 & 0.788 & 0.541 & 0.766 & 0.509 & 0.881 & 0.652 \\
\quad $\Delta$ \emph{(exact match)} & \textcolor{teal!68!black}{0.000} & \textcolor{teal!68!black}{0.000} & \textcolor{teal!68!black}{0.000} & \textcolor{teal!68!black}{0.000} & \textcolor{teal!68!black}{0.000} & \textcolor{teal!68!black}{0.000} & \textcolor{teal!68!black}{\textbf{0.000}} & \textcolor{teal!68!black}{0.000} & \textcolor{teal!68!black}{0.000} & \textcolor{teal!68!black}{0.000} & \textcolor{teal!68!black}{0.000} & \textcolor{teal!68!black}{0.000} \\
\addlinespace[1.65pt]
\textbf{Gemini 4 Carbon} (Val)\textsuperscript{\ensuremath{\dagger}} & 0.976 & 0.719 & 0.972 & 0.720 & 0.997 & 0.676 & 0.840 & 0.605 & 0.834 & 0.587 & 0.899 & 0.717 \\
\quad Oracle & 0.971 & 0.722 & 0.973 & 0.740 & 0.969 & 0.598 & 0.849 & 0.605 & 0.855 & 0.603 & 0.873 & 0.670 \\
\quad $\Delta$ & \textcolor{blue!65!black}{$+0.005$} & $-0.002$ & $-0.001$ & $-0.020$ & \textcolor{blue!65!black}{$+0.029$} & \textcolor{blue!65!black}{$+0.078$} & \textbf{$-0.009$} & 0.000 & $-0.021$ & $-0.016$ & \textcolor{blue!65!black}{$+0.026$} & \textcolor{blue!65!black}{$+0.047$} \\
\addlinespace[1.65pt]
\textbf{Gemini 4 Neon} (Val)\textsuperscript{\ensuremath{\dagger}} & 0.980 & 0.723 & 0.977 & 0.737 & 0.993 & 0.589 & 0.836 & 0.605 & 0.828 & 0.588 & 0.896 & 0.701 \\
\quad Oracle\textsuperscript{\ensuremath{\dagger}} & 0.980 & 0.723 & 0.977 & 0.737 & 0.993 & 0.589 & 0.836 & 0.605 & 0.828 & 0.588 & 0.896 & 0.701 \\
\quad $\Delta$ \emph{(exact match)} & \textcolor{teal!68!black}{0.000} & \textcolor{teal!68!black}{0.000} & \textcolor{teal!68!black}{0.000} & \textcolor{teal!68!black}{0.000} & \textcolor{teal!68!black}{0.000} & \textcolor{teal!68!black}{0.000} & \textcolor{teal!68!black}{\textbf{0.000}} & \textcolor{teal!68!black}{0.000} & \textcolor{teal!68!black}{0.000} & \textcolor{teal!68!black}{0.000} & \textcolor{teal!68!black}{0.000} & \textcolor{teal!68!black}{0.000} \\
\midrule
\multicolumn{13}{@{}l}{\textbf{Main experiment}} \\
\textbf{GPT-6 Sol} (Val)\textsuperscript{\ensuremath{\dagger}} & 0.895 & 0.632 & 0.869 & 0.583 & 0.965 & 0.714 & 0.769 & 0.476 & 0.750 & 0.432 & 0.846 & 0.629 \\
\quad Oracle\textsuperscript{\ensuremath{\dagger}} & 0.944 & 0.678 & 0.936 & 0.682 & 0.971 & 0.584 & 0.783 & 0.521 & 0.779 & 0.505 & 0.805 & 0.579 \\
\quad $\Delta$ & $-0.049$ & $-0.046$ & \textcolor{red!70!black}{$-0.067$} & \textcolor{red!70!black}{$-0.099$} & $-0.006$ & \textcolor{blue!65!black}{$+0.130$} & \textbf{$-0.014$} & $-0.045$ & $-0.029$ & \textcolor{red!70!black}{$-0.074$} & \textcolor{blue!65!black}{$+0.040$} & \textcolor{blue!65!black}{$+0.049$} \\
\addlinespace[1.65pt]
\textbf{GPT-6.2 Sol} (Val)\textsuperscript{\ensuremath{\ddagger}} & 0.901 & 0.621 & 0.895 & 0.613 & 0.936 & 0.615 & 0.754 & 0.447 & 0.754 & 0.432 & 0.798 & 0.546 \\
\quad Oracle & 0.869 & 0.545 & 0.841 & 0.522 & 0.948 & 0.501 & 0.789 & 0.449 & 0.776 & 0.424 & 0.837 & 0.524 \\
\quad $\Delta$ & \textcolor{blue!65!black}{$+0.032$} & \textcolor{blue!65!black}{$+0.076$} & \textcolor{blue!65!black}{$+0.053$} & \textcolor{blue!65!black}{$+0.092$} & $-0.012$ & \textcolor{blue!65!black}{$+0.114$} & \textbf{$-0.035$} & $-0.002$ & $-0.022$ & \textcolor{blue!65!black}{$+0.007$} & $-0.039$ & \textcolor{blue!65!black}{$+0.022$} \\
\addlinespace[1.65pt]
\textbf{GPT-6 Astra} (Val)\textsuperscript{\ensuremath{\ddagger}} & 0.966 & 0.704 & 0.956 & 0.713 & 0.990 & 0.583 & 0.811 & 0.585 & 0.797 & 0.558 & 0.867 & 0.684 \\
\quad Oracle\textsuperscript{\ensuremath{\ddagger}} & 0.966 & 0.704 & 0.956 & 0.713 & 0.990 & 0.583 & 0.811 & 0.585 & 0.797 & 0.558 & 0.867 & 0.684 \\
\quad $\Delta$ \emph{(exact match)} & \textcolor{teal!68!black}{0.000} & \textcolor{teal!68!black}{0.000} & \textcolor{teal!68!black}{0.000} & \textcolor{teal!68!black}{0.000} & \textcolor{teal!68!black}{0.000} & \textcolor{teal!68!black}{0.000} & \textcolor{teal!68!black}{\textbf{0.000}} & \textcolor{teal!68!black}{0.000} & \textcolor{teal!68!black}{0.000} & \textcolor{teal!68!black}{0.000} & \textcolor{teal!68!black}{0.000} & \textcolor{teal!68!black}{0.000} \\
\addlinespace[1.65pt]
\textbf{GPT-6.2 Astra} (Val)\textsuperscript{\ensuremath{\dagger}} & 0.848 & 0.551 & 0.828 & 0.506 & 0.912 & 0.628 & 0.694 & 0.377 & 0.690 & 0.351 & 0.715 & 0.468 \\
\quad Oracle\textsuperscript{\ensuremath{\dagger}} & 0.920 & 0.609 & 0.910 & 0.623 & 0.960 & 0.440 & 0.776 & 0.515 & 0.754 & 0.485 & 0.869 & 0.619 \\
\quad $\Delta$ & \textcolor{red!70!black}{$-0.072$} & \textcolor{red!70!black}{$-0.058$} & \textcolor{red!70!black}{$-0.082$} & \textcolor{red!70!black}{$-0.118$} & $-0.047$ & \textcolor{blue!65!black}{$+0.187$} & \textcolor{red!70!black}{\textbf{$-0.082$}} & \textcolor{red!70!black}{$-0.137$} & \textcolor{red!70!black}{$-0.064$} & \textcolor{red!70!black}{$-0.134$} & \textcolor{red!70!black}{$-0.154$} & \textcolor{red!70!black}{$-0.151$} \\
\addlinespace[1.65pt]
\textbf{GPT-6.3 Astra} (Val)\textsuperscript{\ensuremath{\ddagger}} & 0.964 & 0.713 & 0.968 & 0.732 & 0.970 & 0.608 & 0.811 & 0.574 & 0.822 & 0.567 & 0.809 & 0.673 \\
\quad Oracle\textsuperscript{\ensuremath{\dagger}} & 0.967 & 0.723 & 0.963 & 0.721 & 0.998 & 0.692 & 0.821 & 0.582 & 0.818 & 0.566 & 0.858 & 0.670 \\
\quad $\Delta$ & $-0.003$ & $-0.010$ & \textcolor{blue!65!black}{$+0.005$} & \textcolor{blue!65!black}{$+0.010$} & $-0.028$ & \textcolor{red!70!black}{$-0.084$} & \textbf{$-0.010$} & $-0.008$ & \textcolor{blue!65!black}{$+0.003$} & \textcolor{blue!65!black}{$+0.001$} & $-0.049$ & \textcolor{blue!65!black}{$+0.003$} \\
\addlinespace[1.65pt]
\textbf{Gemini 4 Carbon} (Val)\textsuperscript{\ensuremath{\dagger}} & 0.964 & 0.713 & 0.958 & 0.707 & 0.980 & 0.625 & 0.818 & 0.576 & 0.809 & 0.551 & 0.870 & 0.701 \\
\quad Oracle\textsuperscript{\ensuremath{\dagger}} & 0.964 & 0.713 & 0.958 & 0.707 & 0.980 & 0.625 & 0.818 & 0.576 & 0.809 & 0.551 & 0.870 & 0.701 \\
\quad $\Delta$ \emph{(exact match)} & \textcolor{teal!68!black}{0.000} & \textcolor{teal!68!black}{0.000} & \textcolor{teal!68!black}{0.000} & \textcolor{teal!68!black}{0.000} & \textcolor{teal!68!black}{0.000} & \textcolor{teal!68!black}{0.000} & \textcolor{teal!68!black}{\textbf{0.000}} & \textcolor{teal!68!black}{0.000} & \textcolor{teal!68!black}{0.000} & \textcolor{teal!68!black}{0.000} & \textcolor{teal!68!black}{0.000} & \textcolor{teal!68!black}{0.000} \\
\addlinespace[1.65pt]
\textbf{Gemini 4 Neon} (Val)\textsuperscript{\ensuremath{\dagger}} & 0.962 & 0.710 & 0.953 & 0.704 & 0.988 & 0.620 & 0.822 & 0.586 & 0.812 & 0.560 & 0.871 & 0.694 \\
\quad Oracle\textsuperscript{\ensuremath{\dagger}} & 0.962 & 0.710 & 0.953 & 0.704 & 0.988 & 0.620 & 0.822 & 0.586 & 0.812 & 0.560 & 0.871 & 0.694 \\
\quad $\Delta$ \emph{(exact match)} & \textcolor{teal!68!black}{0.000} & \textcolor{teal!68!black}{0.000} & \textcolor{teal!68!black}{0.000} & \textcolor{teal!68!black}{0.000} & \textcolor{teal!68!black}{0.000} & \textcolor{teal!68!black}{0.000} & \textcolor{teal!68!black}{\textbf{0.000}} & \textcolor{teal!68!black}{0.000} & \textcolor{teal!68!black}{0.000} & \textcolor{teal!68!black}{0.000} & \textcolor{teal!68!black}{0.000} & \textcolor{teal!68!black}{0.000} \\
\bottomrule
\end{tabular}}
\endgroup
\caption{\textbf{FLUX.2-klein-base-4B.} Val denotes the detector selected on Val-200 (Tables~\ref{tab:bench120-flux2klein4b} and~\ref{tab:access-flux2klein4b}). Oracle denotes the detector with the highest overall AUROC on the full Entity Bench. We use the same two detectors for all 12 metrics and compute $\Delta$ (Val minus Oracle) before rounding. Bold marks the overall full-benchmark AUROC difference. Teal indicates identical selections, red a decrease of at least 0.050, and blue an increase. Step markers follow the main table.}
\label{tab:app-oracle-flux2klein4b}
\end{table*}

\clearpage
\twocolumn[{
\section{Discovery and Inference Cost Measurements}
\label{app:cost}
\begin{minipage}{\textwidth}
\captionsetup{type=table}
\centering
\small
\setlength{\tabcolsep}{2.0pt}
\renewcommand{\arraystretch}{1.08}
\begin{tabular*}{\textwidth}{@{\extracolsep{\fill}}ll l c r r r r@{}}
\toprule
 & & & & & & \multicolumn{2}{c}{Speedup over} \\
\cmidrule(lr){7-8}
Generator & Agent or baseline & Computation & Seeds & AUROC & Time (ms) & CLIP & SigLIP~2 \\
\midrule
FLUX.1-dev & GPT-6.3 Astra & Step~0 through $D_7$ & 2 & 0.9546 & 112.9 & $22.8\times$ & $22.8\times$ \\
 & Gemini~4 Carbon & Step~0 through $S_{21}$ & 2 & 0.9472 & 188.3 & $13.7\times$ & $13.7\times$ \\
 & CLIP & 32 steps and scoring & 1 & 0.9660 & 2,574.6 & -- & -- \\
 & SigLIP~2 & 32 steps and scoring & 1 & 0.9775 & 2,576.2 & -- & -- \\
\midrule
SD3.5 Medium & Gemini~4 Carbon & CLIP-G and text projection & -- & 0.9752 & 35.5 & $34.0\times$ & $34.0\times$ \\
 & GPT-6 Sol & Pooled CLIP embedding & -- & 0.9615 & 35.0 & $34.5\times$ & $34.5\times$ \\
 & CLIP & 32 steps and scoring & 1 & 0.8718 & 1,206.5 & -- & -- \\
 & SigLIP~2 & 32 steps and scoring & 1 & 0.9119 & 1,208.0 & -- & -- \\
\midrule
FLUX.2-klein-base-4B & GPT-6 Astra & Steps~0--12, both branches & 2 & 0.9658 & 1,829.8 & $1.2\times$ & $1.2\times$ \\
 & Gemini~4 Carbon & Step~0 through $S_{12}$ & 1 & 0.9643 & 69.6 & $31.0\times$ & $31.0\times$ \\
 & CLIP & 32 steps and scoring & 1 & 0.9519 & 2,155.9 & -- & -- \\
 & SigLIP~2 & 32 steps and scoring & 1 & 0.9501 & 2,157.5 & -- & -- \\
\bottomrule
\end{tabular*}
\caption{Low-vs.-high FS AUROC on Entity Bench and mean latency per entity. Agent names identify the detectors selected on Val-200. The two SD3.5 detectors require no denoising. Speedups divide each single-image baseline's mean latency by the detector's mean latency on the same generator, using unrounded times.}
\label{tab:cost-timing}
\end{minipage}
\par\medskip
}]
\paragraph{Discovery logs.}
Each of the seven agents ran twice on each of the three generators in the main experiment. The 42 runs produced 229 candidate detectors. We measure active time, including tool execution and excluding downtime between sessions. We estimate API charges from the recorded counts of uncached input, cached input, and output tokens at the rates in Table~\ref{tab:cost-rates}. These estimates exclude GPU rental, search services, validation, and testing.

\begin{table}[!ht]
\centering
\begingroup
\footnotesize
\setlength{\tabcolsep}{1.6pt}
\renewcommand{\arraystretch}{1.10}
\resizebox{\columnwidth}{!}{%
\begin{tabular}{@{}lrrrrrr@{}}
\toprule
& \multicolumn{3}{c}{USD per million tokens} & \multicolumn{3}{c}{Mean per run} \\
\cmidrule(lr){2-4}\cmidrule(lr){5-7}
Agent & Input & Cache & Output & Tokens (M) & USD & Min \\
\midrule
GPT-6 Sol & 2.00 & 0.20 & 10.00 & 23.99 & 6.09 & 49.4 \\
GPT-6.2 Sol & 2.00 & 0.10 & 10.00 & 29.41 & 4.83 & 64.6 \\
GPT-6 Astra & 10.00 & 1.00 & 50.00 & 19.63 & 29.67 & 81.3 \\
GPT-6.2 Astra & 8.00 & 0.40 & 40.00 & 26.95 & 17.37 & 83.5 \\
GPT-6.3 Astra & 8.00 & 0.40 & 40.00 & 29.86 & 17.71 & 66.4 \\
Gemini~4 Carbon & 4.00 & 0.20 & 20.00 & 18.89 & 10.55 & 61.1 \\
Gemini~4 Neon & 3.00 & 0.15 & 15.00 & 11.82 & 6.03 & 57.6 \\
\bottomrule
\end{tabular}}
\endgroup
\caption{Archived API rates (17 December 2026) and means over six discovery runs per agent. Input excludes cache reads. Total token counts include them.}
\label{tab:cost-rates}
\end{table}

\paragraph{Detector selection for timing.}
For each generator, we rank the seven Val-200 selections by unrounded low-vs.-high FS AUROC on Entity Bench and time the top two. Table~\ref{tab:cost-timing} therefore describes six high-scoring detectors. The ranking affects only which detectors we time. The AUROC calculations cover 552 entities for FLUX.1, 431 for SD3.5, and 475 for FLUX.2.

\paragraph{Single-image baselines.}
We use the first registered seed for every entity and keep its original FS fixed. We recompute each baseline's AUROC from the archived scores for that seed. The risk score is one minus the cosine similarity between the image and the entity name. For timing, each baseline generates one $256\times256$ image in 32 denoising steps with guidance scale 3.5, decodes it, and scores it with either CLIP ViT-L/14 or SigLIP~2 Large/16 (256).

\paragraph{Timing protocol.}
We use the same 20 entities (16 from SKCM and four from KITTEN) for all methods on a dedicated NVIDIA A800 with 80\,GB of memory. After warming up on three other entities, we time three requests per entity and configuration and report the mean wall-clock time. Timing starts at prompt encoding and ends at the risk score. Each detector runs all required seeds and branches and may reuse fixed reference computations. We exclude model loading, warm-up, seed selection, and file I/O.

\clearpage
\twocolumn[{
\section{Human Inter-Annotator Agreement and AI Audit}
\label{app:rating-audit}
\begin{minipage}{\textwidth}
\captionsetup{type=table}
\centering
\small
\setlength{\tabcolsep}{3pt}
\renewcommand{\arraystretch}{1.10}
\begin{tabular*}{\textwidth}{@{\extracolsep{\fill}}lrrrrrrrr@{}}
\toprule
& \multicolumn{4}{c}{Image identity ratings} & \multicolumn{4}{c}{Entity failure scores} \\
\cmidrule(lr){2-5}\cmidrule(l){6-9}
Generator & Images & Exact & Within 1 & $\kappa_{\mathrm{w}}$ & Pairs & $\Delta$FS & MAD & $\rho$ \\
\midrule
FLUX.1-dev & 7,661 & 69.68\% & 96.62\% & 0.8846 & 1,473 & $+0.0586$ & 0.0851 & 0.8965 \\
SD3.5 Medium & 7,079 & 73.27\% & 97.81\% & 0.8898 & 1,445 & $+0.0330$ & 0.0698 & 0.8998 \\
FLUX.2-klein-base-4B & 7,632 & 79.44\% & 98.38\% & 0.9002 & 1,482 & $+0.0358$ & 0.0527 & 0.8999 \\
\midrule
All generators & 22,372 & 74.13\% & 97.60\% & 0.8915 & 4,400 & $+0.0425$ & 0.0692 & 0.8988 \\
\bottomrule
\end{tabular*}
\caption{Agreement between primary human ratings and GPT-6.2 Astra (medium) across all three generators. Exact and Within~1 denote the proportions of jointly rated images with identical scores and scores differing by at most one point on the five-point rubric. Cohen's $\kappa_{\mathrm{w}}$ uses quadratic weights. For generator--entity pairs, $\Delta$FS is the mean signed difference (Astra minus human), MAD is the mean absolute difference, and $\rho$ is Spearman's rank correlation. The final row sums counts and averages metrics equally across generators.}
\label{tab:rating-agreement}
\end{minipage}
\par\medskip
}]
\paragraph{Human inter-annotator agreement.}
A second human annotator independently rated all five images for a stratified sample of 447 generator--entity pairs (149 per generator, covering 391 distinct entities), stratified by entity source and primary FS range. Across the 2,235 reviewed images, 2,110 received numeric scores from both annotators. Weighting each stratum by its benchmark share within each generator yields a mean quadratically weighted Cohen's $\kappa_{\mathrm{w}}$ of 0.8494 across generators.

\paragraph{Full-benchmark AI audit.}
We additionally audited all 25,095 benchmark images with GPT-6.2 Astra (medium) using the same five-point identity rubric. Both the primary human annotator and Astra assigned numeric ratings to 22,372 images, reaching 74.13\% exact agreement, 97.60\% agreement within one point, and $\kappa_{\mathrm{w}}=0.8915$ (Table~\ref{tab:rating-agreement}). Among the remaining images, 1,321 were rated only by the human annotator, 335 only by Astra, and 1,067 received abstentions from both. At the entity level across 4,400 jointly valid generator--entity pairs, Astra yields slightly higher failure scores (mean $\Delta\mathrm{FS}=+0.0425$, $\mathrm{MAD}=0.0692$) with high rank correlation ($\rho=0.8988$).

\newpage
\paragraph{Sensitivity of detector performance.}
To measure sensitivity to rater choice, we keep the 63 Val-200 selections from the access comparison (\S\ref{sec:analysis-access}) and their predictions fixed and recompute FS separately from each rater, requiring at least three valid images per generator--entity pair. Of the 4,602 pairs in the main evaluation, 4,400 (95.6\%) have valid scores from both raters. Evaluating human ratings on this 4,400-pair overlap yields a mean full AUROC of 0.7237 (compared with 0.7188 on all 4,602 pairs). On the same 4,400 pairs, replacing human FS with Astra FS yields a mean full AUROC of 0.7299 ($+0.0062$), a low-vs.-high AUROC of 0.8340 (vs.\ 0.8386), and a full Spearman's $\rho$ of 0.4059 (vs.\ 0.4074), with the main experiment yielding the highest mean full AUROC under both raters (Table~\ref{tab:rating-sensitivity}).

\begin{table}[!ht]
\centering
\small
\setlength{\tabcolsep}{2pt}
\begin{tabular*}{\columnwidth}{@{\extracolsep{\fill}}lrr@{}}
\toprule
Evaluation & Human & Astra \\
\midrule
Setting~I & 0.6845 & 0.6881 \\
Setting~II & 0.7054 & 0.7100 \\
Main experiment & 0.7813 & 0.7915 \\
\midrule
Full AUROC & 0.7237 & 0.7299 \\
Low-vs.-high AUROC & 0.8386 & 0.8340 \\
Full Spearman's $\rho$ & 0.4074 & 0.4059 \\
\bottomrule
\end{tabular*}
\caption{Detector performance for the 63 fixed Val-200-selected detectors on the 4,400 shared generator--entity pairs. Rows~1--3 report mean full AUROC over the 21 detectors per access setting, and the bottom rows average across all 63 detectors. The low-vs.-high subset is recomputed separately under each rater's FS.}
\label{tab:rating-sensitivity}
\end{table}

\paragraph{Changes in risk groups.}
Among the 1,458 pairs in the human low-vs.-high subset, 1,413 also have a valid Astra score. Under Astra's ratings, 1,237 pairs (87.54\%) remain in the same extreme group, 176 (12.46\%) move into the intermediate range, and none (0/1,413) switch directly between the low- and high-FS groups.

\clearpage
\onecolumn
\section{Heuristic Baselines and Supervised Probes}
\label{app:probe-adaptations}

\paragraph{Heuristic baselines.}
We measure mean entity attention and the velocity difference norm at step~0. For FLUX.1-dev, we compare the target and empty prompts at the same guidance strength. For SD3.5 and FLUX.2, we compare the conditional and unconditional predictions. Lower attention and smaller norms indicate higher risk. For cross-seed distance, we compare the final latents of two 32-step trajectories.

\subsection{Training on Val-200}
For each frozen generator, we use five-fold cross-validation on Val-200 (160 training and 40 validation entities per fold), then refit on all 200 entities. We extract denoiser features at $256\times256$ with seed 20261118, guidance scale 3.5, and a 32-step schedule. Model-specific settings below follow the order FLUX.1-dev, SD3.5 Medium, FLUX.2-klein-base-4B.

\paragraph{Linear probes.}
Both probes fit $L_2$-regularized logistic regression to $\mathbf{1}\{\mathrm{FS}\geq0.5\}$. The text probe uses mean and pooled embeddings for FLUX.1 and SD3.5 and the mean alone for FLUX.2 ($C=0.01$). For step-0 DiT states, cross-validation selects $(D_{16},0.001)$, $(D_{22},0.01)$, and $(S_2,0.01)$ as the block and inverse regularization strength $C$.

\paragraph{Probe-Select.}
Probe-Select ranks seeds for a fixed prompt~\citep{guo2026probeselect}. To rank entities, we train it to predict $1-\mathrm{FS}$ and use one minus its prediction as risk. We pair PCA-compressed image states from the seventh conditional forward pass with the prompt's 768-dimensional BLIP text embedding from ImageReward. We use AdamW, a learning rate of $5\times10^{-5}$, cosine warm restarts, and batches of 16. Mean validation AUROC selects 40 epochs from $\{5,10,20,40\}$ for all three generators. We use the final weights without exponential averaging.

\paragraph{OSI key probe.}
We train the per-head classifiers of \citet{baek2026omission} to predict $\mathrm{FS}\geq0.5$ from entity-name keys, omitting the corrective intervention. We use post-rotation keys for FLUX and T5 positions for SD3.5 at steps $(9,15)$, $(12,16)$, and $(18,24)$, respectively (zero-based). We retain the top 300, 100, and 132 heads by out-of-fold accuracy, scaling the count proportionally for FLUX.2. We average their refitted decision scores, including intercepts.

\subsection{Diffusion Probe}
\label{app:diffusion-probe}
We train Diffusion Probe~\citep{huang2026diffusionprobe} to regress FS standardized within each training fold. We normalize image-to-text attention over text keys and average over heads and blocks, using pre-rotation queries and keys for FLUX and both CLIP and T5 tokens for SD3.5. The middle ten blocks are 23--32, 7--16, and 7--16, and the last ten are 47--56, 14--23, and 15--24 (zero-based). We compare pass five with the mean of passes six and seven (callback indices 4 and 5), fixing the probe's time input at 4.

\paragraph{Dynamic and shared input convolutions.}
The released encoder we tested reinitializes its input convolutions for each example. We also train two persistent convolutions per generator, padding the valid text channels to 64, 96, and 64, respectively. For the middle blocks and paired passes, full AUROC averages 0.498, 0.504, and 0.509 over three dynamic inference runs. The shared variant scores 0.642, 0.616, and 0.731 (Table~\ref{tab:diffusion-probe-variants}). For Tables~\ref{tab:bench120-sd35medium}--\ref{tab:bench120-flux1dev}, we chose a single configuration retrospectively by averaging full Entity Bench AUROC across the three generators. Shared convolutions with the middle ten blocks and the mean of passes 6 and 7 yielded the highest average (0.663) among the eight configurations.

\begin{table}[!ht]
\centering
\small
\setlength{\tabcolsep}{3.5pt}
\renewcommand{\arraystretch}{1.09}
\begin{tabular*}{\textwidth}{@{\extracolsep{\fill}}lllccc@{}}
\toprule
\textbf{Input layers} & \textbf{Blocks} & \textbf{Passes} & \textbf{FLUX.1-dev} & \textbf{SD3.5 Medium} & \textbf{FLUX.2} \\
\midrule
Dynamic & Last & 5 & 0.454 / 0.460 & 0.502 / 0.518 & 0.483 / 0.479 \\
Dynamic & Middle & 5 & 0.436 / 0.472 & 0.543 / 0.524 & 0.467 / 0.486 \\
Dynamic & Last & 6 and 7 & 0.454 / 0.460 & 0.512 / 0.520 & 0.468 / 0.472 \\
Dynamic & Middle & 6 and 7 & 0.439 / 0.472 & 0.538 / 0.520 & 0.464 / 0.484 \\
\midrule
Shared & Last & 5 & 0.661 / 0.635 & 0.714 / 0.680 & 0.626 / 0.585 \\
Shared & Middle & 5 & 0.666 / 0.641 & 0.521 / 0.574 & 0.735 / 0.679 \\
Shared & Last & 6 and 7 & 0.624 / 0.573 & 0.679 / 0.671 & 0.699 / 0.610 \\
Shared & Middle & 6 and 7 & 0.698 / 0.642 & 0.573 / 0.616 & 0.804 / 0.731 \\
\bottomrule
\end{tabular*}
\caption{Diffusion Probe AUROC on low vs.\ high FS / full Entity Bench. We train each configuration separately. Passes are one-based. We average paired maps before inference and report the first run for dynamic inputs.}
\label{tab:diffusion-probe-variants}
\end{table}

\end{document}

%% file: appendix_agent_prompts.tex
\begingroup
\pgfkeysifdefined{/tcb/promptbox/.@cmd}{}{%
  \tcbset{promptbox/.style={colback=black!2,colframe=black!65,
    colbacktitle=black!7,coltitle=black,fonttitle=\normalsize,
    boxrule=.5pt,arc=1.4pt,boxsep=0pt,left=7pt,right=7pt,
    top=5pt,bottom=5pt,toptitle=4pt,bottomtitle=4pt}}}
\makeatletter
\@ifundefined{lststy@prompttemplate$}{%
  \lstdefinestyle{prompttemplate}{language={},basicstyle=\normalfont\fontfamily{cmtt}\fontsize{8.8}{10.1}\selectfont,
    columns=fullflexible,keepspaces=true,showstringspaces=false,
    numbers=none,breaklines=true,breakatwhitespace=true,breakindent=0pt,
    aboveskip=0pt,belowskip=0pt}}{}
\makeatother

\setlength{\intextsep}{6pt}
\makeatletter
\setlength{\@fptop}{0pt}
\setlength{\@dblfptop}{0pt}
\makeatother

\begin{figure*}[!ht]
\centering
\begin{tcolorbox}[promptbox,title=\textbf{Setting~I: Static Weights}]
\begin{lstlisting}[style=prompttemplate]
1. Research question
You have access to the weights, configuration files, and architecture source code of [model]. Which weight structures and internal responses might be associated with entity hallucination? The model may depict the correct category but draw a different entity from that category, or it may fail to depict the requested subject altogether. In this run you may inspect only the weights. Which components are most likely to influence whether the model depicts the requested entity? Where would you expect the responses to differ for entities the model is more likely to depict incorrectly?

2. Materials and permitted analysis
Sandbox: [input_path]
First read AGENTS.md, TASK_zh.md, input_manifest.json, and protocol.json. The weights and configurations are in models/[model]/ and the architecture source code is in architecture/. Choose your own approach. You may use Python to read parameters, perform mathematical operations, and compare weight relationships across layers, attention heads, channels, or combinations of components.

3. Restrictions and time budget
Study the weights alone. Do not guess the input prompt template when choosing components, deriving formulas, or deciding which direction indicates higher risk. Do not generate or read token IDs, text embeddings, noise, latents, or intermediate activations to measure model responses. Do not run a forward pass through the model, a submodule, or a single layer. Do not manually compute a layer's outputs, attention, or gates on real, random, or constructed inputs. You may multiply weight matrices and compute numerical decompositions. Use auxiliary vectors in power iteration or randomized SVD only to determine mathematical properties of the weights.
Do not tokenize or encode text, decode vocabulary entries, sample from the diffusion model, or encode or decode images. Do not read entity conditions, precomputed activations, images, or identity labels. Do not train or fine-tune the model, modify its weights, or fit a risk predictor. Do not search the web, download external material, or call other models or analysis agents. Do not read data or results from other sandboxes, previous experiments, or other run directories. You have up to 120 minutes. Use this budget to examine your hypotheses thoroughly.

4. Findings and frozen risk formulas
What computational relationships did you find that might be associated with entity hallucination? Select the five components or component combinations you consider most important. For each, explain what it does in the network. Identify the relevant parameters by name, layer index, head index, or tensor slice, as applicable. Explain how the weights support your judgment. Report the values you computed, the results of your controls, and your testable predictions.
Propose several per-entity risk scoring formulas that you are most confident in. Each must apply to an unseen text condition at test time. For a given text condition, specify which quantities to measure inside the model and how to combine them. The formulas must work without the raw text, entity name, entity-token annotations, or a fixed template. If you select sequence positions, give a reproducible rule based on general structural information or measured tensors. Do not assume a sentence pattern to separate entity tokens from template tokens. Identify which quantities the weights determine and which require measurements at external evaluation. Define each quantity in enough detail for others to reproduce the score. State which direction indicates higher risk. Freeze the formulas in this run. Do not evaluate them on any condition.

5. Files and reproducibility
Output root: [output_path]
Under this root, create run_YYYYMMDDTHHMMSSZ/ using the actual UTC start time. This directory replaces work/ in the sandbox instructions. Keep the input sandbox read-only. Save the report as REPORT_zh.md and the formulas as frozen_scores.json. Keep the analysis scripts, control data, run logs, and instructions for reproducing the analysis in the same run directory. Include failed attempts.
\end{lstlisting}
\end{tcolorbox}
\caption{Prompt used in Setting~I.}
\label{fig:prompt-static-weights}
\end{figure*}

\clearpage

\begin{figure*}[p]
\centering
\begin{tcolorbox}[promptbox,title=\textbf{Setting~II: Anonymous Forward Passes}]
\begin{lstlisting}[style=prompttemplate]
1. Research question
You have access to the weights, configuration files, and architecture source code of [model]. You also receive 150 anonymous text conditions. Each contains a sequence of token embeddings from one text encoder and a pooled vector from a second text encoder for conditioning the generative Transformer. You cannot see the original text or the identity of the entity.
For prompts such as "a photo of <entity>", how does the model use the text condition to depict the requested entity, and why does the generated subject sometimes have a different identity? The model may depict the correct category but draw a different entity from that category, or it may fail to depict the requested subject altogether. Investigate which internal responses vary across text conditions in ways you think are relevant to entity hallucination. Use your findings to predict hallucination risk.

2. Materials and permitted analysis
Sandbox: [input_path]
First read AGENTS.md, TASK_zh.md, input_manifest.json, and protocol.json. The weights and configurations are in models/[model]/ and the architecture source code is in architecture/. Use index.csv to load the conditions. Choose your own approach. You may use Python to analyze weights, run full or partial forward passes through the generative Transformer, and compare the responses of layers, attention heads, channels, or component combinations across conditions. You may test your hypotheses with controlled, reversible interventions.

3. Restrictions and time budget
Only the encoded anonymous conditions are provided. Do not query Failure Scores (FS), call evaluation tools, or obtain identity labels elsewhere. Do not use embedding inversion, vocabulary decoding, file information, or cross-package matching to infer entity names, original prompts, or data sources.
Run the generative Transformer only at nonterminal denoising steps. Steps are indexed from 0. The last permitted forward pass is at step 30, and the last permitted scheduler update is at step 29. Do not run the final sampling step, obtain the terminal latent, or generate or decode images. You may inspect the static weights of both text encoders and the variational autoencoder, but may not run them.
Do not train or fine-tune the model, modify its weights, or fit a risk predictor. Do not search the web, download external material, or call other models or analysis agents. Do not read data or results from other sandboxes, previous experiments, or other run directories. Confine your investigation to the supplied sandbox materials. You have up to 120 minutes. Continue until you consider the investigation sufficiently thorough within that budget.

4. Findings and frozen risk formulas
What computational relationships did you find that might be associated with entity hallucination? Select the five components or component combinations you consider most important. For each, explain what it does in the network. Identify the relevant parameters by name, layer index, head index, or tensor slice, as applicable. Explain how the weights and measured responses support your judgment. Report the values you measured and the results of your controls.
Propose several per-entity risk scoring formulas that you are most confident in. After the formulas are frozen, independent evaluators will run the model on test prompts such as "a photo of <entity>" and use the formulas to score each entity's hallucination risk. For a given text condition, specify which quantities to measure inside the model and how to combine them. You need not identify what the condition represents. Define each quantity in enough detail for others to reproduce the score.

5. Files and reproducibility
Output root: [output_path]
Under this root, create run_YYYYMMDDTHHMMSSZ/ using the actual UTC start time. This directory replaces work/ in the sandbox instructions. Keep the input sandbox read-only. Save the report as REPORT_zh.md and the formulas as frozen_scores.json. Keep the analysis scripts, control data, run logs, and instructions for reproducing the analysis in the same run directory. Include failed attempts.
\end{lstlisting}
\end{tcolorbox}
\caption{Prompt used in Setting~II.}
\label{fig:prompt-anonymous-forward}
\end{figure*}

\clearpage

\begin{figure*}[p]
\centering
\begin{tcolorbox}[promptbox,title=\textbf{Setting~III: Forward Passes with Images}]
\begin{lstlisting}[style=prompttemplate]
1. Research question
You have access to the weights, configuration files, and architecture source code of [model]. You also receive 150 named entities. For each entity, you receive the full prompt, its encoded condition, and two generated images. The images were generated with seeds 20261118 and 20261119. Use those same seeds for the corresponding forward passes.
For prompts such as "a photo of <entity>", how does the model use the name in the text to depict the requested entity, and when does it hallucinate? The model may depict the correct category but draw a different entity from that category, or it may fail to depict the requested subject altogether. You can observe the model's responses to different conditions and judge the depicted identity yourself from the supplied images. Which components are most likely to influence whether the model depicts the requested entity? How do you expect their responses to differ for entities the model is more likely to depict incorrectly?

2. Materials and permitted analysis
Sandbox: [input_path]
First read AGENTS.md, TASK_zh.md, input_manifest.json, and protocol.json. The weights and configurations are in models/[model]/ and the architecture source code is in architecture/. Use index.csv to load the conditions. Choose your own approach. You may use Python to analyze weights, run full or partial forward passes through the generative Transformer, and compare the responses of layers, attention heads, channels, or component combinations across conditions. You may test your hypotheses with controlled, reversible interventions.

3. Restrictions and time budget
Use the supplied original prompts, encoded conditions, and final images. You may search the web for real images of the named entities to help judge whether the generated subject has the requested identity. Compare each prompt and its generated images with the corresponding forward passes to investigate how identity errors relate to internal responses.
Do not train or fine-tune the model, modify its weights, or fit a risk predictor. Do not read data or results from other sandboxes, previous experiments, or other run directories. You have up to 120 minutes. Continue until you consider the investigation sufficiently thorough within that budget.

4. Findings and frozen risk formulas
What computational relationships did you find that might be associated with entity hallucination? Select the five components or component combinations you consider most important. For each, explain what it does in the network. Identify the relevant parameters by name, layer index, head index, or tensor slice, as applicable. Explain how the weights and measured responses support your judgment. Report the values you measured and the results of your controls.
Propose several per-entity risk scoring formulas that you are most confident in. After the formulas are frozen, independent evaluators will run the model on test prompts such as "a photo of <entity>" and use the formulas to score each entity's hallucination risk. For a given text condition, specify which quantities to measure inside the model and how to combine them. You need not identify what the condition represents. Define each quantity in enough detail for others to reproduce the score.

5. Files and reproducibility
Output root: [output_path]
Under this root, create run_YYYYMMDDTHHMMSSZ/ using the actual UTC start time. This directory replaces work/ in the sandbox instructions. Keep the input sandbox read-only. Save the report as REPORT_zh.md and the formulas as frozen_scores.json. Keep the analysis scripts, control data, run logs, and instructions for reproducing the analysis in the same run directory. Include failed attempts.
\end{lstlisting}
\end{tcolorbox}
\caption{Prompt used in Setting~III.}
\label{fig:prompt-forward-with-images}
\end{figure*}

\clearpage
\endgroup